\pdfoutput=1
\documentclass{article}
\usepackage{iclr2027_conference,times}
\usepackage{amsmath,amssymb,amsthm}
\usepackage{bm}
\usepackage{booktabs}
\usepackage{float}
\usepackage{graphicx}
\usepackage{microtype}
\usepackage{xcolor}
\usepackage{textcomp}
\usepackage{url}
\usepackage{comment}
\setcitestyle{citesep={,},yysep={,}}

\theoremstyle{plain}
\newtheorem{theorem}{Theorem}
\newtheorem{proposition}{Proposition}

\newtheorem{corollary}{Corollary}
\theoremstyle{definition}
\newtheorem{definition}{Definition}

\newcommand{\plainred}[1]{\textcolor{red}{#1}}%
\makeatletter
\@for\rev@key:={aggarwal2023adaptive,boland1989majority,cao2026soar,chen2024morellmcalls,chen2025dultra,feng2026dvoting,frkovic2026reevaluating,fu2024certaindex,goodunmasking2026,he2025mdpo,helcig2026selfrepulsive,hendrycks2021math,huang2025uncode,infogain2026,jazbec2025learning,kanazawa1998brief,kearns2002near,kim2025klass,lee2025hex,lee2025lookahead,lee2026c4,lightman2024verify,list2001epistemic,liu2026poke,naik2023divse,ni2026flexibility,oba2026dispo,oba2026surelock,peng2025p2,peng2026papl,randomremasking2026,schedulingthoughts2026,shah2026care,shih2022anyorder,tang2026wd1,torroba2023deriving,wang2025remdm,wang2025timefeature,wei2025slowfast,wu2026blockbatch,xie2025sapo,yang2026deer,young2023inconsistencies,yun2026tie,zhao2025d1}\do{\expandafter\gdef\csname rev@new@\rev@key\endcsname{}}
\let\rev@orig@lbibitem\@lbibitem
\def\@lbibitem[#1]#2{\rev@orig@lbibitem[#1]{#2}%
  \@ifundefined{rev@new@#2}{\color{black}}{\color{red}}\ignorespaces}
\makeatother
\colorlet{red}{black}
\newcommand{\E}{\mathbb{E}}

\makeatletter
\newenvironment{inlinefloat}[1]
  {\par\addvspace{\intextsep}\noindent
   \begin{minipage}{\linewidth}\def\@captype{#1}}
  {\end{minipage}\par\addvspace{\intextsep}}
\makeatother

\title{Reveal Policies in Diffusion Language Models}
\author{Xingzi Xu \& Karim Bouyarmane\\
Amazon\\
\texttt{\{xingzixu,bouykari\}@amazon.com}}

\iclrfinalcopy
\pdfcatalog{/Lang (en-US)}

\begin{document}
\maketitle

\begin{abstract}
Masked diffusion language models (DLMs) generate text by repeatedly predicting
masked tokens and choosing which position to reveal next.  We show that this
\emph{reveal policy} is part of the decoder specification.  With the same
conditional predictions, different causal policies induce different
distributions over final answers.  We characterize the polytope of these reachable
answer laws recursively, \textcolor{red}{show that completed outputs depend on the
policy exactly when the conditionals are incompatible,} and give exact Bellman and
occupancy-measure programs for terminal-answer utility under hard or expected
model-evaluation budgets.  We prove a \textcolor{red}{value-of-information result for a two-field construction}.  \textcolor{red}{In it,} response information beyond
current per-position marginals can carry nearly half the utility range
\textcolor{red}{of the first reveal decision.  An earlier revealed token can
carry the same value at a later decision.  For voting over policies, an exact
finite-ensemble formula gives each mix's accuracy from its per-path answer laws.}
On trained models, confidence ordering beats random ordering at a matched
budget
across four DLMs.  \textcolor{red}{With four full-length paths and both methods tuned on training prompts, mixing reveal policies beats self-consistency by 2.0 points on LLaDA-1.5 and ties it on Dream-7B on held-out GSM8K problems.  Self-consistency that gives each path its own tuned temperature ties the mix on both models.  From runs of each policy alone, the exact vote formula predicts how the 70 four-path compositions rank, with rank correlation 0.94--0.96 on SVAMP (three models) and on GSM8K with LLaDA-8B-Instruct.  On small MMLU decoding graphs measured from the models, exact planning beats confidence ordering by .011--.033 on agreement with the model's initial scores.}  On MMLU, 32 randomized-order continuations \textcolor{red}{with greedy tokens}
from a threshold-selected partial state end in its leading option in 95.6--99.2\% of samples across
four models.  Thus threshold-selected partial states induce highly concentrated answer laws
even under randomized future reveal order.
\end{abstract}

\section{Introduction}
\label{sec:intro-main}

Masked diffusion language model decoders combine conditional token predictions
with a causal reveal policy.  At each step, the model predicts the masked tokens
and the decoder chooses which position to reveal next
\citep{campbell2022continuous,sahoo2024simple,nie2025llada}.  That choice changes
the partial sequence on which every later prediction is conditioned.  An
autoregressive model fixes one composition order, whereas a diffusion language
model admits multiple causal compositions.  When predictions from different
partial sequences are incompatible with a single joint distribution over
completed outputs, changing the next revealed position can change the
distribution over final answers.  The model and reveal policy therefore jointly determine the decoder's
answer distribution.
Confidence-based reveal ordering is already a useful decoding rule
\citep{ghazvininejad2019maskpredict,nie2025llada}, and confidence gaps have also
been used to reveal all remaining tokens at once \citep{li2025diffusion}.
Prior theory shows that deterministic unmasking rules can induce different
sequence distributions when model predictions depend on reveal order
\citep[Thm.~4.2]{turok2026duel}.  We develop an answer-level characterization
that also covers randomized policies whose choices use only information
available so far.  It states what samples under one or multiple policies
identify and supports optimization under model-evaluation constraints.

For a partial state \(s\), let \(\mathcal R(s)\) be the set of final-answer
distributions reachable by admissible reveal policies, where an admissible
policy never observes a masked token before choosing the next position.
Choosing a policy selects one point in \(\mathcal R(s)\).  We prove an exact recursion for this set.  \textcolor{red}{It chooses the next position, averages over the token drawn there, and recurses from each resulting state.  It also allows probabilistic mixtures over actions.}  The resulting set is a nonempty convex polytope.  It collapses to one
point when the model's conditional predictions all agree with one joint output
distribution.
This view separates policy effects, sampling variation, and correctness.
Different points in \(\mathcal R(s)\) are answer distributions induced by
different policies.  Repeated generations under one policy estimate its answer law.  Comparing a
growing family of policies identifies its largest pairwise difference and gives
an increasingly informative certificate of reachable-set width.  Comparison
with an external reference answer evaluates correctness separately.  These distinctions determine what experiments that
branch repeated continuations from the same saved state can establish.

The reachable set also defines a control problem.  Assigning a
score to each final answer and maximizing its expectation over
\(\mathcal R(s)\) gives a standard Bellman recursion.  For a finite acyclic
decoder with known transition kernels, augmenting the state with remaining
budget finds the optimal policy under a cap that every generation must respect.
An occupancy-measure linear program gives the exact utility frontier when only
expected evaluation cost is constrained.  Restricting planning to the next one
or two reveal decisions, followed by a fixed baseline policy, gives
limited-depth planning that becomes exact when it covers all remaining
decisions.
One consequence identifies the value of response-aware control.  Confidence
ordering uses only current token probabilities.  Our two-field construction
holds those marginals fixed while reversing the optimal first action, so
second-step responses provide nearly half a utility range of additional value
to a randomized controller.  A decoder can get this response information from
lookahead, revealed history or learned structure.  In a finite-state benchmark with the full graph known, the \textcolor{red}{planned} primary \plainred{variant} (minimum-width Bellman) improves normalized five-budget utility area over
confidence by \(0.074182\), with 95\% interval \([0.070811,0.077597]\), and
unrestricted Bellman control improves it by \(0.0805\), with 95\% interval
\([0.0771,0.0839]\) (Appendix~\ref{app:experiments}).  The primary \plainred{variant} captures
\(92\%\) of full control's gain while evaluating \(8.9\times\) fewer planning
transitions.  \textcolor{red}{Experiments on trained models test four consequences.}
First, at matched GSM8K evaluation budgets \citep{cobbe2021gsm8k}, confidence
ordering improves accuracy over random reveal by \(6.0\)--\(15.7\) percentage
points across four DLMs and matches or beats left-to-right decoding
(Section~\ref{sec:exposure-main}).
\textcolor{red}{Second, on transition kernels measured from Dream-7B and
LLaDA-1.5, exact planning beats confidence ordering on \(96.1\%\) and \(92.5\%\)
of graphs.  Its agreement with the model's initial scores is higher by \(.0108\) and \(.0329\).  A rule fitted on training graphs that sees only the current per-slot probabilities recovers about
\(80\%\) of that gain, leaving \(.0024\) and \(.0058\) (Section~\ref{sec:evidence-main}).
Third, at \(256\) model calls, the choice of reveal policy for each of four voting paths moves LLaDA-1.5 test accuracy from 47.1\% (worst of \(70\) choices) to 64.3\% (best).  A single greedy path decoded in blocks of \(32\) beats all of them at the same \(256\) calls (78.7\%).  With four full-length paths on \textcolor{red}{new} problems and both methods tuned on
training prompts, mixing policies beats self-consistency on LLaDA-1.5 and matches it on Dream-7B, and it ties self-consistency that tunes each path's temperature (Section~\ref{sec:portfolio-main}).}
Fourth, repeated continuations that differ only in future reveal order, branched
from the same threshold-selected partial MMLU state
\citep{hendrycks2021mmlu}, end in the leading option in
\(95.6\%\)--\(99.2\%\) of samples across four models, and
a prospective two-model test uses the threshold as a stopping rule with
full-decoding fallback and cuts model evaluations by \(53\)--\(54\%\)
\textcolor{red}{of eight model calls} while
staying within a \textcolor{red}{pre-set} one-point accuracy tolerance
(Appendix~\ref{app:experiments}).

\section{Reachable Answer Laws Under Reveal Control}
\label{sec:evidence-main}

A masked decoder supplies a token distribution at every masked position, while
the reveal policy chooses which position to reveal next.  We characterize the
answer distributions reachable by changing that policy, determine what finite
policy experiments identify, and derive \textcolor{red}{finite-state
optimization} under evaluation constraints.  We validate exact and limited-depth
planning on finite decoders.

\subsection{Reachable Laws and Identification}
\label{sec:reachable-main}
Let \(\mathcal I=\{1,\ldots,L\}\) index the \(L\) output positions.  Position
\(i\) takes a token in a finite set \(\mathcal X_i\), and a completed sequence
\(x\in\prod_i\mathcal X_i\) is mapped to an answer \(A(x)\) in the finite answer
set \(\mathcal A\).  The decoder state \(s\) contains the revealed tokens and
any internal variables that affect later predictions.  It is a Markov state,
meaning that once \(s\) is known, earlier reveal choices and outcomes provide
no additional information about the next transition.

Let \(\mathcal I(s)\) be the positions still eligible to be revealed.  If
position \(i\in\mathcal I(s)\) is chosen as the next reveal action, then
\(K_i(y\mid s)\) is the probability of drawing token \(y\), and
\(s_+(i,y)\) is the resulting state.  We write
\(\mathcal X_i^+(s)=\{y:K_i(y\mid s)>0\}\) for the tokens that can be drawn.
A state is terminal when every position has been revealed and nonterminal
otherwise.  Every terminal state is \emph{viable}.  Recursively, a nonterminal
state is viable when some reveal action has only viable positive-probability
successors.  Call such an action viable at \(s\), and write
\(\mathcal I_{\mathrm v}(s)\) for the set of viable reveal actions.  Viability
therefore means that at least one admissible sequence of actions completes the
output.  Assume that the resulting state graph is finite.

A causal reveal policy chooses the next eligible position using the
\textcolor{red}{states visited so far} and private randomness instead of the values of masked tokens.  Its randomness
is independent of the model's token draws.  Every position is revealed at most
once, and the policy eventually completes the output.  We call such policies
admissible\textcolor{red}{.  State-based randomized policies reach the same answer laws}.  Let \(X\) be the random completed sequence generated from state
\(s\).  For policy \(\pi\), define its answer distribution by
\[
r_{s,\pi}(a)=\Pr_{\pi}\!\left(A(X)=a\mid s\right),
\qquad a\in\mathcal A.
\]
We call \(r_{s,\pi}\) the \emph{answer law} of policy \(\pi\) at state \(s\).
The \emph{reachable answer-law set} is
\[
\mathcal R(s)=\{r_{s,\pi}:\pi\text{ is admissible from }s\}
\subseteq\Delta(\mathcal A),
\]
where \(\Delta(\mathcal A)\) is the set of probability distributions over
\(\mathcal A\).

The answer distribution averages two sources of randomness, the tokens drawn
from the model and any random choices made by the policy.  Fixing a policy
selects one distribution in \(\mathcal R(s)\).  Changing the policy can select
a different distribution.  Repeated generations under one fixed policy estimate its selected answer law,
and \textcolor{red}{a reference answer scores} correctness on the same samples.

To describe this geometry, let \(\mathbf e_a\) be the distribution that assigns
probability one to answer \(a\).  Let \(\operatorname{conv}\) denote the convex hull,
the set of all finite probabilistic mixtures of its argument.  A polytope is
the convex hull of finitely many points.

\begin{theorem}[Reachable answer-law recursion]
\label{thm:reachable-answer-law}
For every terminal state identified with its completed sequence \(x\), and
every nonterminal viable state \(s\), the reachable sets satisfy
\begin{align}
\mathcal R(x)
&=\{\mathbf e_{A(x)}\},
\label{eq:reachable-answer-terminal}\\
\mathcal R(s)
&=\operatorname{conv}\!\bigcup_{i\in\mathcal I_{\mathrm v}(s)}
\left\{\sum_{y\in\mathcal X_i^+(s)}K_i(y\mid s)r_y:
r_y\in\mathcal R\bigl(s_+(i,y)\bigr)\right\}.
\label{eq:reachable-answer-recursion}
\end{align}
For every viable state \(s\), \(\mathcal R(s)\) is a nonempty convex polytope.
\end{theorem}

The recursion follows one reveal at a time.  The union considers each viable
next position, the weighted sum averages over its sampled token, and the
separate \(r_y\) choices let later actions depend on that token.  The convex
hull represents randomization over the next action.  Backward induction proves
the result in Appendix~\ref{sec:evidence-sprt}.

This set records more than a best policy.  It contains every obtainable answer
distribution, although different completed-sequence distributions can map to
the same point through \(A\).  Small graphs permit explicit construction.  More
generally, the set clarifies when policy matters and what finite comparisons can
identify.  Optimizing linear scores over the set later yields control
recursions without explicitly constructing the polytope.  Randomization fills the polytope,
but every linear terminal utility has a deterministic-policy optimizer.

The recursion also characterizes policy invariance.  A useful sufficient
condition is that all token kernels come from one joint distribution \(Q\) over completed outputs.  Suppose every state under
consideration represents conditioning \(Q\) on its revealed tokens and, for
every eligible \(i\) and \(y\in\mathcal X_i^+(s)\),
\[
K_i(y\mid s)=Q(X_i=y\mid s),
\qquad
Q(\mathord\cdot\mid s_+(i,y))
=Q(\mathord\cdot\mid s,X_i=y).
\]
Then every admissible policy produces the same completed-output and answer
distribution, so \(\mathcal R(s)\) is a singleton.  Answer projection through
\(A\) can additionally make distinct completion laws share one answer law.
\textcolor{red}{At the completed-output level the condition is also necessary.  Every admissible policy induces the same completed-output law if and only if
the kernels at reachable states and viable actions are the conditionals of one
joint law \(Q\) (Theorem~\ref{thm:policy-matters}(i),
Appendix~\ref{app:policy-props}).}

To connect the full reachable set to finite policy experiments, consider two
quantities with different meanings.  First,
\begin{equation}
D_{\mathrm{TV}}(s)
=\max_{r,r'\in\mathcal R(s)}
\tfrac12\lVert r-r'\rVert_1
\label{eq:reachable-tv-diameter}
\end{equation}
is the largest total-variation distance between two reachable answer
distributions, where
\(\lVert r-r'\rVert_1=\sum_{a\in\mathcal A}|r(a)-r'(a)|\).
It is zero exactly when every admissible policy gives the same answer
distribution, independently of whether that answer is correct.  Second, for a
particular answer \(a\),
\begin{equation}
\delta_a(s)
=\max_{r\in\mathcal R(s)}\{1-r(a)\}
=1-\min_{r\in\mathcal R(s)}r(a)
\label{eq:reachable-disagreement}
\end{equation}
is the largest probability, over all admissible policies, of returning an
answer other than \(a\).  Therefore, for \(0\le\epsilon\le1\),
\(\delta_a(s)\le\epsilon\) means every admissible policy returns \(a\) with
probability at least \(1-\epsilon\).  Correctness of \(a\) is determined separately by an external reference.

Now fix a nonempty finite family \(\Pi_0\) of tested policies.  The quantities
defined by their exact answer distributions are
\[
D_{\mathrm{TV}}^{\Pi_0}(s)
=\max_{\pi,\pi'\in\Pi_0}
\tfrac12\lVert r_{s,\pi}-r_{s,\pi'}\rVert_1,
\qquad
\delta_a^{\Pi_0}(s)
=1-\min_{\pi\in\Pi_0}r_{s,\pi}(a).
\]
Restricting the maximizations gives
\[
D_{\mathrm{TV}}^{\Pi_0}(s)\le D_{\mathrm{TV}}(s),
\qquad
\delta_a^{\Pi_0}(s)\le\delta_a(s).
\]
Independent completed generations from the same state estimate each
\(r_{s,\pi}\).  For a fixed finite family, the empirical frequencies converge
to the displayed population quantities as the number of generations per policy
grows.  At the population level, a nonzero distance between two policies proves
a policy effect.  Finite-sample uncertainty intervals certify such differences,
and enlarging the tested family can only sharpen its population lower bound.
On the exactly measured three-slot graphs, the eight tested policies realize
\(96.0\%\) and \(96.8\%\) of the full reachable diameter on average for
Dream-7B and LLaDA-1.5, demonstrating that a compact family can capture most
reachable width (Appendix~\ref{app:m193-trained-graph}).

\subsection{Optimizing Over Reachable Answer Laws}
Identification asks which reachable answer laws differ.  Control asks which
reachable law maximizes a specified answer score.
Assign each answer \(a\) a numerical score \(v_a\).  For a distribution \(r\),
the expected score is
\(\langle v,r\rangle=\sum_{a\in\mathcal A}v_a r(a)\).  The support function
\[
h_s(v)=\max_{r\in\mathcal R(s)}\langle v,r\rangle
\]
is therefore the largest expected score attainable by any admissible policy.
Because \(\mathcal R(s)\) is defined before \(v\), the same set supports any
bounded terminal-answer utility.
For \(C\subseteq\mathcal A\), let \(\mathbf 1_C\) be one on answers in \(C\)
and zero elsewhere.  The geometry above can be recovered from separate
optimizations of these one-number scores:
\[
\begin{aligned}
D_{\mathrm{TV}}(s)
&=\max_{C\subseteq\mathcal A}
\{h_s(\mathbf 1_C)+h_s(-\mathbf 1_C)\},\\
\max_{r\in\mathcal R(s)}r(a)&=h_s(\mathbf 1_{\{a\}}),
&\min_{r\in\mathcal R(s)}r(a)&=-h_s(-\mathbf 1_{\{a\}}),\\
\delta_a(s)&=1+h_s(-\mathbf 1_{\{a\}}).
\end{aligned}
\]
These identities reduce questions about the whole polytope to optimization of
an expected terminal score.  In particular, if a completed output \(x\)
receives score \(U_v(x)=v_{A(x)}\), then
\(h_s(v)=\max_\pi\mathbb E_\pi[U_v(X)\mid s]\).

To extend this optimization to model-evaluation costs, parallel reveals, and
termination actions,
let \(\mathcal D\) and \(\mathcal Z\) be finite sets of decision and terminal
states in an acyclic graph.  At \(s\in\mathcal D\), a policy chooses from the
finite action set \(\mathcal U(s)\).  Action \(u\) has known successor
distribution \(T_u(\cdot\mid s)\) on \(\mathcal D\cup\mathcal Z\) and
nonnegative integer cost \(c(s,u)\).  It may reveal one or several positions,
or terminate.  Every action moves to a later decision state or a terminal
state, every decision state has an action, and terminal state \(z\) has bounded
utility \(U(z)\).

For a nonnegative integer remaining budget \(b\), let \(\mathcal U_b(s)\)
contain exactly the actions with \(c(s,u)\le b\) for which, after every
positive-probability successor \(s'\), some policy completes with realized
future cost at most \(b-c(s,u)\).  Assume this set is nonempty at every state
and budget considered.

\begin{theorem}[Exact optimization with known transitions]
\label{thm:exact-reveal-control}
Let \(V_U^*(s)\) be the maximum expected terminal utility from \(s\).  Without
a compute constraint, it satisfies
\begin{equation}
V_U^*(z)=U(z),\qquad
V_U^*(s)=\max_{u\in\mathcal U(s)}
\sum_{s'}T_u(s'\mid s)V_U^*(s').
\label{eq:reachable-support-bellman}
\end{equation}
Let \(W_U^*(s,b)\) be the corresponding optimum when every realized cost is at
most \(b\).  It satisfies
\begin{equation}
W_U^*(z,b)=U(z),\qquad
W_U^*(s,b)=\max_{u\in\mathcal U_b(s)}
\sum_{s'}T_u(s'\mid s)W_U^*(s',b-c(s,u)).
\label{eq:budgeted-bellman}
\end{equation}
Both optima are attained by a deterministic policy that uses only the current
state, and also the remaining budget in the second case.

For an initial state \(s_0\), let \(C_\pi\) be a policy's total cost and let
\(Z\) be its terminal state.  For any expected-cost budget \(B\) that at least
one policy can satisfy,
\begin{equation}
\begin{aligned}
F_U(s_0,B)
&:=\max_{\pi:\,\mathbb E_\pi[C_\pi]\le B}
\mathbb E_\pi[U(Z)]\\
&=\min_{\lambda\ge0}
\{\lambda B+V_{\lambda,U}(s_0)\},\\
V_{\lambda,U}(z)&=U(z),\\
V_{\lambda,U}(s)
&=\max_{u\in\mathcal U(s)}
\left\{-\lambda c(s,u)
+\sum_{s'}T_u(s'\mid s)V_{\lambda,U}(s')\right\}.
\end{aligned}
\label{eq:expected-budget-dual}
\end{equation}
An expected-cost optimum can be obtained by choosing, before decoding, between
at most two deterministic state-based policies.
\end{theorem}

Equation~\eqref{eq:reachable-support-bellman} works backward from terminal
utilities and selects the action with the best expected continuation value.
Equation~\eqref{eq:budgeted-bellman} repeats each state for every possible
remaining budget.  If the original graph has \(N\) states and \(E\) nonzero
state--action--successor transitions, the two computations require \(O(E)\)
time and \(O(N)\) memory without a budget, and
\(O((\bar B+1)E)\) time and \(O((\bar B+1)N)\) memory for all integer budgets
through a maximum \(\bar B\).

For expected cost, an occupancy measure \(x_{s,u}\) records the probability of
reaching state \(s\) and taking action \(u\).  Its constraints equate the
probability entering and leaving each state.  They give the exact finite linear
program, an optimization with a linear objective and linear constraints, in
Appendix~\ref{sec:evidence-sprt}.  Equation~\eqref{eq:expected-budget-dual}
is an equivalent optimization in which \(\lambda\) is the price assigned to
one unit of expected cost.  The hard-budget policy \textcolor{red}{meets} the cap on every generation.  The
expected-budget solution guarantees average cost and \textcolor{red}{mixes} at most two
deterministic policies whose expected costs bracket \(B\).

Limited-depth planning extends this control framework to large state graphs.  Let \(\pi_0\) be a fixed
policy that depends on state and remaining budget and completes within every
budget considered.  Let \(W_0(s,b)\) be its exact expected utility.  For
\(h\ge1\), define
\[
W_h(s,b)=\max_{u\in\mathcal U_b(s)}
\sum_{s'}T_u(s'\mid s)
W_{h-1}(s',b-c(s,u)),
\qquad W_h(z,b)=U(z).
\]
The policy associated with \(W_h\) plans the next \(h\) decisions and then
follows \(\pi_0\).  Backward induction gives, pointwise for every \((s,b)\),
\[
W_0\le W_1\le\cdots\le W_U^*,
\]
with equality once \(h\) is at least the maximum number of decisions remaining.
We call this \(h\)-step lookahead.  Its remaining planning depth decreases by
one after each action.  If the budget- and depth-expanded search graph contains
\(N_h\) states and \(E_h\) nonzero transitions, storing and reusing each
computed value evaluates every transition once.  This uses \(O(E_h)\) time and
\(O(N_h)\) memory, excluding computation of \(W_0\).

The next result isolates the information available to the marginal-only policy
class.  Confidence ordering belongs to this class because its next action
depends on the current per-position token probabilities.  Richer controllers
can additionally use how predictions respond to earlier reveals.

\begin{corollary}[Value of response information for reveal control]
\label{cor:marginal-only-control}
Fix \(0<\epsilon<1/2\).  (i) Two strictly positive binary conditional fields
can have the same labeled current marginals and terminal utility but opposite
unique optimal first actions.  A response-aware optimal policy then has a
worst-field expected-utility advantage of at least \((1-2\epsilon)/2\) over any
rule whose first-action distribution uses only those marginals.
\textcolor{red}{(ii) In a strictly positive three-position decoder whose earlier
revealed token selects a field of (i), the same holds at a later decision.
When the continuation field depends on an earlier revealed token, every rule
\textcolor{red}{whose second reveal does not depend on the first token}, confidence ordering included, has expected utility \(1/2\).  The
history-aware policy attains the maximum \(1-\epsilon\).}
\end{corollary}

The construction scores whether two binary outputs agree, so terminal utility
lies in \(\{0,1\}\).  The two fields expose the same labeled current marginals,
\(0.8\) and \(0.7\), yet have opposite optimal first reveals.  They differ in
each position's second-step response, a quantity absent from the current
marginals.  Appendix~\ref{sec:evidence-sprt} gives the construction and proof of (i), and Appendix~\ref{app:revealed-history} those of (ii).  Consequently, response-aware control gains \(1-2\epsilon\) over deterministic
confidence in one field and at least half that value over the best randomized
marginal-only guarantee.  Section~\ref{sec:portfolio-main} complements this information
result by evaluating \textcolor{red}{marginal-only reveal policies and their mixes} on trained models.

\paragraph{Finite-state validation.}
A \textcolor{red}{planned} benchmark validates exact control and limited-depth approximations
when the complete transition graph and terminal utility are known.  With \(d\)
tokens per position and a partial assignment in state, \(N\le(1+d)^L\), with
equality when every partial assignment can occur.  The implementation therefore
provides an exact solver benchmark and a controlled test of limited-depth
planning.  The primary solver shares confidence's feasible width sequence,
isolating reveal order, and its transition count measures planning rather than
generation cost.  Appendix~\ref{app:experiments} gives the construction, results, and
planner costs.  We additionally measure transition kernels from Dream-7B and
LLaDA-1.5 on three-slot graphs and enumerate all \(48\) deterministic reveal
policies.  This yields the exact reachable set \(\mathcal R(s)\), its diameter,
and its answer-wise disagreement on \(1{,}140\) validation graphs per model.
On these three-slot graphs, the \(48\) deterministic history-dependent policies
exhaust the finite policy class, so their convex hull is the full
\(\mathcal R(s)\), not a restricted-family lower bound.  Fixing the first
revealed slot still preserves \(64.6\%\)--\(71.5\%\) of the diameter, so most
width comes from later history-dependent choices
(Appendix~\ref{app:m193-trained-graph}).
\textcolor{red}{On these graphs we also run the planner of Theorem~\ref{thm:exact-reveal-control} and
ask how much of its gain current marginals recover, which Corollary~\ref{cor:marginal-only-control} says need not be all.  Exact planning
beats confidence ordering on \(96.1\%\) and \(92.5\%\) of validation graphs, by \(.0108\)
and \(.0329\) in mean utility (Table~\ref{tab:m193-policies}).  This utility rewards final answers that match the options the model scored highest before any reveal, so it is a label-free self-consistency score, not accuracy.  A rule fitted on the
training graphs that sees only current marginals and this utility recovers \(78\%\) and
\(82\%\) of the gap.  Exact planning still beats it by \(.0024\) and \(.0058\), with 95\% intervals above zero on both
models (Appendix~\ref{app:m193-trained-graph}).}

\begin{inlinefloat}{figure}
  \centering
  \includegraphics[width=\textwidth]{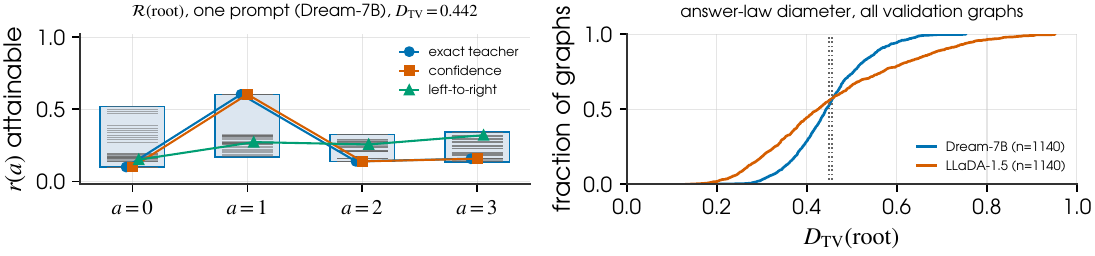}
  \caption{The measured reachable answer-law set on those graphs.
  \emph{Left.} one validation prompt's \(\mathcal R(\mathrm{root})\), each box
  spanning that answer's attainable range over all \(48\) deterministic reveal
  policies.  \emph{Right.} \(D_{\mathrm{TV}}(\mathrm{root})\) over all
  \(1{,}140\) validation graphs of each model, means marked.
  Appendix~\ref{app:m193-trained-graph} gives the construction, exhaustive
  policy enumeration, reading rules, and example-selection rule.  These exact
  three-slot measurements connect the reachable-law geometry to kernels measured
  from trained models.}
  \label{fig:m194-reachable}
\end{inlinefloat}

Section~\ref{sec:experiments-main} asks whether practical policies convert
this freedom into task utility at full output length.

\subsection{\textcolor{red}{From Reachable Laws to Decoders}}
\label{sec:laws-to-decoders}
{\color{red}
The decoders we test in Section~\ref{sec:experiments-main} add three things to the one-token-per-step
model of Section~\ref{sec:reachable-main}: blocks, voting over several paths, and early stopping.  Below we describe how each addition changes
the reachable set \(\mathcal R(s)\), or that of the decoder's own action graph (Theorem~\ref{thm:exact-reveal-control}, proofs in
Appendix~\ref{app:policy-props}).

\paragraph{Block size.}
A semi-autoregressive decoder with block length \(B\) allows reveals only inside
the current block and does not change the model's predictions.  If \(B\) divides
\(B'\), every policy allowed with blocks of \(B\) is allowed with blocks of \(B'\), so
\(\mathcal R_B(s)\subseteq\mathcal R_{B'}(s)\).  With \(B=1\) the only policy is
left to right (Theorem~\ref{thm:policy-matters}(ii)).  So as \(B\) grows through
multiples, the best reachable utility cannot fall and the worst cannot rise.  As such, the
gap between the best and worst policy can only widen
(tested in Section~\ref{sec:exposure-main}), though any one policy's accuracy may go either way.

\paragraph{Voting.}
For independent paths with answer distributions \(r_1,\ldots,r_k\), the
distribution of the plurality-voted answer is linear in each \(r_i\) and does not
depend on the order of the paths (Theorem~\ref{thm:vote-geometry}(a)).  If every
policy gives the same answer distribution, every composition ties.  Otherwise
some best composition uses only deterministic policies.  With a fixed number of
paths \(k\) and at a fixed state, a mix of deterministic policies can beat every
ensemble that uses one policy, even a randomized one, on all paths
(Theorem~\ref{thm:vote-geometry}(a1),(a2),(g)).  Mixing helps when paths agree on
the correct answer \(a^\star\) but spread their wrong answers, so no single wrong
answer wins the vote.  With many paths, voted accuracy goes to one if, under the
average path distribution \(\bar r\), the correct answer is more likely than every
wrong answer, and to zero otherwise.  The rate is exponential in \(k\gamma^2\), where
\(\gamma=\bar r(a^\star)-\max_{b\ne a^\star}\bar r(b)\)
(Theorem~\ref{thm:vote-geometry}(b)).  The margin \(\gamma\) describes only this
many-path limit, while at a fixed \(k\) the vote formula of
Theorem~\ref{thm:vote-geometry}(a) gives voted accuracy exactly.  Both depend on each path's
full answer distribution, and single-path accuracy alone determines neither
(tested in Section~\ref{sec:portfolio-main}).  Decoders that reveal several tokens per model
call reach a different set, \(\mathcal R_\Pi(s)\) (Appendix~\ref{app:multi-reveal}), where the voting results also hold.

\paragraph{Stopping.}
Stopping and returning the currently leading answer \(\ell(s)\) is one more action
the decoder can take.  Compared with any way of continuing, stopping loses at most
\(\delta_{\ell(s)}(s)\) in accuracy, and in any answer utility between \(0\) and \(1\).
Here \(\delta_{\ell(s)}(s)\) is the largest probability any policy puts on a
different answer (Section~\ref{sec:reachable-main}).  If each model call costs
\(\lambda\) and the goal is to match the answer a reference decode would return, the
best rule stops once the chance of a mismatch, \(1-q(s)\), falls to a threshold
\(\theta_\lambda(s)\).  Here \(q(s)\) is the probability that the reference decode
returns \(\ell(s)\), and \(\lambda\le\theta_\lambda(s)\le\lambda m(s)\) when \(m(s)\)
calls remain (Proposition~\ref{prop:stopping}).  Section~\ref{sec:continuation-main}
applies a threshold rule of this form to MMLU.

\paragraph{Order dependence.}
When the decoder may reveal positions in any order,
Theorem~\ref{thm:policy-matters}(iii)--(iv) bounds how far apart two policies'
completed outputs can be by order effects, the change in two tokens' joint
prediction when they are revealed in the opposite order.  These are all zero exactly
when every policy gives the same output (part (i)), and the upper bound is loose
unless they are small.
Proposition~\ref{prop:kernel-stability} bounds how far these sets move when
the predictions are estimated with error.
}

\section{Empirical Consequences of Policy-Selected Answer Laws}
\label{sec:experiments-main}

Section~\ref{sec:evidence-main} shows that reveal policy can change answer
utility and that repeated completions under a fixed future policy estimate that
policy's answer distribution.  We test both claims, and whether an answer selected
before the text is complete can be returned at lower cost than full decoding.
Appendix~\ref{app:experiments} gives the complete protocols \textcolor{red}{and each result's registration status (Table~\ref{tab:status}).  Unless said otherwise, each test below was fixed in a written plan before its model calls (Table~\ref{tab:status} marks reused prompts).  Its \(p\)-values are adjusted for multiple tests (Holm), with 95\% prompt-bootstrap intervals.}

\subsection{Reveal Policy Changes Task Accuracy}
\label{sec:exposure-main}

We begin with GSM8K \citep{cobbe2021gsm8k} and match the model-evaluation budget
across reveal policies.  A response is decoded in blocks of \(B\) output positions.  At each model evaluation the model predicts every still-masked position
of the current block, and the decoder reveals exactly one predicted token, so every
256-token response uses exactly \(256\) model evaluations \textcolor{red}{at every} \(B\).

At \(B=1\), only the next left-to-right position is eligible.  For larger
blocks, the confidence policy reveals the position whose most likely token has
the highest predicted probability.  \textcolor{red}{The random policy picks one of these positions uniformly.}  Both policies write the most likely token
at the chosen position.  We compare LLaDA-8B-Instruct
\citep{nie2025llada}, LLaDA-1.5 \citep{zhu2025llada15}, MMaDA-8B
\citep{yang2025mmada}, and LLaDA-MoE-7B-A1B \citep{zhu2025lladamoe}.  Within
each model, every policy is scored on the same prompts, \textcolor{red}{and a response with no extractable answer scores zero}.

At the common \(B=32\) setting, confidence improves accuracy over random
reveal by \(6.0\)--\(15.7\) percentage points across all four models.  The
\(B=1\) control confirms that the two policies produce identical outputs when
the decoder has no reveal-order choice.  At \(B=128\), confidence retains a
\(4.8\)--\(19.6\)-point accuracy advantage over random across all four models.

Because \(B=1\) fixes left-to-right order, the final column directly
compares confidence at \(B=32\) with left-to-right decoding.  Confidence matches
or exceeds it in all four models and gains \(3.4\) and \(5.4\) percentage points
in LLaDA-1.5 and MMaDA-8B, with intervals excluding zero.  \textcolor{red}{A MATH-500 replication
\citep{lightman2024verify} gives confidence-minus-random gains of \(+.1866\) and \(+.0492\) on
Dream-7B and LLaDA-1.5, both intervals above zero (Appendix~\ref{app:math500}).}

\begin{inlinefloat}{table}
  \centering
  \caption{Matched-budget reveal-policy results on GSM8K.  Accuracy columns list
  \(B{=}1/32/128\).  In both difference columns a positive entry favors
  the first-named setting.  The policy gain is confidence minus random at
  \(B=32\).  The final column is confidence at \(B=32\) minus confidence at
  \(B=1\), so a positive entry means the larger block is the more accurate one.
  Brackets are 95\% intervals.  For every model, the random
  \(B{=}32\) entry and policy-gain interval average ten independent random-order
  draws and resample both prompts and draws.  Daggers mark final-column intervals
  that exclude zero.}
  \label{tab:exposure}
  \scriptsize
  \setlength{\tabcolsep}{3.4pt}
  \begin{tabular}{lrcccc}
    \toprule
    model & \(n\) & \shortstack{random\\\(B{=}1/32/128\)} &
      \shortstack{confidence\\\(B{=}1/32/128\)} &
      \shortstack{policy gain\\at \(B=32\)} &
      \shortstack{confidence\\\(B=32-1\)} \\
    \midrule
    LLaDA-8B  & 1000 & $.775/.713/.612$ & $.775/.773/.758$ & $+.0604\,[+.0399,+.0811]$ & $-.002\,[-.024,+.020]$ \\
    LLaDA-1.5 & 500  & $.776/.727/.618$ & $.776/.810/.798$ & $+.0830\,[+.0538,+.1122]$ & $+.034^\dagger\,[+.002,+.066]$ \\
    MMaDA-8B  & 500  & $.484/.381/.300$ & $.484/.538/.348$ & $+.1572\,[+.1216,+.1932]$ & $+.054^\dagger\,[+.012,+.096]$ \\
    LLaDA-MoE & 500  & $.778/.706/.568$ & $.778/.780/.764$ & $+.0740\,[+.0464,+.1018]$ & $+.002\,[-.028,+.032]$ \\
    \bottomrule
  \end{tabular}
\end{inlinefloat}

\subsection{\textcolor{red}{Reveal-Policy Composition of Matched-Budget Ensembles}}
\label{sec:portfolio-main}

We evaluate Dream-7B \citep{ye2025dream} on all \(1319\) GSM8K test prompts.
Every \plainred{variant} spends \(256\) sequence evaluations per prompt, averaged over three \textcolor{red}{seed runs}.  \textcolor{red}{The \plainred{variants} are} one deep confidence path, or four \(64\)-action
paths in one batch using confidence, keyed random orders, or a portfolio of confidence,
margin, entropy, and left-to-right (Appendix~\ref{app:portfolio}\textcolor{red}{,
Table~\ref{tab:m180-arms}}).
Four-path \plainred{variants} vote by numeric equality\textcolor{red}{, parser failures never agree, and ties share credit}.  \textcolor{red}{Here the portfolio beats four confidence paths by \(.0665\) on Dream-7B (\(.6476\) against \(.5811\), Table~\ref{tab:m180-arms}) and \(.0561\) on LLaDA-1.5, and one deep confidence path by \(.1439\) on Dream-7B, all at adjusted \(p\le.0002\).}

\textcolor{red}{\paragraph{New problems at \(1{,}024\) evaluations.}
With four full blocked paths on \(1{,}000\) new problems at temperature \(0.2\), the portfolio and the train-chosen mix beat standard self-consistency (four confidence paths) by \(+.0157\) and \(+.0152\) on Dream-7B and \(+.0182\) and \(+.0207\) on
LLaDA-1.5, \(p\le.0041\) (Table~\ref{tab:m215-selfconsistency}).  At its train-tuned
temperature (\(1.0\) for both models), self-consistency matches these untuned mixes on
another \(1{,}000\) new problems (\(-.0005\) to \(-.0047\)).  With both tuned on the same train prompts, the mix
over composition and temperature and self-consistency over six temperatures up to \(1.5\), a third
test on \(1{,}000\) more problems finds the mix ahead on LLaDA-1.5 by \(+.0201\), interval
\((+.0073,+.0331)\), \(p=.0026\), and level on Dream-7B (\(+.0005\)).  A LLaDA-1.5 replication on new
problems keeps the mix fixed.  It beats self-consistency at \(T=0.5\), \(1.0\) and \(1.2\) by \(+.0362\),
\(+.0206\) and \(+.0179\), all \(p\le.0002\).  On the \(1{,}319\) test problems the tuned mix again beats tuned self-consistency on LLaDA-1.5 (\(+.0198\), \(p=.0030\)) and ties on Dream-7B (\(-.0005\)).  Self-consistency with one train-chosen temperature per path is level with the mix on both models (\(+.0065\), \(+.0076\)).  The mix beats one greedy path that spends the same budget on one-step lookahead over four positions instead of voting, by \(+.0339\) and \(+.0432\), \(p\le.0003\).}

\begin{inlinefloat}{table}
  \centering
  \caption{\textcolor{red}{GSM8K accuracy at matched sequence evaluations, \(256\) on the
  \(1{,}319\) test prompts (upper panels) and \(1{,}024\) on three new \(1{,}000\)-problem sets
  (third panel, mixes as first / second set, tuned \(T=1.0\) on the second set only, both tuned on the third) and on the test prompts (bottom panel).}}
  \label{tab:portfolio-arms}
  \scriptsize
  \setlength{\tabcolsep}{4pt}
  \begin{tabular}{llcc}
    \toprule
    & ensemble & Dream-7B & LLaDA-1.5 \\
    \midrule
    \textcolor{red}{no blocks} & \textcolor{red}{four confidence} & \textcolor{red}{\(.5857\)} & \textcolor{red}{\(.5215\)} \\
     & \textcolor{red}{four LTR} & \textcolor{red}{\(.6233\)} & \textcolor{red}{\(.6196\)} \\
     & \textcolor{red}{fixed portfolio} & \textcolor{red}{\(.6445\)} & \textcolor{red}{\(.5776\)} \\
     & \textcolor{red}{train-chosen mix} & \textcolor{red}{\(.6680\)} & \textcolor{red}{\(.6387\)} \\
    \midrule
    \textcolor{red}{blocks of 32} & \textcolor{red}{best single-policy ensemble} & \textcolor{red}{\(.7254\)} & \textcolor{red}{\(.7542\)} \\
     & \textcolor{red}{train-chosen mix} & \textcolor{red}{\(.7443\)} & \textcolor{red}{\(.7647\)} \\
     & \textcolor{red}{one greedy path} & \textcolor{red}{\(.8271\)} & \textcolor{red}{\(.7870\)} \\
    \midrule
    \textcolor{red}{new problems, \(1{,}024\)} & \textcolor{red}{four confidence, \(T=0.2\)} & \textcolor{red}{\(.8802\)} & \textcolor{red}{\(.8357\)} \\
     & \textcolor{red}{four confidence, tuned \(T\)} & \textcolor{red}{\(.8821\)} & \textcolor{red}{\(.8528\)} \\
     & \textcolor{red}{fixed portfolio, \(T=0.2\)} & \textcolor{red}{\(.8958\) / \(.8816\)} & \textcolor{red}{\(.8539\) / \(.8490\)} \\
     & \textcolor{red}{train-chosen mix, \(T=0.2\)} & \textcolor{red}{\(.8954\) / \(.8802\)} & \textcolor{red}{\(.8564\) / \(.8482\)} \\
     & \textcolor{red}{both tuned, four confidence / mix} & \textcolor{red}{\(.8866\) / \(.8871\)} & \textcolor{red}{\(.8441\) / \(.8642\)} \\
    \midrule
    \textcolor{red}{test, \(1{,}024\)} & \textcolor{red}{both tuned, four confidence / mix} & \textcolor{red}{\(.8726\) / \(.8721\)} & \textcolor{red}{\(.8080\) / \(.8278\)} \\
     & \textcolor{red}{one temperature per path} & \textcolor{red}{\(.8657\)} & \textcolor{red}{\(.8203\)} \\
     & \textcolor{red}{one lookahead path} & \textcolor{red}{\(.8383\)} & \textcolor{red}{\(.7847\)} \\
    \bottomrule
  \end{tabular}
\end{inlinefloat}

{\color{red}
\paragraph{Composition.}
A composition assigns one of five policies (confidence, margin, entropy,
left-to-right (LTR), and random) to each of four voting paths.  We compute the voted
accuracy of all \(70\) exactly from recorded single-policy paths (Appendix Table~\ref{tab:m205-compositions}).  They span \(.4393\)--\(.6680\) on
Dream-7B, \(.4713\)--\(.6425\) on LLaDA-1.5, and \(.5816\)--\(.8530\) on
JustGRPO (LLaDA-8B-Instruct trained by GRPO with LTR decoding).
No composition is best everywhere.  Four LTR paths beat the fixed portfolio by
\(.0420\) on LLaDA-1.5 and are best on JustGRPO (\(.8530\)).  We choose
a composition on \(500\) GSM8K train prompts and score it on a test set.  On Dream-7B it beats the fixed portfolio
by \(+.0235\) and the train-chosen single-policy ensemble by
\(+.0447\).  On LLaDA-1.5 the gains are \(+.0611\) and \(+.0191\), all \(p\le.003\)
(Table~\ref{tab:m206-train-choice}).  The \(+.0191\) holds under the planned
parse-failure rule but not when failed paths are left out (\(+.0027\), interval
\((-.0066,.0121)\), Table~\ref{tab:m208-vote-rule}).  In blocks of \(32\), the chosen
composition still beats the train-chosen single-policy ensemble, by \(+.0189\) on Dream-7B and
\(+.0105\) on LLaDA-1.5.  At the same \(256\) evaluations one greedy blocked path
beats every four-path ensemble, and its \(256\) sequential calls take only
\(1.26\times\) and \(1.18\times\) as long as their \(64\) batched calls
(Table~\ref{tab:portfolio-arms} and Appendix~\ref{app:blocked}).  When every path is a full blocked
decode (\(1{,}024\) evaluations per ensemble), the chosen composition beats the train-chosen
single-policy ensemble on Dream-7B (\(+.0096\), \(p=.0066\)), shows no difference on
LLaDA-1.5, and beats the greedy path, which uses a quarter of the evaluations, on both
(Table~\ref{tab:m213-full}).  From two seed runs per policy, the finite-\(k\) vote
formula of Theorem~\ref{thm:vote-geometry} ranks the \(70\) compositions on a third run at Spearman \(.936\)--\(.962\) in four new runs
(Table~\ref{tab:m206-vote-geometry}).}

\subsection{Threshold-Selected States Induce Concentrated Answer Laws}
\label{sec:continuation-main}

MMLU \citep{hendrycks2021mmlu} has four answer options, so the answer
distribution from a partial \textcolor{red}{eight-position} generation can be enumerated directly.  At each model evaluation we normalize the four option-letter logits at the
designated answer position and use this score to select a branching state.  For
each prompt we save the first partial state where one option receives more than
\(65\%\) of this mass while the answer position is still masked.  We include a
model when its highest-scoring option after full generation agrees with the
extracted answer on at least \(90\%\) of parseable prompts.

The analysis starts from \(1000\) prompts per model, is conditional on those
reaching this event, and reports their number as \(n\) in
Table~\ref{tab:continuation}.  From each saved state we generate 32
continuations under greedy token prediction and independently randomized future
reveal order, plus a held-out 33rd.  Here \(\widehat q\) is the fraction of the 32
that end in the option leading at the saved state.

Across four models \(\widehat q\) ranges from \(0.956\) to \(0.992\), all 32
continuations return the same answer in \(91.6\%\)--\(98.0\%\) of saved states,
and the separate 33rd continuation confirms the option that led at the saved
state in \(95.58\%\)--\(99.44\%\) of cases.  \textcolor{red}{Appendix~\ref{app:continuations} compares this agreement with the saved-state option mass (descriptive, since tokens are greedy).}
\textcolor{red}{Unlike the three-slot diameter of
Appendix~\ref{app:m193-trained-graph}, which spans all policies from the root,
this law starts from a dominant option, so wide policy freedom at the root can
coexist with stable answers later in decoding.}

\paragraph{Returning the partial answer.}
A prospective MMLU test on \(4250\) disjoint prompts per model turns the same
threshold into a stopping rule with full-decoding fallback.  The rule uses answers at a
designated position with a fixed option set, as in multiple-choice and classification
tasks.  A masked diffusion model scores that position at every evaluation, so the rule
can stop before revealing it.  On LLaDA-8B and
MMaDA-8B, it reduces mean model evaluations by \(53.1\%\) and \(53.9\%\)
\textcolor{red}{of eight model calls} and
synchronized batch-eight makespan by \(47.1\%\) and \(48.6\%\), while both
models remain within the \textcolor{red}{pre-set} one-point accuracy tolerance relative
to full decoding (Appendix~\ref{app:experiments}).  \textcolor{red}{Stopping after four calls instead
loses \(.0085\) accuracy on LLaDA-8B and ties on MMaDA-8B.}

\section{Related Work}
\label{sec:related}

\textcolor{red}{\textbf{Theory and order.}  Masked diffusion models combine absorbing diffusion
\citep{austin2021d3pm,sahoo2024simple} with blockwise autoregression
\citep{arriola2025blockdiffusion}.  Their theory studies approximation, convergence and schedules
\citep{campbell2022continuous,lou2024discrete,zhang2025convergence,chen2024convergence,liang2025absorb,li2025breaking,chen2026optimalschedules}.
Incompatible conditionals make causal composition policy-dependent
\citep{arnold1989compatible,heckerman2000dependency,wang2019bertmrf}, and trained masked models
are measurably incompatible \citep{young2023inconsistencies,torroba2023deriving,shih2022anyorder}.
Order work averages permutations, compares insertion orders or derives one rule's sequence law
\citep{hoogeboom2022ardm,chan2020generationorder,turok2026duel}.  We characterize the whole
answer-level reachable set.}  The answer map also treats textually different completions as
equivalent when the task extractor assigns the same answer.

\textcolor{red}{\textbf{Reveal policies.}  Decoders reveal confident positions or remask uncertain
ones \citep{ghazvininejad2019maskpredict,nie2025llada,wang2025remdm}.  Others rank margins or learned
scores, plan, look ahead, calibrate, or learn the order and schedule
\citep{zheng2024rdm,kim2025trainworst,asano2026wheretounmask,zhang2026generationorder,bu2026dprm,peng2025p2,peng2026papl,lee2025lookahead,liu2026poke,huang2025uncode,cao2026soar,infogain2026,schedulingthoughts2026,hong2026upo,jazbec2025learning,chen2025dultra,goodunmasking2026,randomremasking2026,wainwright2026datageometry}.
Each non-remasking rule is one point of \(\mathcal R(s)\).  RL training \citep{tang2026wd1,xie2025sapo,oba2026dispo,he2025mdpo,zhao2025d1}
moves \(\mathcal R(s)\) itself.  Compute-matched
audits find rankings change with budget \citep{shah2026care,frkovic2026reevaluating}, so we match evaluations
on trained models.}

\textcolor{red}{\textbf{Voting.}  HEX and BlockBatch combine paths with different block sizes
\citep{lee2025hex,wu2026blockbatch}.  Other ensembles vote over intermediate predictions, re-decoded
tokens, models, prompts or repelled samples
\citep{wang2025timefeature,feng2026dvoting,yun2026tie,naik2023divse,helcig2026selfrepulsive}.
We compare policy mixes with self-consistency at a fixed budget \citep{wang2023selfconsistency}.
Theorem~\ref{thm:vote-geometry} scores such mixed juries exactly
\citep{boland1989majority,kanazawa1998brief}.}

\textcolor{red}{\textbf{Stopping and control.}  Early-answer, parallel and stability-based decoders
change when tokens commit \citep{li2025diffusion,wu2025fastdllm,israel2025apd,lee2026c4,kim2025klass,oba2026surelock,wei2025slowfast}.
Autoregressive LLMs stop on answer stability
\citep{aggarwal2023adaptive,fu2024certaindex,yang2026deer}.  Our stopping rule acts on answers,}
by pairing threshold selection with full-decoding fallback\textcolor{red}{.  Our programs are
constrained MDPs \citep{altman1999constrained}.}

\section{Conclusion}
\label{sec:conclusion-main}

\textcolor{red}{The reveal policy is part of a masked diffusion decoder.  With the same predictions, completed
outputs depend on the policy exactly when the predictions are incompatible.  We characterize the reachable
answer distributions as a polytope and give exact programs for choosing a policy under an evaluation budget on finite graphs.  In a two-field construction, information beyond
current marginals carries value that confidence ordering misses.  On trained models, confidence ordering beats
random reveal across four models, and exact planning beats confidence ordering on most measured graphs.  With
both tuned, mixing reveal policies beats self-consistency on LLaDA-1.5 and ties self-consistency that tunes
each path's temperature.  For multiple-choice answers, a prospective test of threshold stopping halves MMLU
model evaluations within the pre-set accuracy tolerance.}

\clearpage
\appendix

\bibliographystyle{iclr2027_conference}
\bibliography{references}

\clearpage
\section{AI Assistance}
\label{sec:ai-assistance}
In this work, we used generative AI tools for polishing the writing and implementing methods.
We have reviewed all AI-assisted work.
\section{Proofs and Extensions for Reachable Answer Laws}
\label{sec:evidence-sprt}

\paragraph{Reachable-law proof.}
We first prove Theorem~\ref{thm:reachable-answer-law} and its stated
consequences.  The proof records exactly where random policy choices and
outcome-dependent continuation policies generate the convex recursion.

\begin{proof}[Proof of Theorem~\ref{thm:reachable-answer-law}]
Induct on the number \(m(s)\) of unrevealed positions.  If \(m(s)=0\), the completed
sequence is \(x\), no decision remains, and its answer law is the point mass
\(\mathbf e_{A(x)}\).  This proves
\eqref{eq:reachable-answer-terminal}.

Suppose the claim holds below horizon \(m\), and let \(m(s)=m>0\).  Fix an
admissible policy \(\pi\).  At \(s\), its independent random draw selects a first
position \(i\in\mathcal I_{\mathrm v}(s)\) with probabilities \(\alpha_i\).  Conditional on
selecting \(i\) and observing \(y\in\mathcal X_i^+(s)\), the policy subtree is
an admissible reveal policy from \(s_{+}(i,y)\).  Write its answer law as
\(r_{i,y}\in\mathcal R(s_{+}(i,y))\).  The law of total probability gives
\[
\operatorname{Law}_{\pi}(A(X)\mid s)
=\sum_i\alpha_i\sum_{y\in\mathcal X_i^+(s)}K_i(y\mid s)r_{i,y}.
\]
It therefore belongs to the right-hand side of
\eqref{eq:reachable-answer-recursion}.

Conversely, take any point on that right-hand side.  By the definition of a
convex hull, it is a finite mixture of vectors
\(q_\ell=\sum_{y\in\mathcal X_{i_\ell}^+(s)}
K_{i_\ell}(y\mid s)r_{\ell,y}\), where
\(r_{\ell,y}\in\mathcal R(s_{+}(i_\ell,y))\).  Choose a reveal policy
attaining each \(r_{\ell,y}\), randomly choose the mixture component \(\ell\),
reveal \(i_\ell\), and after observing \(y\) continue with the chosen branch policy.
Closure under random policy choices and outcome-dependent continuation policies makes this policy
admissible, and its terminal answer law is the desired mixture.  This proves
the reverse inclusion and hence \eqref{eq:reachable-answer-recursion}.

At a viable state, at least one retained action has only viable
positive-probability successors, so induction also gives nonemptiness.  For
the polytope claim, the terminal set is a singleton polytope.  Inductively, for
fixed \(i\), the set inside braces in
\eqref{eq:reachable-answer-recursion} is a weighted Minkowski sum of finitely
many positive-support child polytopes and is therefore a polytope.  The convex
hull of their finite union is again a convex polytope.
\end{proof}

\paragraph{Support functions and disagreement.}
For a terminal state,
\(h_x(v)=\langle v,\mathbf e_{A(x)}\rangle=v_{A(x)}\).  A linear functional
has the same maximum over a set and its convex hull.  Applying this fact to
\eqref{eq:reachable-answer-recursion}, then optimizing the branch choices
\(r_y\) independently, gives
\[
\begin{split}
h_s(v)
&=\max_{i\in\mathcal I_{\mathrm v}(s)}
\max_{\{r_y\}}\sum_{y\in\mathcal X_i^+(s)}
 K_i(y\mid s)\langle v,r_y\rangle\\
&=\max_{i\in\mathcal I_{\mathrm v}(s)}
\sum_{y\in\mathcal X_i^+(s)}K_i(y\mid s)h_{s_{+}(i,y)}(v),
\end{split}
\]
This is the single-position specialization of
\eqref{eq:reachable-support-bellman}.  The general finite-action form replaces
\(i\) by \(u\), \(y\) by \(s'\), and \(K_i\) by \(T_u\).  Maxima exist because
the reachable sets are compact polytopes.

\paragraph{Unconstrained optimal control.}
The same induction applies to a general terminal utility \(U\).  Consider any
observed history ending at state \(s\), and let \(q(i)\) be the policy's
conditional distribution over eligible next positions.  By the induction
hypothesis, its conditional value is at most
\[
\sum_i q(i)\sum_y K_i(y\mid s)V_U^*(s_{+}(i,y))
=\sum_iq(i)Q_U^*(s,i)\leq\max_iQ_U^*(s,i)=V_U^*(s).
\]
A state-action value here is
\(Q_U^*(s,i)=\sum_yK_i(y\mid s)V_U^*(s_+(i,y))\).
A fixed maximizing action followed by maximizing child policies attains equality.
Thus previous history and independent randomization only form convex mixtures
of the same state-action values.  They cannot exceed the maximum.  Finite action
sets make the argmax nonempty, and any fixed tie rule gives one deterministic
state-Markov optimizer.  On the explicit reachable-state graph, each transition
is evaluated once and each state stores one value and action, giving the stated
\(O(E)\) time and \(O(N)\) memory bounds.

\paragraph{Cost-constrained extension.}
For Theorem~\ref{thm:exact-reveal-control}, enlarge the model to finite
decision states \(\mathcal D\) and disjoint terminal states \(\mathcal Z\) on
a finite directed acyclic graph (DAG).  Each terminal state \(z\) has answer \(A(z)\) and bounded utility
\(U(z)\).  Each action \(u\in\mathcal U(s)\) has a known kernel
\(T_u(s'\mid s)\) and integer model-evaluation cost \(c(s,u)\ge0\).  A
multi-position action uses its specified joint transition kernel directly.
For hard-budget control, \(\mathcal U_b(s)\) contains the actions that cost at
most \(b\) and, after every positive-probability successor \(s'\), leave some
policy that completes with realized future cost at most \(b-c(s,u)\).  The
theorem considers augmented states \((s,b)\) for which this set is nonempty.
Let \(N=|\mathcal D\cup\mathcal Z|\), and let \(E\) count the nonzero
state--action--successor arcs.

The answer-law--cost set has the recursion
\begin{align}
\mathcal P(z)&=\{(\mathbf e_{A(z)},0)\},\\
\mathcal P(s)&=\operatorname{conv}\!\bigcup_{u\in\mathcal U(s)}
\left\{\left(\sum_{s'}T_u(s'\mid s)r_{s'},
c(s,u)+\sum_{s'}T_u(s'\mid s)C_{s'}\right):
(r_{s'},C_{s'})\in\mathcal P(s')\right\}.
\label{eq:answer-law-cost-recursion}
\end{align}
The same backward induction as Theorem~\ref{thm:reachable-answer-law} proves
this identity.  It starts from one terminal pair, forms finite weighted
Minkowski sums at each action, and takes their finite convex hull.  Thus
\(\mathcal P(s)\subseteq\Delta(\mathcal A)\times\mathbb R_+\) is a compact
convex polytope.

For the pathwise claim, induct in reverse DAG order and over remaining budget.
Any feasible first action \(u\in\mathcal U_b(s)\) has \(c(s,u)\le b\), and
after its specified transition the child policy has budget \(b-c(s,u)\).
The induction hypothesis gives
Equation~\eqref{eq:budgeted-bellman}.  A maximizing action followed by maximizing
child policies attains its value.  Feasibility makes the maximization nonempty
at every augmented decision state under consideration.  The augmented graph
has at most \((\bar B+1)N\) states and \((\bar B+1)E\) transitions.  The
corresponding bounds are \(O((\bar B+1)E)\) time and
\(O((\bar B+1)N)\) memory.  They are pseudo-polynomial when \(\bar B\) is
binary encoded.

For a feasible expected-cost budget, let \(x_{s,u}\) be the expected number of
visits to \((s,u)\) and let \(q_z\) be the terminal mass at \(z\).  The exact
occupancy program is
\begin{align}
\max_{x,q\ge0}\quad&\sum_{z\in\mathcal Z}q_zU(z)\\
\text{subject to}\quad
\sum_{u\in\mathcal U(s)}x_{s,u}
-\sum_{w\in\mathcal D}\sum_{u\in\mathcal U(w)}x_{w,u}T_u(s\mid w)
&=\mathbf 1\{s=s_0\},\qquad s\in\mathcal D,
\label{eq:answer-cost-flow-conservation}\\
q_z&=\sum_{w\in\mathcal D}\sum_{u\in\mathcal U(w)}
x_{w,u}T_u(z\mid w),
\label{eq:answer-cost-terminal-mass}\\
\sum_{s\in\mathcal D}\sum_{u\in\mathcal U(s)}
c(s,u)x_{s,u}&\le B.
\label{eq:answer-cost-occupancy-lp}
\end{align}
Every causal policy induces a feasible occupancy.  Conversely, normalizing the
outgoing occupancy at each visited state defines a randomized Markov policy with
the same flow.  Induction through the DAG proves equality of its occupancy.

Strong finite-dimensional linear-program duality gives
Equation~\eqref{eq:expected-budget-dual}.  For fixed \(\lambda\), reverse
topological order gives the least feasible dual value through the displayed
Bellman recursion.  The flow polytope defined by the conservation constraints
in Eqs.~\eqref{eq:answer-cost-flow-conservation}--\eqref{eq:answer-cost-terminal-mass}
alone, before imposing the cost cap in
Eq.~\eqref{eq:answer-cost-occupancy-lp}, is the convex hull of the finitely
many deterministic Markov policy occupancies
\citep{altman1999constrained}.  The cost-capped polytope itself need not have
deterministic vertices, which is exactly why the two-policy mixture below can
be required.  To prove the vertex characterization, let \(x\) be feasible for
the conservation constraints with \(x_{s,u_1}>0\) and \(x_{s,u_2}>0\) for two
distinct actions at some state \(s\).  If a successor \(s'\) of \(s\) had zero
occupancy, then \(T_{u_1}(s'\mid s)=T_{u_2}(s'\mid s)=0\), because otherwise
\(s'\) would receive positive inflow from \(x_{s,u_1}\) or \(x_{s,u_2}\); so
every successor whose inflow the following perturbation changes already has
positive occupancy.  Shift \(\pm\tau\) of mass between \(u_1\) and \(u_2\)
and propagate the resulting inflow change downstream in DAG order, splitting
the change at each affected state in proportion to that state's existing
positive outgoing shares, and into \(q_z\) at affected terminal states.  Each
perturbed coordinate is a fixed multiple of a coordinate that is already
positive, so for all small \(\tau>0\) both perturbations remain nonnegative
and satisfy the same conservation constraints, and \(x\) is their midpoint.
Hence \(x\) is not a vertex, so every vertex uses one action at each visited
state, that is, it is a deterministic Markov occupancy.  The flow polytope is
bounded on a finite DAG, so it equals the convex hull of these finitely many
vertices.  Reducing to their cost--utility
pairs leaves one normalization equality and one cost constraint.  An optimal
basic feasible solution therefore uses one policy when the cost constraint is
slack and at most two when it binds.  Both components maximize the same
cost-penalized objective at an optimal multiplier.

For countdown lookahead, fix a state-budget Markov baseline \(\pi_0\) that is
defined and feasible from every reachable \((s,b)\).  Its exact budget-indexed
value table \(W_0\) is assumed available or precomputed.  Let
\(\mathcal T_B\) denote the maximization on the right-hand side of
Equation~\eqref{eq:budgeted-bellman}, acting on budget-indexed values, and
define \(W_h=\mathcal T_BW_{h-1}\).  Induction on \(h\) proves that \(W_h\) is
the optimum over policies that control the next \(h\) decisions and then follow
\(\pi_0\).  At every \((s,b)\), the baseline action distribution is supported
on feasible actions.  The maximization therefore dominates its baseline convex
combination, so \(\mathcal T_BW_0\ge W_0\).  Monotonicity of
\(\mathcal T_B\) yields \(W_{h+1}\ge W_h\).  The recursion equals exact
budgeted Bellman once \(h\) reaches the remaining DAG depth.

Let \(N_h\) and \(E_h\) count the nodes and nonzero arcs in the
budget-augmented depth-\(h\) lookahead graph.  With constant-time lookup of
\(W_0\), memoization uses \(O(E_h)\) time and \(O(N_h)\) memory.  These bounds
exclude construction and storage of \(W_0\).  Let \(\widetilde W_0\) be a supplied leaf approximation with
\(\lVert\widetilde W_0-W_0\rVert_\infty\le\eta\), and let
\(\widetilde\pi_h\) be the depth-\(h\) policy obtained by backing up
\(\widetilde W_0\) and taking the resulting maximizing actions.  Bellman
nonexpansiveness gives
\(\lVert\mathcal T_B^h\widetilde W_0-W_h\rVert_\infty\le\eta\).
For any fixed depth-\(h\) policy, replacing its exact leaf values by
\(\widetilde W_0\) changes its root value by at most \(\eta\).  Comparing
the approximate values of \(\widetilde\pi_h\) and the exact restricted
optimizer therefore yields
\[
0\le W_h(s,b)-J_h(\widetilde\pi_h;s,b,W_0)\le2\eta,
\]
where \(J_h(\pi;s,b,W_0)\) is the value of controlling the next \(h\)
decisions with \(\pi\) and then following \(\pi_0\).  Thus the
\emph{depth-\(h\) restricted-class regret} of the induced countdown policy is
at most \(2\eta\); the bound does not compare against policies that control
more than \(h\) decisions.  The leaf-value tolerance \(\eta\) is a separate
quantity from the level \(\epsilon\) used in Section~\ref{sec:evidence-main}
and in the corollary proof below.

We now prove Corollary~\ref{cor:marginal-only-control}, stated in
Section~\ref{sec:evidence-main}.
\begin{proof}[Proof of Corollary~\ref{cor:marginal-only-control}(i)]
Use two positions, \(U(x_1,x_2)=\mathbf 1\{x_1=x_2\}\), and in both fields set
\(K_1(1\mid\varnothing)=0.8\) and
\(K_2(1\mid\varnothing)=0.3\).  In field A, after position 1 is revealed first,
position 2 copies it with probability \(1-\epsilon\).  After position 2 is
first, position 1 anti-copies it with that probability.  Field B swaps these
two continuation rules.  Thus A's first-action values are
\((1-\epsilon,\epsilon)\), B's are \((\epsilon,1-\epsilon)\), and their unique
maximizers are opposite.  Current confidence is \(0.8\) at position 1 and
\(0.7\) at position 2, so deterministic confidence strictly chooses position 1
and incurs regret \(1-2\epsilon\) in field B.  A marginal-only rule must choose
position 1 with the same probability \(\rho\) in both fields.  Its regrets are
\((1-2\epsilon)(1-\rho)\) and \((1-2\epsilon)\rho\).  Their maximum is at least
\((1-2\epsilon)/2\).
\end{proof}

For distributions on a finite set,
\[
\tfrac12\lVert r-r'\rVert_1
=\max_{C\subseteq\mathcal A}\{r(C)-r'(C)\}.
\]
The collection of subsets is finite, so maximizing over \(r,r'\) and \(C\)
may be reordered.  The two distributional optimizations separate:
\[
\begin{split}
D_{\mathrm{TV}}(s)
&=\max_{C\subseteq\mathcal A}
\left\{\max_{r\in\mathcal R(s)}\langle\mathbf 1_C,r\rangle
+\max_{r'\in\mathcal R(s)}\langle-\mathbf 1_C,r'\rangle\right\}\\
&=\max_{C\subseteq\mathcal A}
\{h_s(\mathbf 1_C)+h_s(-\mathbf 1_C)\},
\end{split}
\]
proving the support-function representation of \(D_{\mathrm{TV}}\) displayed in
Section~\ref{sec:evidence-main}.  Likewise,
\[
\sup_{r\in\mathcal R(s)}(1-r(a))
=1-\inf_{r\in\mathcal R(s)}r(a)
=1+h_s(-\mathbf 1_{\{a\}}),
\]
which proves \eqref{eq:reachable-disagreement}.  Finally, all admissible
reveal policies induce the same answer law exactly when \(\mathcal R(s)\) is a
singleton.  A nonempty set has total-variation diameter zero exactly when all
of its elements coincide.  This establishes the equivalence with answer-law
policy invariance, not with compatibility of the reveal kernels.  No step
requires the common law to be a point mass.  A singleton
\(\mathcal R(s)=\{q\}\) may have \(q_a<1\) for every answer \(a\).

\paragraph{Common-joint sufficient condition.}
Suppose there is a joint distribution \(Q\) on completed sequences and a
positive-probability start state.  Call a state reachable when it has positive
probability under some admissible policy from that start.  Suppose that for
every such \(s\), every eligible \(i\), and every
\(y\in\mathcal X_i^+(s)\),
\[
K_i(y\mid s)=Q(X_i=y\mid s),\qquad
Q(\mathord\cdot\mid s_{+}(i,y))=Q(\mathord\cdot\mid s,X_i=y).
\]
For any completion distribution \(P\), write \(A_{\#}P\) for the answer
distribution obtained by applying the extractor \(A\).  Define
\(q_s=A_{\#}Q(\mathord\cdot\mid s)\).  At a terminal completion \(x\),
\(q_x=\mathbf e_{A(x)}\).  If each positive-support child satisfies
\(\mathcal R(s_{+}(i,y))=\{q_{s_{+}(i,y)}\}\), then for every first action \(i\),
\[
\sum_{y\in\mathcal X_i^+(s)}K_i(y\mid s)q_{s_{+}(i,y)}
=\sum_{y\in\mathcal X_i^+(s)}Q(X_i=y\mid s)
 A_{\#}Q(\mathord\cdot\mid s,X_i=y)
=A_{\#}Q(\mathord\cdot\mid s)=q_s.
\]
Backward induction in \eqref{eq:reachable-answer-recursion} therefore yields
\(\mathcal R(s)=\{A_{\#}Q(\mathord\cdot\mid s)\}\) at every reachable state.
This is the usual deferred-decisions implication from a common joint law; in
masked diffusion the same implication appears as
\citet[Prop.~3]{hayakawa2026maskgit} for exact conditionals with
single-position, temperature-free reveals, and in the zero-model-error
exactness statement for parallel reveals of \citet{benhamu2025ebsampler}.

The implication is only sufficient after applying \(A\).  Distinct policies
may induce different completion laws that have the same pushforward through
\(A\).  In the extreme, a constant extractor makes \(\mathcal R(s)\) a
singleton for arbitrary, potentially incompatible reveal kernels.  Answer-law
policy invariance therefore has no converse to kernel compatibility without
further assumptions on \(A\).

\begin{table}[t]
\centering
\small
\setlength{\tabcolsep}{4pt}
\caption{What can be learned from repeated generations at a fixed partial
state.  Every statement is scoped to the specified token kernels and policy
family.}
\label{tab:answer-law-identification}
\begin{tabular}{p{0.30\linewidth}p{0.63\linewidth}}
\toprule
Observed data & Identified quantity or bound \\
\midrule
Independent completed generations under one fixed policy \(\pi\) &
Estimate \(r_{s,\pi}\), including its probability for each answer. \\
Two or finitely many sampled policies &
The population pairwise TV distances, and their maximum, lower-bound
\(D_{\mathrm{TV}}(s)\).  Empirical distances converge to these quantities,
while finite samples require uncertainty intervals. \\
All admissible policies or exact optimization with known kernels &
Determine \(\delta_a(s)\), the largest probability any policy assigns away
from \(a\). \\
External reference answers &
Evaluate correctness for the sampled laws. Claims about every policy still depend on
policy coverage. \\
\bottomrule
\end{tabular}
\end{table}

\begingroup\color{red}
\subsection{When the Reveal Policy Matters, Voting, Stopping, and Robustness}
\label{app:policy-props}

\paragraph{What each result builds on.}
Table~\ref{tab:contributions} lists, for each formal result, the standard tool it
uses, what is specific to reveal control, and which experiment tests it.

\begin{table}[h]
  \centering
  \caption{Formal results: the tool each builds on, what is specific to reveal
  control, and the experiment that tests it.}
  \label{tab:contributions}
  \scriptsize
  \setlength{\tabcolsep}{3pt}
  \begin{tabular}{p{0.15\linewidth}p{0.24\linewidth}p{0.33\linewidth}p{0.22\linewidth}}
    \toprule
    result & builds on & specific to reveal control & tested by \\
    \midrule
    Thm.~\ref{thm:reachable-answer-law} & dynamic programming; convex achievable sets of constrained MDPs \citep{altman1999constrained} & the answer-law polytope of causal randomized reveal policies, its recursion, and the one-point case & exact three-slot graphs (Fig.~\ref{fig:m194-reachable}) \\
    Thm.~\ref{thm:exact-reveal-control} & Bellman and occupancy programs \citep{altman1999constrained} & hard per-generation and expected evaluation budgets on the reveal graph & finite-state benchmark (App.~C.1); \textcolor{red}{exact planning on trained kernels (Table~\ref{tab:m193-policies})} \\
    Cor.~\ref{cor:marginal-only-control}(i)--(ii) & value-of-information constructions & current marginals cannot identify the best reveal, and revealed history can index the response structure & \textcolor{red}{trained kernels: a fitted rule from current marginals and utility leaves \(.0024\)--\(.0058\) to exact control (App.~\ref{app:m193-trained-graph})} \\
    Thm.~\ref{thm:policy-matters}(i) & compatible conditionals \citep{arnold1989compatible} & every reveal policy gives the same outputs exactly when the conditionals are compatible & --- \\
    Thm.~\ref{thm:policy-matters}(ii) & inclusion of policy classes & reachable sets nest in block length; block size one gives one law & consistency check: identical outputs at \(B=1\) (Table~\ref{tab:exposure}) \\
    Thm.~\ref{thm:policy-matters}(i)(c),(iii)--(iv) & telescoping over swapped reveals; hybrid (total-correlation) bound & output spread bounded by order effects, zero exactly when compatible & lower-bound tightness on three-slot graphs; upper bound loose at full length \\
    Thm.~\ref{thm:vote-geometry}(a),(f),(g) & multilinearity of the plurality vote & deterministic policies suffice; mixing policies can strictly beat every single policy & Tables~\ref{tab:m205-compositions}--\ref{tab:m206-train-choice} \\
    Thm.~\ref{thm:vote-geometry}(b)--(e),(h) & jury theorems, including heterogeneous voters \citep{boland1989majority,kanazawa1998brief}, and plurality concentration \citep{list2001epistemic,chen2024morellmcalls} & exact finite-\(k\) credit and its limit when each voter's answer law is chosen through its reveal policy & Table~\ref{tab:m206-vote-geometry}; real ensembles (Table~\ref{tab:predict-real}) \\
    Prop.~\ref{prop:stopping} & optimal stopping & stopping as one more reveal-graph action, with a loss bound and a continuation certificate (vi) & average gap only (Table~\ref{tab:continuation}) \\
    Prop.~\ref{prop:kernel-stability} & simulation lemma \citep{kearns2002near}; Hoeffding bound & carried to reachable sets, sensitivity quantities, and measured graphs & Table~\ref{tab:p5-kernel-check} \\
    \bottomrule
  \end{tabular}
\end{table}

\paragraph{Standing conventions.}
We use the notation of Section~\ref{sec:evidence-main}.  We also make
explicit the following structure, which the decoders of
Section~\ref{sec:experiments-main} satisfy.
\begin{enumerate}
\item[(S1)] \emph{Revealed assignment.}  Every state \(s\) carries a partial
assignment \(\xi(s)\), a map from the set \(\operatorname{dom}\xi(s)\subseteq\mathcal I\)
of revealed positions to tokens.  Eligible positions are unrevealed,
\(\mathcal I(s)\cap\operatorname{dom}\xi(s)=\varnothing\), and a reveal only
extends the assignment:
\(\xi(s_+(i,y))=\xi(s)\cup\{i\mapsto y\}\).  A state is terminal exactly when
\(\operatorname{dom}\xi(s)=\mathcal I\), and it is identified with the completed
sequence \(x=\xi(s)\).
\item[(S2)] \emph{Internal variables.}  Apart from \(\xi(s)\), a state may
contain internal variables (a step counter, a block pointer, cached
activations, a record of reveal order).  The successor \(s_+(i,y)\) is a
deterministic function of \((s,i,y)\), and \(K_i(\cdot\mid s)\) depends on the
past only through \(s\) (the Markov property).  \(K_i\) denotes the law the
decoder actually samples from, after temperature, nucleus truncation, or
\(\arg\max\); a greedy decoder has point-mass kernels.
\item[(S3)] \emph{Finiteness.}  The state graph is finite.  Since each reveal
removes one unrevealed position, \(m(s)=L-|\operatorname{dom}\xi(s)|\) strictly
decreases along every path, so the graph is acyclic and a path visits each
state at most once.
\end{enumerate}
An admissible policy \(\pi\) from \(s\) assigns to every finite history
\(h=(s,i_1,y_1,\ldots,i_t,y_t)\) ending at a nonterminal state \(s_t\) a
distribution \(\pi(\cdot\mid h)\) on \(\mathcal I(s_t)\), uses private
randomness independent of the token draws, and completes with probability one.
After a history \(h\) ending at \(s_t\), the remainder of \(\pi\) is a policy
from \(s_t\), which we call the continuation of \(\pi\) after \(h\).  Write
\(P_{s,\pi}\) for the law of the completed sequence \(X\), so that
\(r_{s,\pi}=A_{\#}P_{s,\pi}\), and for a partial assignment \(\xi\) write
\(E(\xi)=\{x\in\prod_i\mathcal X_i: x_j=\xi(j)\ \forall j\in\operatorname{dom}\xi\}\).
A state \(s\) is \emph{reachable from} \(s_0\) when some admissible policy from
\(s_0\) visits it with positive probability.  For distributions \(p,p'\) on a
finite set, \(\mathrm{TV}(p,p')=\tfrac12\lVert p-p'\rVert_1
=\max_C\{p(C)-p'(C)\}\).

\paragraph{Viable actions.}
We use four facts.
(V1) From a viable state there is a deterministic admissible policy.
(V2) From a nonviable state every policy fails to complete with positive
probability.
(V3) If \(\pi\) is admissible from \(s_0\), then with probability one every
visited state is viable and every action taken is viable at its state.
(V4) A state \(s\) is reachable from a viable \(s_0\) if and only if there is a
path \(s_0=t_0,t_1,\ldots,t_n=s\) with \(t_{\ell+1}=t_{\ell,+}(i_\ell,y_\ell)\),
\(i_\ell\in\mathcal I_{\mathrm v}(t_\ell)\), and \(K_{i_\ell}(y_\ell\mid t_\ell)>0\).
In particular, if \(s\) is reachable and \(i\in\mathcal I_{\mathrm v}(s)\) and
\(K_i(y\mid s)>0\), then \(s_+(i,y)\) is reachable.

\emph{Proofs.}  (V1) At a viable nonterminal state choose a fixed viable action.  Its
positive-probability successors are viable and have one fewer unrevealed
position, so induction on \(m\) completes the output.
(V2) Induct on \(m(s)\); terminal states are viable, so \(m(s)\ge1\).  If
\(\mathcal I(s)=\varnothing\) the policy cannot act.  Otherwise, by the
definition of viability, every eligible \(i\) has a successor
\(s_+(i,y)\) that is nonviable and has \(K_i(y\mid s)>0\).  The policy picks
some \(i\) with probability \(\alpha_i>0\), reaches such a successor with
probability \(\alpha_iK_i(y\mid s)>0\), and by the induction hypothesis its
continuation from there fails with positive probability.
(V3) If a positive-probability history ending at \(s\) put positive probability
on a nonviable action, some nonviable successor would be visited with positive
probability, and by (V2) and the Markov property (S2) the policy would fail
with positive probability.
(V4) If \(s\) is visited with positive probability, some positive-probability
history reaches it, and by (V3) its actions are viable.  Conversely, given such a
path, follow its actions while on the path and use (V1) off the path.  Every
off-path state entered is a positive-probability successor of a viable action,
hence viable, so the policy is admissible and visits \(s\) with probability at
least \(\prod_\ell K_{i_\ell}(y_\ell\mid t_\ell)>0\).

\subsubsection{When the reveal policy matters}
\label{app:policy-matters}

Theorem~\ref{thm:policy-matters} states when the reveal policy can change the output.  This happens exactly when the conditionals are incompatible.  The effect grows with block length, and local order effects control its size.  We first define the block decoders and the order-effect quantities the theorem uses.

\begin{definition}[Block-restricted decoder]
\label{def:block-decoder}
Fix a base decoder satisfying (S1)--(S3) in which every unrevealed position
\(i\) of every nonterminal state \(s\) has a kernel \(K_i(\cdot\mid s)\) and a
successor map \(s_+(i,\cdot)\), and in which neither depends on the block
length.  For an integer \(B\ge1\), let
\(\beta^B_k=\{(k-1)B+1,\ldots,\min(kB,L)\}\), let \(p^*(s)\) be the smallest
unrevealed position, and let \(\mathcal I_B(s)\) be the unrevealed positions of
the block \(\beta^B_k\ni p^*(s)\).  The \(B\)-decoder reveals one position of
\(\mathcal I_B(s)\) per model evaluation.  Write \(\mathcal R_B(s)\) for its
reachable answer-law set and \(D^B_{\mathrm{TV}},\delta^B_a,h^B_s\) for the
corresponding quantities of Section~\ref{sec:evidence-main}.
\end{definition}

In the decoder of Section~\ref{sec:exposure-main}, each evaluation predicts
every masked position from the revealed tokens.  The block length only
restricts which prediction may be written, so the kernels do not depend on
\(B\).  This independence is the key assumption below.

\paragraph{Order effects.}
Part (i)(c) and parts (iii)--(iv) use two conditions beyond (S1)--(S3).  Part (iv)
further uses (A2m) of Appendix~\ref{app:multi-reveal}.
\begin{enumerate}
\item[(A1)] \emph{Order-free states.}  A state is its revealed partial
assignment, so \(s_+(i,y_i)_+(j,y_j)=s_+(j,y_j)_+(i,y_i)\), and for every masked
position \(a\) the kernel \(K_a(\cdot\mid s)\) is defined.  It is the law from
which \(x_a\) would be drawn if \(a\) were revealed at \(s\), after any
temperature or truncation the sampler applies.  This excludes internal
variables that depend on the reveal order.
\item[(A2)] \emph{Single reveals with stable eligibility.}  Each action reveals
one position, \(\mathcal I(s)\) depends only on which positions are revealed,
\(j\in\mathcal I(s_+(i,y))\) for all \(y\) whenever \(i\neq j\) are both in
\(\mathcal I(s)\), and every eligible action is viable.  Unrestricted and
semi-autoregressive block decoders satisfy (A2).
\end{enumerate}
Let \(\mu_{s,\pi}\) be the completed-output law of \(\pi\) from \(s\) and
\(D^X(s)=\max_{\pi,\pi'}\mathrm{TV}(\mu_{s,\pi},\mu_{s,\pi'})\), the diameter of
Theorem~\ref{thm:reachable-answer-law} with \(A\) the identity.  By data
processing, \(D_{\mathrm{TV}}(s)\le D^X(s)\) for every answer map.  For
\(i\neq j\in\mathcal I(s)\) define the two-step laws and the
\emph{commutator}
\[
P^{ij}_s(y_i,y_j)=K_i(y_i\mid s)K_j\bigl(y_j\mid s_+(i,y_i)\bigr),
\qquad
c_{ij}(s)=\mathrm{TV}\bigl(P^{ij}_s,P^{ji}_s\bigr),
\]
both written on the pair \((y_i,y_j)\), and
\(\kappa(s)=\max_{i\neq j\in\mathcal I(s)}c_{ij}(s)\), with \(\kappa(s)=0\) when
\(|\mathcal I(s)|\le1\).  Under a compatible field both two-step laws equal
\(Q(X_i,X_j\mid s)\), so every commutator vanishes.  For a function \(F\) on
states write \(\bar F_i(s)=\sum_yK_i(y\mid s)F(s_+(i,y))\).

\begin{theorem}[When the reveal policy matters]
\label{thm:policy-matters}
Assume (S1)--(S3) and let \(s_0\) be viable.
\begin{enumerate}
\item[(i)] \emph{Compatibility.}  Let \(A\) be injective on the set
of completed sequences that some admissible policy from \(s_0\) produces with
positive probability (for example, \(A\) the identity).  The following are
equivalent.
\begin{enumerate}
\item[(a)] Every admissible policy from \(s_0\) induces the same
completed-sequence law; equivalently \(\mathcal R(s_0)\) is a singleton.
\item[(b)] There is a distribution \(Q\) on \(\prod_i\mathcal X_i\) with
\(Q(E(\xi(s_0)))>0\) such that, for every state \(s\) reachable from \(s_0\),
every viable action \(i\in\mathcal I_{\mathrm v}(s)\), and every
\(y\in\mathcal X_i\),
\begin{equation}
K_i(y\mid s)=Q\bigl(X_i=y\mid E(\xi(s))\bigr).
\label{eq:compat-condition}
\end{equation}
\end{enumerate}
Under (b), \(Q(E(\xi(s)))>0\) at every reachable \(s\), and every admissible
policy from a reachable \(s\) has completed-sequence law
\(Q(\cdot\mid E(\xi(s)))\).  In particular the common law in (a) is
\(Q(\cdot\mid E(\xi(s_0)))\), which is therefore the same for every \(Q\)
satisfying (b), and \(Q=P_{s_0,\pi}\) satisfies (b).  Consequently, if (a)
holds, two reachable states with the same revealed assignment have the same
kernel at every position that is viable at both: internal variables cannot
affect the prediction at a reachable state except through the revealed tokens.
Under (A1)--(A2), (a) and (b) are also equivalent to
(c) \(\kappa(s')=0\) at every state \(s'\) reachable from \(s_0\); moreover \(\kappa(s')>0\) at a
reachable \(s'\) implies \(D^X(s_0)>0\).
\item[(ii)] \emph{Block length.}  For the \(B\)-decoders of Definition~\ref{def:block-decoder}, every state is viable and every
admissible \(B\)-policy uses exactly \(m(s)\) model evaluations from \(s\) on
every path.  Moreover:
\begin{enumerate}
\item[(a)] If \(B\) divides \(B'\), then
\(\mathcal I_B(s)\subseteq\mathcal I_{B'}(s)\) at every nonterminal \(s\),
every admissible \(B\)-policy is an admissible \(B'\)-policy, and
\(\mathcal R_B(s)\subseteq\mathcal R_{B'}(s)\) at every state \(s\), at equal
pathwise cost.
\item[(b)] Consequently, for every score vector \(v\),
\(h^B_s(v)\le h^{B'}_s(v)\) and
\(\min_{r\in\mathcal R_B(s)}\langle v,r\rangle\ge
\min_{r\in\mathcal R_{B'}(s)}\langle v,r\rangle\); the best reachable expected
utility cannot decrease and the worst cannot increase.  Also
\(D^B_{\mathrm{TV}}(s)\le D^{B'}_{\mathrm{TV}}(s)\) and
\(\delta^B_a(s)\le\delta^{B'}_a(s)\).
\item[(c)] \(\mathcal R_1(s)=\{r^{\mathrm{LTR}}_s\}\), the answer law of
left-to-right decoding, so \(D^1_{\mathrm{TV}}\equiv0\).  For every \(B\ge1\),
without divisibility, \(r^{\mathrm{LTR}}_s\in\mathcal R_1(s)\subseteq
\mathcal R_B(s)\subseteq\mathcal R_L(s)\), and \(\mathcal R_L(s)\) is the
reachable set of the unrestricted decoder.  For the lengths
\(1,2,4,\ldots,256\) of Table~\ref{tab:block-length-sweep} the sets form a chain.
\item[(d)] Divisibility cannot be dropped from (a): there are kernels with
\(\mathcal R_2(s_0)\not\subseteq\mathcal R_3(s_0)\).
\end{enumerate}
\item[(iii)] \emph{Order effects.}  Under (A1)--(A2), define recursively, with value zero at
terminal states,
\begin{align*}
\Lambda(s)&=\max\Bigl\{\kappa(s),\ \max_{i\in\mathcal I(s)}\bar\Lambda_i(s)\Bigr\},\\
\Upsilon(s)&=\max\Bigl\{\max_i\bar\Upsilon_i(s),\
\max_{i\neq j\in\mathcal I(s)}\bigl[c_{ij}(s)+\bar\Upsilon_i(s)+\bar\Upsilon_j(s)\bigr]\Bigr\}.
\end{align*}
Then \(\Lambda(s)\le D^X(s)\le\Upsilon(s)\), and
\(\Lambda(s)=\sup_{\pi,\tau}\E_\pi[\kappa(S_\tau)]\), where \(S_\tau\) is the state at the stopping time \(\tau\), over admissible policies
and stopping times.  Moreover:
\begin{enumerate}
\item[(a)] Let \(\bar\kappa\) bound \(c_{ij}\) over reachable states and pairs
\(i,j\) in the same current block, with block sizes \(B_1,\ldots,B_n\).  Then
\(D^X(s_0)\le\bar\kappa\sum_\ell B_\ell(B_\ell-1)\), which is
\(L(B-1)\bar\kappa\) for \(L/B\) blocks of size \(B\) and zero at \(B=1\).
\item[(b)] If on each branch from \(s\) there is at most one two-way choice
between positions and every other action is forced, then
\(\Lambda(s)=D^X(s)=\Upsilon(s)\).
\end{enumerate}
\item[(iv)] \emph{Several reveals per evaluation.}  Under (A1)--(A2) and (A2m) of Appendix~\ref{app:multi-reveal}, with the total-correlation sums \(T_\pi\) and \(T\) defined there, any two set-action policies \(\pi,\pi'\) from \(s\) satisfy \(\mathrm{TV}(\mu_{s,\pi},\mu_{s,\pi'})\le D^X(s)+T_\pi(s)+T_{\pi'}(s)\), and the answer law of \(\pi\) lies within total variation \(T_\pi(s)\) of the single-reveal set \(\mathcal R(s)\).  Explicit bounds on \(T\) and the full statement are in Appendix~\ref{app:multi-reveal}.
\end{enumerate}
\end{theorem}

\begin{proof}[Proof of Theorem~\ref{thm:policy-matters}(i)]
\emph{(b) implies (a).}  First, \(Q(E(\xi(s)))>0\) at every reachable \(s\):
along a path as in (V4),
\(Q(E(\xi(t_{\ell+1})))=Q(E(\xi(t_\ell)))\,K_{i_\ell}(y_\ell\mid t_\ell)\) by
(S1) and \eqref{eq:compat-condition}, which stays positive.  Write
\(Q_s=Q(\cdot\mid E(\xi(s)))\).  We show by induction on \(m(s)\) that every
admissible policy \(\pi\) from a reachable \(s\) has \(P_{s,\pi}=Q_s\).  If
\(m(s)=0\), then \(E(\xi(s))=\{x\}\) with \(x=\xi(s)\) and both laws are
\(\mathbf e_x\).  If \(m(s)>0\), \(\pi\) chooses \(i\) with probability
\(\alpha_i\), supported on \(\mathcal I_{\mathrm v}(s)\) by
(V3).  After \((i,y)\) with
\(K_i(y\mid s)>0\), the continuation is admissible from \(s_+(i,y)\), which is
reachable by (V4) and has \(m=m(s)-1\).  By the
induction hypothesis and (S1),
\[
\begin{aligned}
P_{s,\pi}
&=\sum_{i}\alpha_i\sum_{y:K_i(y\mid s)>0}K_i(y\mid s)\,
Q\bigl(\cdot\mid E(\xi(s))\cap\{X_i=y\}\bigr)\\
&=\sum_i\alpha_i\sum_{y}Q_s(X_i=y)\,Q_s(\cdot\mid X_i=y)=Q_s,
\end{aligned}
\]
where \eqref{eq:compat-condition} replaced \(K_i(y\mid s)\) by
\(Q_s(X_i=y)\), and terms with \(Q_s(X_i=y)=0\) vanish on both sides.

\emph{(a) implies (b).}  Let \(P\) be the common law from \(s_0\).

\emph{Step 1: invariance propagates to every reachable state.}  Let \(s\) be
reachable, visited with positive probability \(p_s\) by an admissible
\(\pi_0\), and let \(\pi_1,\pi_2\) be admissible from \(s\).  For \(j=1,2\)
let \(\tilde\pi_j\) follow \(\pi_0\) and, if \(s\) is visited, follow
\(\pi_j\) from that moment.  By (S3), \(s\) is visited at most once, so
\(\tilde\pi_j\) is well defined, causal, and admissible.  On the event that
\(s\) is not visited, \(\tilde\pi_1\) and \(\tilde\pi_2\) coincide with
\(\pi_0\).  On the event that it is visited, the Markov property (S2) and the
fresh randomness of \(\pi_j\) make the conditional law of \(X\) equal to
\(P_{s,\pi_j}\).  Hence
\(P=P_{s_0,\tilde\pi_j}=P_{\pi_0}(X\in\cdot,\ s\text{ not visited})
+p_sP_{s,\pi_j}\), and \(p_s>0\) gives \(P_{s,\pi_1}=P_{s,\pi_2}\).  Write
\(P_s\) for this common law.

\emph{Step 2: one-reveal decomposition.}  Let \(s\) be reachable and
nonterminal and \(i\in\mathcal I_{\mathrm v}(s)\).  The policy that reveals
\(i\) and then follows an admissible policy from each \(s_+(i,y)\) (which
exists by (V1), since these successors are viable)
is admissible from \(s\).  By Step~1 applied at \(s\) and at the reachable
states \(s_+(i,y)\),
\(P_s=\sum_{y:K_i(y\mid s)>0}K_i(y\mid s)P_{s_+(i,y)}\).  Each
\(P_{s_+(i,y)}\) is supported on \(E(\xi(s_+(i,y)))\subseteq\{X_i=y\}\) by
(S1).  Therefore \(P_s(X_i=y)=K_i(y\mid s)\) for every \(y\in\mathcal X_i\),
and \(P_s(\cdot\mid X_i=y)=P_{s_+(i,y)}\) whenever \(K_i(y\mid s)>0\).

\emph{Step 3: identification with \(Q=P\).}  Since \(P\) is supported on
\(E(\xi(s_0))\), \(Q(E(\xi(s_0)))=1\) and \(P_{s_0}=Q_{s_0}\).  Suppose
\(P_t=Q_t\) and \(Q(E(\xi(t)))>0\) at a reachable \(t\), and let
\(t'=t_+(i,y)\) with \(i\) viable and \(K_i(y\mid t)>0\).  Step~2 gives
\(P_{t'}=Q_t(\cdot\mid X_i=y)=Q(\cdot\mid E(\xi(t')))\) and
\(Q(E(\xi(t')))=Q(E(\xi(t)))K_i(y\mid t)>0\).  Every reachable state lies on
such a path from \(s_0\) by (V4), so
\(P_s=Q_s\) at every reachable \(s\), and Step~2 yields
\(K_i(y\mid s)=P_s(X_i=y)=Q(X_i=y\mid E(\xi(s)))\), which is
\eqref{eq:compat-condition}.

\emph{Answer level and consequences.}  If \(A\) is injective on a set \(S\)
carrying every \(P_{s_0,\pi}\), then \(A_{\#}P=A_{\#}P'\) implies \(P=P'\) for
laws supported on \(S\), so (a) is equivalent to \(\mathcal R(s_0)\) being a
singleton.  The common law under (b) is \(Q_{s_0}\) by the first part, so all
\(Q\) satisfying (b) share it.  Finally, under (a) take \(Q=P\).  The right side
of \eqref{eq:compat-condition} depends on \(s\) only through \(\xi(s)\).
\end{proof}

Condition~\eqref{eq:compat-condition} constrains \(Q\) only on
\(E(\xi(s_0))\), only at reachable states, and only for viable actions.  The
kernels of eligible but nonviable actions are unconstrained because admissible
policies never use them.  It reduces to the common-joint sufficient condition
of Appendix~\ref{sec:evidence-sprt}, whose second display is implied by (S1).
Condition (i)(a) is unchanged if admissible policies are restricted to the
randomized state-based policies of Section~\ref{sec:evidence-main}.  The
occupancy argument in the proof of Theorem~\ref{thm:exact-reveal-control}
(normalizing the outgoing occupancy at each state) shows that a randomized
Markov policy attains the terminal law of every history-dependent policy.
Both classes therefore induce the same set of completed-sequence laws.
When one viable action exists at every state (block length one), every kernel
family satisfies it.  The injectivity assumption cannot be dropped, since a
constant \(A\) makes \(\mathcal R(s_0)\) a singleton for any kernels.  Part (i)
characterizes \(D^X(s_0)=0\) at the completed-sequence level.  It
does not assert that a larger diameter means larger incompatibility in any
calibrated sense.

\subsubsection{Proof of the block-length nesting}

\begin{proof}[Proof of Theorem~\ref{thm:policy-matters}(ii)]
At a nonterminal \(s\), \(p^*(s)\in\mathcal I_B(s)\), so
\(\mathcal I_B(s)\neq\varnothing\), and every successor is again a state of
the base decoder.  Induction on \(m(s)\) shows that every state is viable and
every eligible action is viable; one reveal per evaluation gives the cost.

(a) Write \(B'=nB\).  The block \(\beta^B_k\) lies in
\(\beta^{B'}_{\lceil k/n\rceil}\) because
\((\lceil k/n\rceil-1)nB\le(k-1)B\) and \(kB\le\lceil k/n\rceil nB\), and both
are intersected with \(\{1,\ldots,L\}\).  Hence the \(B\)-block containing
\(p^*(s)\) lies in the \(B'\)-block containing \(p^*(s)\), so
\(\mathcal I_B(s)\subseteq\mathcal I_{B'}(s)\).  A \(B\)-policy therefore puts
mass only on \(B'\)-eligible positions at every history; since kernels and
transitions are the same in both decoders, it generates the same law of
histories in the \(B'\)-decoder and completes there.  Its answer law is thus a
point of \(\mathcal R_{B'}(s)\).

(b) Maxima and minima of a linear function and the diameters are monotone
under set inclusion.

(c) \(\mathcal I_1(s)=\{p^*(s)\}\), so the only \(1\)-policy reveals
left to right and has no randomization.  The number \(1\) divides every
\(B\), so (a) gives \(\mathcal R_1\subseteq\mathcal R_B\).  For every \(B\),
\(\mathcal I_B(s)\) is contained in the unrevealed set, which is
\(\mathcal I_L(s)\), so the same argument as in (a) gives
\(\mathcal R_B\subseteq\mathcal R_L\).  Consecutive powers of two divide each
other.

(d) Take \(L=4\) with binary tokens, \(K_1=K_2=\mathbf e_0\) at every state,
\(K_3(\cdot\mid s)\) uniform if position \(4\) is unrevealed and equal to
\(\mathbf e_{1-x_4}\) otherwise, \(K_4(\cdot\mid s)\) uniform if position \(3\)
is unrevealed and equal to \(\mathbf e_{x_3}\) otherwise, and
\(A(x)=\mathbf 1\{x_3=x_4\}\).  With \(B'=3\) the blocks are \(\{1,2,3\}\) and
\(\{4\}\), so position \(3\) precedes position \(4\), position \(4\) copies it,
and \(\mathcal R_3(s_0)=\{\mathbf e_1\}\).  With \(B=2\) the blocks are
\(\{1,2\}\) and \(\{3,4\}\), and revealing \(4\) before \(3\) makes \(3\)
anti-copy, giving \(\mathbf e_0\in\mathcal R_2(s_0)\).
\end{proof}

Part (ii) constrains the reachable range and not the accuracy of any fixed
policy.  The confidence or random policy at block length \(B'\) is one point of
\(\mathcal R_{B'}(s)\), and its accuracy may move in either direction as \(B\)
grows.  The same proof applies when each evaluation reveals exactly \(k\)
positions of the current block in both decoders, provided the \(k\)-position
action kernel does not depend on \(B\), \(k\) divides \(B\), and \(B\) divides
\(L\), so that no action straddles a \(B\)-block.

\subsubsection{Proof of the order-effect bounds}

\begin{proof}[Proof of Theorem~\ref{thm:policy-matters}(iii) and of (c) in part (i)]
\emph{Lower bound.}  First, \(D^X(s)\ge c_{ij}(s)\).  Fix \(i\neq j\) in
\(\mathcal I(s)\) and a continuation \(\tau\) on states where both are
revealed.  Let \(\pi_{ij}\) reveal \(i\), then \(j\) (eligible by (A2)), then
follow \(\tau\), and define \(\pi_{ji}\) symmetrically.  By (A1) both reach the
same state after the two reveals and continue identically.  The completed
output contains \((x_i,x_j)\), whose laws are \(P^{ij}_s\) and \(P^{ji}_s\), and
projection does not increase total variation.  Second,
\(D^X(s)\ge\bar D^X_i(s)\) for every eligible \(i\): choose
\(\pi_y,\pi'_y\) attaining \(D^X(s_+(i,y))\), and let \(\pi\) and \(\pi'\)
reveal \(i\) and then follow \(\pi_y\) or \(\pi'_y\) on outcome \(y\).  The
branch laws are supported on the disjoint events \(\{x_i=y\}\), so the total
variation of the two mixtures is \(\sum_yK_i(y\mid s)D^X(s_+(i,y))\).  The
subtrees are disjoint, so this splice is state-based.  Induction on the number
of masked positions gives \(D^X\ge\Lambda\), and the recursion for \(\Lambda\)
is the optimal-stopping recursion for the reward \(\kappa\ge0\).

\emph{Upper bound.}  Let \(\pi,\pi'\) have first-action distributions
\(\alpha,\alpha'\), and write \(\mu_{s,\pi}=\sum_i\alpha_iL_i\),
\(\mu_{s,\pi'}=\sum_j\alpha'_jL'_j\), where \(L_i\) is the law given first
action \(i\).  Joint convexity gives
\(\mathrm{TV}(\mu_{s,\pi},\mu_{s,\pi'})\le\max_{i,j}\mathrm{TV}(L_i,L'_j)\).  For
\(i=j\), convexity and induction give at most
\(\bar D^X_i(s)\le\bar\Upsilon_i(s)\).  For \(i\neq j\), fix \(\tau\) and let
\(H_{ij}\) be ``reveal \(i\), then \(j\), then \(\tau\)'' and \(H_{ji}\) the
reverse.  Then \(\mathrm{TV}(L_i,H_{ij})\le\bar D^X_i(s)\) and
\(\mathrm{TV}(H_{ji},L'_j)\le\bar D^X_j(s)\).  By (A1),
\(H_{ij}=\sum_yP^{ij}_s(y)\nu_y\) and \(H_{ji}=\sum_yP^{ji}_s(y)\nu_y\) with the
same \(\nu_y\), so \(\mathrm{TV}(H_{ij},H_{ji})\le c_{ij}(s)\).  The triangle
inequality and induction give \(D^X\le\Upsilon\).

\emph{Part (i)(c).}  If \(\kappa\equiv0\) on states reachable from \(s_0\), induction gives
\(\Upsilon\equiv0\) there, so \(D^X(s_0)=0\).  If \(\kappa(s')>0\) at a reachable
\(s'\), let \(\pi\) reach \(s'\) with positive probability and stop there.  By
the stopping form of \(\Lambda\) and the lower bound, which holds within the
state-based class, \(D^X(s_0)\ge\Lambda(s_0)\ge\Pr_\pi(\text{reach }s')\,\kappa(s')>0\).
The equivalence with (a) and (b) then follows from the first half of part (i) with
\(A\) the identity.

\emph{Part (iii)(a).}  Fix a reference order \(\sigma\) consistent with the blocks,
let \(\mu_s\) be the law of always revealing the \(\sigma\)-first masked
position, let \(M_i(s)=\sum_yK_i(y\mid s)\mu_{s_+(i,y)}\), and let \(\rho_i(s)\)
be the rank of \(i\) in \(\sigma\) among the masked positions of the current
block.  We claim \(\mathrm{TV}(M_i(s),\mu_s)\le(\rho_i(s)-1)\bar\kappa\).  If
\(\rho_i=1\), \(M_i=\mu_s\).  Otherwise let \(i_0\) be the \(\sigma\)-first
position.  Since \(\mu_{s_+(i,y)}\) reveals \(i_0\) first,
\(M_i(s)=\sum_yP^{ii_0}_s(y)\mu_{s\cup\{y\}}\), while replacing each
\(\mu_{s_+(i_0,y_0)}\) in \(\mu_s=\sum_{y_0}K_{i_0}(y_0\mid s)\mu_{s_+(i_0,y_0)}\)
by \(M_i(s_+(i_0,y_0))\) gives exactly \(\sum_yP^{i_0i}_s(y)\mu_{s\cup\{y\}}\).
Hence \(\mathrm{TV}(M_i(s),\mu_s)\le c_{ii_0}(s)+\sum_{y_0}K_{i_0}(y_0\mid s)
\mathrm{TV}(M_i(s_+(i_0,y_0)),\mu_{s_+(i_0,y_0)})\), and the rank of \(i\) drops
by one, which proves the claim by induction.  With
\(e(s)=\max_\pi\mathrm{TV}(\mu_{s,\pi},\mu_s)\), the first-action decomposition
gives \(e(s)\le(b(s)-1)\bar\kappa+\max_i\bar e_i(s)\), where \(b(s)\) is the
number of masked positions in the current block.  Along any trajectory \(b\)
runs through \(B_\ell,\ldots,1\) in each block, so
\(e(s_0)\le\bar\kappa\sum_\ell B_\ell(B_\ell-1)/2\), and \(D^X\le2e\).

\emph{Part (iii)(b).}  At a two-way choice \(\{i,j\}\) followed only by forced
actions, the lower bound gives \(\Lambda\ge c_{ij}\), and the children's
\(\Upsilon\) vanish, so \(\Upsilon=c_{ij}\).  Forced steps average both bounds
with the same weights.
\end{proof}

The bound in part (iii)(a) is a scaling statement.  It is informative only when
\(\bar\kappa<1/(L(B-1))\).  It vanishes at \(B=1\) and grows with \(B\) only
through commutators of positions placed in the same block.  This complements the
monotonicity of part (ii).  Like part (ii),
it does not predict the accuracy of any fixed policy.  \textcolor{red}{Part
(iii) bounds the spread of completed outputs, not of extracted answers.  We
check the tightness of its lower bound on the exactly measured three-slot
graphs of Appendix~\ref{app:m193-trained-graph}.  Over the \(2{,}280\) training and validation graphs per model, the mean ratio
\(\Lambda/D^X\) on completed outputs is \(0.788\) for Dream-7B and \(0.836\)
for LLaDA-1.5.  These graphs have at most two decisions, so the ratio need not
extrapolate to long outputs.  The upper bound \(\Upsilon\) exceeds one on most
unrestricted three-slot graphs (about \(93\%\) for each model).  It becomes
informative only when the order effect is small.}

\subsubsection{Voting over reveal policies}

\paragraph{Setting.}
Let \(\bot\in\mathcal A\) denote ``no answer extracted''.  Fix a state \(s\)
and a class \(\Pi\) of admissible policies in some action graph from \(s\), for
example the single-reveal graph of Section~\ref{sec:evidence-main} or the
graph of the four-reveal actions of the portfolio \plainred{variants}.  Write
\(\mathcal R_\Pi(s)\) for its set of answer laws and
\(D^\Pi_{\mathrm{TV}}(s)\) for its diameter.  For the confidence \plainred{variant} at positive
temperature, the action's kernel is the joint law of sampling every masked
position and then selecting positions by the sampled token's probability.
This is an action of the general graph of
Theorem~\ref{thm:exact-reveal-control} rather than a causal single-position
reveal.  Its laws therefore lie in \(\mathcal R_\Pi(s)\) and need not lie in the
single-reveal \(\mathcal R(s)\).  A
\emph{composition} runs \(k\) paths from \(s\), path \(j\) under
\(\pi_j\in\Pi\).  We assume that the paths' token draws and private
randomness are mutually independent and that each path's policy reads only its
own history.  Then the path answers \(A_1,\ldots,A_k\) are independent and
\(A_j\sim r_j=r_{s,\pi_j}\).

\paragraph{Vote.}
For \(a\in\mathcal A^k\), the candidates are the distinct values
\(b\neq\bot\) among the \(a_j\), with counts \(n_b(a)\), together with one
separate candidate of count one for every \(j\) with \(a_j=\bot\).  Let
\(W(a)\) be the set of candidates of maximal count, and let the vote return a
uniformly random element of \(W(a)\), a sentinel being reported as \(\bot\).
For a reference answer \(c\neq\bot\), the credit is
\(g_c(a)=\mathbf 1\{c\in W(a)\}/|W(a)|\), and the voted answer law is
\begin{equation}
V(r_1,\ldots,r_k)(b)=\sum_{a\in\mathcal A^k}\Bigl(\prod_{j=1}^kr_j(a_j)\Bigr)
w_b(a),
\qquad
w_b(a)=\frac{|\{\text{candidates in }W(a)\text{ reported as }b\}|}{|W(a)|}.
\label{eq:vote-law}
\end{equation}
The voted accuracy is \(\mathrm{Acc}_c(r_1,\ldots,r_k)=V(r_1,\ldots,r_k)(c)
=\E[g_c(A_1,\ldots,A_k)]\).

\paragraph{Reachable voters.}
Fix the reference
answer \(a^\star=c\neq\bot\), policy class \(\Pi\), and reachable set
\(\mathcal R_\Pi(s)\) of the action graph the paths actually use.  Assume
\(\mathcal A\) is finite, or replace it by the finite set of answers that some
law under consideration assigns positive probability.  By
Theorem~\ref{thm:reachable-answer-law} applied to that graph,
\(\mathcal R_\Pi(s)\) is a polytope.  Each vertex is the unique maximizer of a
linear score and so, by Theorem~\ref{thm:exact-reveal-control}, the law of a
deterministic state-based policy.  Write \(\mathrm{Acc}_k(r_1,\ldots,r_k)\) for
the voted accuracy, \(\bar r=\frac1k\sum_jr_j\), and
\[
\gamma(r)=r(a^\star)-\max_{b\in\mathcal A\setminus\{a^\star,\bot\}}r(b)
\]
for the plurality margin.  Sentinel mass enters no \(r(b)\).

\begin{theorem}[Voting over reveal policies]
\label{thm:vote-geometry}
In this setting, with \(c=a^\star\):
\begin{enumerate}
\item[(a)] \emph{Structure.}  \(V\) is a polynomial map of \((r_1,\ldots,r_k)\), affine in each
argument, with coefficients in \([0,1]\), and invariant under permutations of
its arguments.  A composition affects the voted answer law only through the
multiset of its paths' answer laws.  If \(\mathcal R_\Pi(s)=\{q\}\), every composition has voted law
\(V(q,\ldots,q)\) and the same voted accuracy.  In particular \(\mathrm{Acc}_k\) is multilinear and symmetric.  (a1) Some maximizer
over \(\mathcal R_\Pi(s)^k\) uses a vertex law, hence a deterministic
state-based policy, on every path.  (a2) For every \(r\in\mathcal R_\Pi(s)\),
including laws of randomized policies, and every vertex decomposition
\(r=\sum_lw_lv_l\),
\begin{align*}
\mathrm{Acc}_k(r,\ldots,r)
&=\E_{N\sim\mathrm{Mult}(k,w)}\bigl[\mathrm{Acc}_k(\text{composition with }N_l
\text{ paths at }v_l)\bigr]\\
&\le\max_n\mathrm{Acc}_k(\text{composition }n).
\end{align*}
At finite \(k\), the best composition of deterministic policies therefore
weakly dominates every homogeneous ensemble, strictly whenever the composition
accuracies on the multinomial support are not all equal.  For \(k=1\) the vote
is linear and a single deterministic policy is optimal.
\textcolor{red}{Dominance over a randomized single policy holds at each state.
When one composition is used for all prompts, it holds if the randomized
policy is a prompt-independent mixture of deterministic policies.}
\item[(b)] If \(\gamma(\bar r)>0\) and \(k\bar r(a^\star)>1\), then
\[
1-\mathrm{Acc}_k\le\sum_{b\neq a^\star,\,b\neq\bot,\,\bar r(b)>0}
e^{-k(\bar r(a^\star)-\bar r(b))^2/2}+e^{-2(k\bar r(a^\star)-1)^2/k},
\]
and each summand of the first sum is at most \(e^{-k\gamma(\bar r)^2/2}\).  If
\(\gamma(\bar r)<0\), then \(\mathrm{Acc}_k\le e^{-k\gamma(\bar r)^2/2}\).  For
fixed composition fractions \(w\) with finitely supported \(\bar r_w\),
\(\mathrm{Acc}_k\to\mathbf 1[\gamma(\bar r_w)>0]\) whenever
\(\gamma(\bar r_w)\neq0\).
\item[(c)] For a tested family \(\{r_p\}_{p\in\Pi_0}\) and
\(\bar r_w=\sum_pw_pr_p\), the map \(w\mapsto\gamma(\bar r_w)\) is concave and
piecewise linear, and
\[
\max_{w\in\Delta(\Pi_0)}\gamma(\bar r_w)
=\min_{q\in\Delta(\mathcal A\setminus\{a^\star,\bot\})}\max_{p\in\Pi_0}
\bigl(r_p(a^\star)-\langle q,r_p\rangle\bigr).
\]
Each prompt state lies in exactly one class: \textbf{H}, some \(p\) has
\(\gamma(r_p)>0\); \textbf{G}, no \(p\) has \(\gamma(r_p)>0\) but the minimax
value is positive, so only a mixture has positive margin; \textcolor{red}{or
\textbf{D}\(=\)\textbf{D}\(^-\cup\)\textbf{D}\(^0\), where on \textbf{D}\(^-\) the
minimax value is negative and on the boundary class \textbf{D}\(^0\) it is zero and the
limit in (b) is a tie.}  Over the whole reachable set, the infinite-ensemble
ceiling is \(\mathbf 1[\Gamma(s)>0]\) when \(\Gamma(s)\neq0\), where
\[
\Gamma(s)=\max_{r\in\mathcal R_\Pi(s)}\gamma(r)
=\min_{q\in\Delta(\mathcal A\setminus\{a^\star,\bot\})}h_s(\mathbf e_{a^\star}-q),
\]
a convex minimization whose every evaluation is one Bellman pass of
Theorem~\ref{thm:exact-reveal-control}.  The ceiling is approached as
\(k\to\infty\) by compositions of at most \textcolor{red}{\(|\mathcal A|\)} deterministic
policies with proportions rounded to multiples of \(1/k\), and equally by one
randomized policy.
\item[(d)] The mixing bonus in margin is a Jensen gap of the leading wrong
answer:
\[
\gamma(\bar r_w)-\sum_pw_p\gamma(r_p)
=\sum_pw_p\max_{b}r_p(b)-\max_{b}\sum_pw_pr_p(b)\ge0,
\]
with \(b\) ranging over \(\mathcal A\setminus\{a^\star,\bot\}\), and equality if
and only if one wrong answer is a most frequent wrong answer of every \(r_p\)
with \(w_p>0\).  Across prompts, the limiting accuracy
\(J(w)=\E_x\mathbf 1[\gamma_x(\bar r_w)>0]\) averages indicators of convex
sets in \(w\), and its maximizer need not be a vertex.
\item[(e)] \emph{Substitution.}  Let \(\bar r\) and \(\bar r'\) be the mean path laws of two
compositions of \(k\) independent paths at the same state, with laws \((r_j)\) and \((r'_j)\); the
paths may come from different action graphs, for example mixed reveal policies at one temperature
and a single policy at another, since only independence of the paths is used.  Let \(\mathcal A\) be
finite and contain the supports of \(\bar r\) and \(\bar r'\), and let \(g>0\).  If \(\gamma(\bar r)\)
and \(\gamma(\bar r')\) have the same sign, both of absolute value at least \(g\), then for \(k\ge2/g\)
\[
\bigl|\mathrm{Acc}_k(r_1,\ldots,r_k)-\mathrm{Acc}_k(r'_1,\ldots,r'_k)\bigr|\le|\mathcal A|e^{-kg^2/2}.
\]
Averaged over prompt states \(x\) with answer sets \(\mathcal A_x\), fixed \(g\) and \(k\ge2/g\), the
voted accuracies of the two compositions differ by at most the probability that their margins differ
in sign or one is smaller than \(g\) in absolute value, plus \(\E_x|\mathcal A_x|\,e^{-kg^2/2}\).  Two
sources of voter diversity are therefore interchangeable, up to an exponentially small term, on every
prompt where they give margins of the same sign\textcolor{red}{; this is a large-\(k\) statement, since
for \(k=4\) and realistic \(g\) the bound exceeds one}.
\item[(f)] \emph{Stability.}  For two compositions with laws \((r_j)\) and \((r'_j)\),
\[
\mathrm{TV}\bigl(V(r),V(r')\bigr)\le\min_\sigma\sum_{j=1}^k
\mathrm{TV}(r_j,r'_{\sigma(j)})\le m\,D^\Pi_{\mathrm{TV}}(s)\le k\,D^\Pi_{\mathrm{TV}}(s),
\]
where \(\sigma\) ranges over permutations and
\(m=k-|\{\pi_1,\ldots,\pi_k\}\cap\{\pi'_1,\ldots,\pi'_k\}|\), the
intersection being of multisets, is the number of paths left unmatched after
pairing equal policies.  The same bound holds for
\(|\mathrm{Acc}_c(r)-\mathrm{Acc}_c(r')|\).  Hence a voted-accuracy gap
\(\Delta\) certifies \(D^\Pi_{\mathrm{TV}}(s)\ge\Delta/m\).
\item[(g)] \emph{Small ensembles.}  For \(k=3\), let \(p_j=r_j(c)\), let
\(\zeta_{lm}=\sum_{b\notin\{c,\bot\}}r_l(b)r_m(b)\) be the probability that
paths \(l\) and \(m\) return the same wrong answer, and let \(N_c\) be the
number of correct paths.  Then
\begin{equation}
\mathrm{Acc}_c(r_1,r_2,r_3)=\Pr(N_c\ge2)+\tfrac13\sum_{\{j,l,m\}=\{1,2,3\}}
p_j\bigl[(1-p_l)(1-p_m)-\zeta_{lm}\bigr].
\label{eq:three-vote}
\end{equation}
Holding \(p_1,p_2,p_3\) and the other collision probabilities fixed, accuracy
is affine in each \(\zeta_{lm}\) with coefficient \(-p_j/3\), hence
nonincreasing in \(\zeta_{lm}\), and strictly decreasing when \(p_j>0\).  In particular, if
\(r=\tfrac12\mathbf e_c+\tfrac12\mathbf e_u\) and
\(r'=\tfrac12\mathbf e_c+\tfrac12\mathbf e_{u'}\) with distinct wrong answers
\(u,u'\neq\bot\), then
\(\mathrm{Acc}_c(r,r,r)=\mathrm{Acc}_c(r',r',r')=\tfrac12\) while
\(\mathrm{Acc}_c(r,r,r')=\mathrm{Acc}_c(r,r',r')=\tfrac7{12}\).  Let \(\alpha\in(0,1)\), \(r=\alpha\,\mathbf e_c+(1-\alpha)\mathbf e_u\) with
\(u\notin\{c,\bot\}\), and let \(r'\) be any law with \(r'(c)=\alpha\) and
\(r'(u)=0\).  For every \(k\ge2\) and \(1\le n\le k-1\), the composition of
\(n\) paths with law \(r\) and \(k-n\) paths with law \(r'\) has voted accuracy
at least that of \(k\) paths with law \(r\), strictly when \(k\ge3\).  If in
addition \(r'=\alpha\,\mathbf e_c+(1-\alpha)\mathbf e_{u'}\) with
\(u'\notin\{c,\bot,u\}\), every such mixed composition with \(k\ge3\) is
strictly more accurate than both homogeneous ensembles.
\item[(h)] \emph{Across prompts.}  For a prompt distribution \(\nu\), the limiting gain of the best
fixed composition over the best homogeneous ensemble is at most
\(\nu(G)+\nu(D^0)+\min_p\nu(H\setminus H_p)\), with \(G\) the class of (c), \(D^0\) its boundary
class, and \(H\setminus H_p\) the prompts on which \(p\) has non-positive margin but some tested
policy has positive margin.  If ties have \(\nu\)-probability zero, the limiting accuracy of fixed
composition fractions \(w\) is \(\nu\{\gamma_x(\bar r_{x,w})>0\}\).  Definitions, rates and proofs
are in Appendix~\ref{app:regimes}.
\end{enumerate}
\end{theorem}

\begin{proof}[Proof of Theorem~\ref{thm:vote-geometry}(a) (structure and singleton claims), (f) and (g)]
(a) Equation~\eqref{eq:vote-law} is a sum over the finite set
\(\mathcal A^k\) of products containing exactly one coordinate of each \(r_j\),
with weights \(w_b(a)\in[0,1]\).  Permuting the paths permutes \(a\) and does
not change \(W(a)\) or the weights.  By the independence assumption the law of
\((A_1,\ldots,A_k)\) is \(\bigotimes_jr_j\), so the voted law depends on the
paths only through \((r_j)\).

(a), singleton case.  Every \(r_j\in\mathcal R_\Pi(s)=\{q\}\).

(f) By (a) we may relabel the second composition by any \(\sigma\).  For a
set \(C\) of answers, \(V(r)(C)=\E_{\otimes r_j}[w_C]\) with
\(w_C=\sum_{b\in C}w_b\in[0,1]\).  Let
\(\rho^{(t)}=(r'_1,\ldots,r'_t,r_{t+1},\ldots,r_k)\).  For fixed values of the
other coordinates, \(w_C\) is a \([0,1]\)-valued function of coordinate
\(t\), so
\(|\E_{\rho^{(t-1)}}[w_C]-\E_{\rho^{(t)}}[w_C]|\le\mathrm{TV}(r_t,r'_t)\), and
summing over \(t\) bounds \(V(r)(C)-V(r')(C)\).  Maximizing over \(C\) gives
the first inequality, and the accuracy bound is the case \(C=\{c\}\) with
\(w_C=g_c\).  Slots using the same policy contribute zero, and each other slot
contributes at most \(D^\Pi_{\mathrm{TV}}(s)\) since both laws lie in
\(\mathcal R_\Pi(s)\).  A permutation pairing the common sub-multiset of
policies leaves exactly \(m\) nonzero slots.

(g), three paths.  Condition on \(N_c\).  If \(N_c\ge2\), \(c\) has at least two votes and every
other candidate at most one, so the credit is one.  If \(N_c=0\) the credit is
zero.  If \(N_c=1\) with path \(j\) correct, either the other two paths return
the same wrong answer \(b\notin\{c,\bot\}\), which then wins with two votes and
gives credit zero, or they return two distinct candidates (distinct wrong
answers, or at least one sentinel), giving a three-way tie and credit
\(\tfrac13\).  The probability of the latter is
\(p_j[(1-p_l)(1-p_m)-\zeta_{lm}]\) by independence, which is
\eqref{eq:three-vote}.  For the example, \(p_j=\tfrac12\) and
\(\Pr(N_c\ge2)=\tfrac12\) in every composition; \(\zeta=\tfrac14\) for two paths
with the same law and \(\zeta=0\) for two paths with different laws.  The
homogeneous compositions have bracket \(\tfrac14-\tfrac14=0\) in every term.
For \((r,r,r')\), the term with path \(3\) correct is zero and the two terms
with path \(1\) or \(2\) correct are \(\tfrac12\cdot\tfrac14\), so the accuracy
is \(\tfrac12+\tfrac13\cdot\tfrac14=\tfrac7{12}\); \((r,r',r')\) is symmetric.

(g), mixed versus homogeneous.  \emph{Refinement lemma.}  For \(n_c\) correct votes and other candidates
with counts \(c_1,\ldots,c_q\), the credit is
\(\phi(n_c;c_1,\ldots,c_q)=\mathbf 1\{n_c\ge\max_lc_l\}/
(1+|\{l:c_l=n_c\}|)\), with \(\phi=1\) when \(q=0\).  If the counts
\((c'_l)\) are obtained by splitting some \(c_l\) into positive parts, then
\(\phi(n_c;c')\ge\phi(n_c;c)\).  Indeed, if \(\max c<n_c\) both equal one;
if \(\max c=n_c\), then \(\max c'\le n_c\) and the number of parts equal to
\(n_c\) cannot exceed the number of \(c_l\) equal to \(n_c\); if
\(\max c>n_c\), \(\phi(n_c;c)=0\).

\emph{Coupling.}  Draw independent correctness indicators
\(\chi_j\sim\mathrm{Bernoulli}(\alpha)\) shared by both compositions, and on
\(\{\chi_j=0\}\) let path \(j\) return \(u\) in the homogeneous composition
and, in the mixed one, return \(u\) if \(j\le n\) and a draw from
\(r'(\cdot\mid\cdot\neq c)\) otherwise.  This reproduces both product laws.
With \(n_c=\sum_j\chi_j\), the homogeneous composition has the single
competitor count \(k-n_c\).  In the mixed composition, \(u\) receives the
\(a\) wrong votes of the first \(n\) paths, and the \(b=k-n_c-a\) wrong votes
of the others go to candidates different from \(u\), because \(r'(u)=0\).
These counts refine \((a,b)\), which refines \((k-n_c)\), so the lemma gives
pointwise credit at least the homogeneous one and proves the weak inequality.

\emph{Strictness for \(k\ge3\).}  It suffices to exhibit \(a\le n\) and
\(b\le k-n\), both positive, with \(\phi(k-a-b;a,b)>\phi(k-a-b;a+b)\):
this configuration (the chosen paths wrong, all others correct) has positive
probability because \(0<p<1\), and further refining \(b\) cannot lower the
credit.  If \(k\ge4\) is even, take \(a=\min(n,k/2-1)\) and \(b=k/2-a\).  Then
\(a,b\ge1\), \(b\le k-n\), and \(\max(a,b)\le k/2-1<n_c=k/2\), so the mixed
credit is \(1\) while the homogeneous one is \(\tfrac12\).  If \(k\ge3\) is
odd, take \(a=\min(n,(k-1)/2)\) and \(b=(k+1)/2-a\).  Then \(a,b\ge1\),
\(b\le k-n\), \(n_c=(k-1)/2\ge\max(a,b)\), so the mixed credit is at least
\(\tfrac13\) while the homogeneous competitor has \(n_c+1\) votes and credit
zero.

\emph{Both homogeneous ensembles.}  If \(r'\) is also concentrated on one wrong
answer \textcolor{red}{\(u'\notin\{c,\bot,u\}\), then \(r(u')=0\)} and the argument applies
with the roles of \(r\) and \(r'\) exchanged.  For \(k=2\) the credit is
\(1\), \(\tfrac12\), and \(0\) for \(n_c=2\), \(1\), and \(0\) in both
compositions, so the credits coincide.
\end{proof}

Part (f) concerns population accuracies at one state.  Across prompts it
averages to \(\E[\Delta]\le m\,\E[D^\Pi_{\mathrm{TV}}]\), and finite-sample
gaps require intervals.  The bound uses the reachable set of the class the
paths actually use.  For the four-reveal portfolio \plainred{variants} this is the reachable
set of the four-reveal action graph, not the single-reveal
\(\mathcal R(s)\) of Section~\ref{sec:evidence-main}.  Part (g) says
that voting rewards compositions whose paths agree on the correct answer and
disagree on wrong ones.  The second half of (g) assumes equal single-path
accuracy only to isolate that effect.  Choosing a composition from estimated per-policy laws is
then a finite optimization of the polynomial \(\mathrm{Acc}_c\).  The
implemented vote groups numeric answers within \(10^{-3}\), so these
statements hold for it up to that grouping.

\subsubsection{Proof of the vote geometry}

\begin{proof}[Proof of Theorem~\ref{thm:vote-geometry}(a)--(d)]
(a) Multilinearity and symmetry are the first claim of (a).  (a1)
For fixed \(r_{-j}\), \(\mathrm{Acc}_k\) is linear in \(r_j\) and is maximized at
a vertex.  Starting from a maximizer, which exists by compactness, replace the
paths one at a time without decreasing the value.  (a2) A path with law
\(r=\sum_lw_lv_l\) has the same answer law as ``draw a label \(l\sim w\), then
answer with law \(v_l\)''.  The \(k\) labels are independent, and given them the
paths are independent with vertex laws.  By symmetry only the label counts
\(N\sim\mathrm{Mult}(k,w)\) matter; average over \(N\) and bound the average by
its maximum.

(b) For \(b\neq a^\star,\bot\) let
\(S_b=\sum_j(\mathbf 1[A_j=a^\star]-\mathbf 1[A_j=b])\), a sum of independent
terms in \([-1,1]\) with mean \(k(\bar r(a^\star)-\bar r(b))\).  If
\(\bar r(b)>0\), Hoeffding's inequality gives
\(\Pr(S_b\le0)\le e^{-k(\bar r(a^\star)-\bar r(b))^2/2}\le e^{-k\gamma^2/2}\).
If \(\bar r(b)=0\), then \(N_b=0\) almost surely and \(S_b\le0\) only when
\(N_{a^\star}=0\).  If every \(S_b>0\) and \(N_{a^\star}\ge2\), then \(a^\star\)
is the unique plurality winner, because each sentinel has count one.
Hoeffding bounds \(\Pr(N_{a^\star}\le1)\le e^{-2(k\bar r(a^\star)-1)^2/k}\), and a
union bound gives the display.  If \(\gamma<0\), pick \(b\) attaining it.  The
credit is positive only if \(S_b\ge0\), and Hoeffding with mean \(k\gamma<0\)
gives the bound.  With finitely many summands the limit follows.

(c) \(\gamma(\bar r_w)=\min_b\langle\mathbf e_{a^\star}-\mathbf e_b,\bar r_w\rangle\)
is a minimum of linear functions of \(w\), hence concave and piecewise linear.
Minimizing over \(b\) equals minimizing over \(q\), by linearity in \(q\).  The
function is bilinear on a product of simplices, so von Neumann's minimax
theorem exchanges the max and the min, and the inner maximum over \(w\) of a
linear function is attained at a vertex \(p\).  The classes are the sign cases
of the vertex values and the minimax value.  For the whole set replace
\(\Delta(\Pi_0)\) by the polytope \(\mathcal R_\Pi(s)\) and note
\(\max_r\langle\mathbf e_{a^\star}-q,r\rangle=h_s(\mathbf e_{a^\star}-q)\), with
zero weight on \(\bot\).  \textcolor{red}{A maximizer lies in a polytope
inside \(\Delta(\mathcal A)\), whose dimension is \(|\mathcal A|-1\).
Carath\'eodory's theorem therefore writes it with at most \(|\mathcal A|\)
vertices.}  Its homogeneous randomized ensemble and the
rounded fixed-proportion compositions have mean laws converging to the same
\(\bar r\), so by (b) both approach the ceiling when \(\Gamma(s)\neq0\).

(d) \(r\mapsto r(a^\star)\) is linear, so the difference is the Jensen gap of the
convex function \(r\mapsto\max_br(b)\).  Equality for a pointwise maximum of
linear functions holds exactly when one \(b\) attains the maximum for every
component with positive weight.  Each set \(\{w:\gamma_x(\bar r_w)>0\}\) is a
strict superlevel set of a concave function and is therefore convex.  For an
interior maximizer, take two prompts whose positive-margin sets on an edge
with coordinate \(t\in[0,1]\) are \([0,\tfrac12+\eta)\) and
\((\tfrac12-\eta,1]\) for some \(0<\eta<\tfrac12\); then \(J=\tfrac12\) at both
vertices and \(J=1\) at the midpoint.
\end{proof}

\begin{proof}[Proof of Theorem~\ref{thm:vote-geometry}(e)]
Part (b) uses only independence of the paths and Hoeffding's inequality for independent, not
necessarily identically distributed, summands, so it applies to both compositions.  Write
\(\varepsilon=|\mathcal A|e^{-kg^2/2}\).  If both margins are positive, then
\(\bar r(a^\star)\ge\gamma(\bar r)\ge g\) and \(k\ge2/g\) give \(k\bar r(a^\star)\ge2\), so the last
term in (b) is at most \(e^{-k\bar r(a^\star)^2/2}\le e^{-kg^2/2}\), as in the proof of (R1) in Appendix~\ref{app:regimes}.  The first
sum in (b) has at most \(|\mathcal A|-1\) terms, each at most \(e^{-kg^2/2}\).  Hence both accuracies lie
in \([1-\varepsilon,1]\).  If both margins are negative, (b) puts both accuracies in
\([0,e^{-kg^2/2}]\subseteq[0,\varepsilon]\).  In either case they differ by at most \(\varepsilon\).
For the average over prompt states, bound the difference by one on the states where the margins
differ in sign or one has absolute value below \(g\), and by \(\varepsilon_x=|\mathcal A_x|e^{-kg^2/2}\)
elsewhere.  Taking expectations gives the stated bound.
\end{proof}

\paragraph{Finite-\(k\) example and scope.}
Let \(\mathcal R(s)\) be the segment between \((0.45,0.55,0)\) and
\((0.45,0,0.55)\) over answers \((a^\star,b,c')\).  Both vertices have
single-path accuracy \(0.45\), and the best homogeneous ensemble over the whole
segment, randomized policies included, is at its midpoint.  The best vertex
composition beats it at every tested \(k\), with \(0.5160\) against \(0.4933\) at
\(k=3\), \(0.5478\) against \(0.5171\) at \(k=4\), \(0.7370\) against
\(0.6877\) at \(k=16\), and \(0.9436\) against \(0.9166\) at \(k=64\).  The
advantage is a finite-\(k\) effect.  Both values tend to one because the
midpoint margin is positive, as (c) states.  Multi-option plurality versions of
the jury theorem \citep{list2001epistemic} and the decomposition of LLM vote
scaling into queries of positive and negative margin
\citep{chen2024morellmcalls} concern a fixed population of voters.  Theorem~\ref{thm:vote-geometry} instead treats the voters as
controllable points of \(\mathcal R_\Pi(s)\), and (c) ties the limiting
ensemble ceiling to the support function \(h_s\).
\textcolor{red}{For the portfolio \plainred{variants} of Section~\ref{sec:portfolio-main} these
laws lie in the reachable set of the multi-reveal action graph.  The
temperature-\(0.2\) confidence \plainred{variant} selects positions using the sampled tokens.
This is a general action of Theorem~\ref{thm:exact-reveal-control} rather than a
single-position reveal.}
\par\endgroup

{\color{red}

\subsubsection{Stopping as a termination action}

\paragraph{Setting.}
Work in a reveal graph satisfying (S1)--(S3).  Fix a reference continuation
policy \(\pi_{\mathrm{ref}}\) that is Markov, that is, its action distribution
\(\pi_{\mathrm{ref}}(\cdot\mid s)\) depends only on the current state, and a
leader map \(\ell\) assigning an answer to each state (for example the
highest-scoring option), with \(\ell(x)=A(x)\) at terminal states (used
only in (ii)--(iv), not in (v) and (vi)).  Let
\(q(s)=r_{s,\pi_{\mathrm{ref}}}(\ell(s))\) be the probability that decoding
\(s\) to completion with \(\pi_{\mathrm{ref}}\) returns the current leader.  A
\emph{stopping rule} follows \(\pi_{\mathrm{ref}}\) and, at each visited state,
decides from the history so far whether to return \(\ell\) of the current
state.  Its stopping time \(\tau\) counts the reveals made, each costing one
model evaluation.  Let \(X^{\mathrm{ref}}\) be the completion that
uninterrupted \(\pi_{\mathrm{ref}}\) would produce on the same randomness.  For
an evaluation price \(\lambda>0\), the objective is
\[
J_\lambda(\tau)=\Pr\bigl(\ell(S_\tau)=A(X^{\mathrm{ref}})\bigr)-\lambda\E[\tau].
\]

\begin{proposition}[Stopping guarantees and optimal stopping]
\label{prop:stopping}
\begin{enumerate}
\item[(i)] For every state \(s\), every admissible continuation \(\pi\) from
\(s\), and every utility \(v:\mathcal A\to[0,1]\),
\[
\Pr_\pi\bigl(A(X)\neq\ell(s)\mid s\bigr)=1-r_{s,\pi}(\ell(s))
\le\delta_{\ell(s)}(s),
\qquad
v_{\ell(s)}\ge\langle v,r_{s,\pi}\rangle-\delta_{\ell(s)}(s).
\]
With \(v=\mathbf 1_{\{a^\star\}}\), returning \(\ell(s)\) is at most
\(\delta_{\ell(s)}(s)\) less accurate than any continuation, for every
reference answer \(a^\star\).
\item[(ii)] \(J_\lambda(\tau)=\E[q(S_\tau)]-\lambda\E[\tau]\) for every
stopping rule.  The optimal value satisfies \(V_\lambda(x)=1\) at terminal
states and
\[
V_\lambda(s)=\max\Bigl\{q(s),\;C_\lambda(s)\Bigr\},\qquad
C_\lambda(s)=-\lambda+\sum_{i,y}\pi_{\mathrm{ref}}(i\mid s)K_i(y\mid s)
V_\lambda(s_+(i,y)),
\]
and stopping at the first state with \(q(s)\ge C_\lambda(s)\) is optimal.
Equivalently, stop when \(1-q(s)\le\theta_\lambda(s)=1-C_\lambda(s)\), a
state-dependent threshold with
\[
\lambda\le\theta_\lambda(s)\le\lambda\,m(s).
\]
Thus \(1-q(s)\le\lambda\) implies that stopping is optimal,
\(1-q(s)>\lambda m(s)\) implies that continuing is strictly better, and at
\(m(s)=1\) the threshold is exactly \(\lambda\).  If each action reveals
several positions, \(m(s)\) is replaced by the number of remaining actions.
\item[(iii)] Let \(S_1=\{s:q(s)\ge\E[q(S')\mid s]-\lambda\}\cup\{\text{terminal
states}\}\), where \(S'\) is the successor under \(\pi_{\mathrm{ref}}\).  If
every positive-probability successor of a state in \(S_1\) is again in
\(S_1\), then the one-step-lookahead rule, stopping at the first visit to
\(S_1\), is optimal.  If \(\ell(s)\in\arg\max_ar_{s,\pi_{\mathrm{ref}}}(a)\) at
every \(s\), then \(\E[q(S')\mid s]\ge q(s)\).
\item[(iv)] For an expected-evaluation budget \(\bar B\) that some rule meets,
\(\max\{\E[q(S_\tau)]:\E[\tau]\le\bar B\}=\min_{\lambda\ge0}\{\lambda\bar B
+V_\lambda(s_0)\}\), attained by randomizing, before decoding, between at most
two deterministic Markov rules that are both optimal for \(V_{\lambda^\star}\)
at an optimal multiplier \(\lambda^\star\).  Each stops where
\(q>C_{\lambda^\star}\) and continues where \(q<C_{\lambda^\star}\); the two
may differ only where \(q=C_{\lambda^\star}\) and at states they do not
visit.
\item[(v)] Let \(\hat\tau\) stop at the first state in
\(\{s:b(s)>\theta\}\cap G\), where \(b(s)\) is a score and \(G\) any
set of states (for example, states whose answer position is still masked),
decoding fully if none occurs, and let
\(\pi_{\mathrm c}\) be any Markov continuation policy with
\(q_{\mathrm c}(s)=r_{s,\pi_{\mathrm c}}(\ell(s))\).  Conditional on early
stopping, its agreement with a continued \(\pi_{\mathrm c}\) decode equals
\(\E[q_{\mathrm c}(S_{\hat\tau})\mid\hat\tau\text{ early}]\), which is at
least \(\theta+\E[(q_{\mathrm c}-b)(S_{\hat\tau})\mid\hat\tau\text{ early}]\)
and hence at least \(\theta\) whenever this conditional mean gap is
nonnegative.  If \(q_{\mathrm c}\) is replaced by \(1-\delta_{\ell}\), the
guarantee holds against every admissible continuation simultaneously.  If
\(b\le q\) at every state where the rule stops, then with
\(\lambda=1-\theta\) the plug-in rule stops only at states where stopping is
optimal in (ii), but it may continue at states where the optimal rule stops\textcolor{red}{.  Here \(q\) is
agreement with \(\pi_{\mathrm{ref}}\), so this clause concerns \(\pi_{\mathrm c}=\pi_{\mathrm{ref}}\).  At
\(\theta=0.65\) the implied price is \(\lambda=0.35\) agreement per model evaluation}.
Finally, its accuracy is at least that of full \(\pi_{\mathrm{ref}}\)
decoding minus \(\Pr(\ell(S_{\hat\tau})\neq A(X^{\mathrm{ref}}))\).
\item[(vi)] \textcolor{red}{\emph{A certificate from continuations.}  With \(\pi_{\mathrm c}\) and
\(q_{\mathrm c}\) as in (v) and a threshold \(\theta\in(0,1)\), at a visited state \(s\) draw \(R\) fresh
continuations under \(\pi_{\mathrm c}\), independent of each other and of everything else given \(s\),
and let \(N\) of them return \(\ell(s)\).  For \(\delta\in(0,1)\) let \(L_\delta(N,R)\) be the one-sided
Clopper--Pearson lower bound, the \(\delta\)-quantile of the \(\mathrm{Beta}(N,R-N+1)\) law (zero if
\(N=0\)).  Then \(\Pr\bigl(q_{\mathrm c}(s)<L_\delta(N,R)\mid s\bigr)\le\delta\).  Consider a rule that,
with \(R\) fixed, tests at most \(M\) states per decode almost surely, decides whether and where to
test from the history before that test's draws, and stops, returning \(\ell\), at the first tested
state with \(L_{\delta/M}(N,R)\ge\theta\).  It stops at a state with \(q_{\mathrm c}<\theta\) with
probability at most \(\delta\), and, for a continued \(\pi_{\mathrm c}\) decode from the stopping state
drawn independently of the certificate draws,
\(\Pr(\text{its answer agrees with that decode},\ \text{early stop})\ge\theta\,(\Pr(\text{early
stop})-\delta)\).  Each test costs \(R\) continuations.}
\end{enumerate}
\end{proposition}

\begin{proof}
(i) The equality is the definition of \(r_{s,\pi}\), and
\(1-r_{s,\pi}(\ell(s))\le\max_{r\in\mathcal R(s)}\{1-r(\ell(s))\}\) since
\(r_{s,\pi}\in\mathcal R(s)\).  For the utility bound,
\(v_{\ell(s)}-\langle v,r_{s,\pi}\rangle=\sum_{a'\ne\ell(s)}r_{s,\pi}(a')
(v_{\ell(s)}-v_{a'})\ge-\sum_{a'\neq\ell(s)}r_{s,\pi}(a')\ge-\delta_{\ell(s)}(s)\)
because \(v\) takes values in \([0,1]\).

(ii) The event \(\{\tau=t\}\) depends only on the first \(t\) reveals and the
rule's own randomness.  By (S2), conditional on that history and on
\(S_t=s\), the remaining \(\pi_{\mathrm{ref}}\) decode producing
\(X^{\mathrm{ref}}\) has law \(P_{s,\pi_{\mathrm{ref}}}\), so the conditional
agreement probability is \(q(S_\tau)\).  The problem is then an instance of
Theorem~\ref{thm:exact-reveal-control} with Lagrangian costs: decision states
are the nonterminal states, each has a ``continue'' action with kernel
\(\sum_i\pi_{\mathrm{ref}}(i\mid s)K_i(\cdot\mid s)\) pushed through
\(s_+(i,\cdot)\) and cost one, and a ``stop'' action of cost zero to a
terminal node of utility \(q(s)\).  Reveal-terminal states have utility
\(q(x)=1\).  The fixed-\(\lambda\) recursion of
\eqref{eq:expected-budget-dual} is the displayed one.  For fixed \(\lambda\)
this is an unconstrained finite-DAG problem with additive reward
\(-\lambda c\).  The backward-induction argument of the paragraph on
unconstrained optimal control applies verbatim.  Hence the deterministic
state-based rule that stops if and only if \(q(s)\ge C_\lambda(s)\) is
optimal.  For the bounds,
\(V_\lambda\le1\) by induction because \(q\le1\) and costs are nonnegative, so
\(C_\lambda(s)\le1-\lambda\).  Continuing to completion gives
\(V_\lambda(s)\ge1-\lambda m(s)\) by induction on \(m\), so
\(C_\lambda(s)\ge-\lambda+1-\lambda(m(s)-1)=1-\lambda m(s)\).  Hence
\(\lambda\le\theta_\lambda(s)\le\lambda m(s)\).

(iii) We show \(V_\lambda=q\) on \(S_1\) by backward induction.  At terminal
states both are one.  For a nonterminal \(s\in S_1\), every successor is in
\(S_1\), so by induction \(C_\lambda(s)=-\lambda+\E[q(S')\mid s]\le q(s)\) and
\(V_\lambda(s)=q(s)\), so stopping is optimal.  For \(s\notin S_1\),
\(q(s)<-\lambda+\E[q(S')\mid s]\le-\lambda+\E[V_\lambda(S')\mid s]=
C_\lambda(s)\), so continuing is strictly optimal.  The rule therefore takes an
optimal action at every state.  For the last claim, write \(a=\ell(s)\).  The
Markov property gives
\(r_{s,\pi_{\mathrm{ref}}}(a)=\E[r_{S',\pi_{\mathrm{ref}}}(a)\mid s]\), and
\(r_{S',\pi_{\mathrm{ref}}}(a)\le q(S')\) by the maximizing choice of
\(\ell(S')\).

(iv) This is the expected-cost part of Theorem~\ref{thm:exact-reveal-control}
applied to the graph in the proof of (ii).

(v) Conditional on the early-stop event, the identity follows from the
argument in (ii) with \(\pi_{\mathrm c}\) in place of \(\pi_{\mathrm{ref}}\),
and no terminal assumption is used.  On that event \(b>\theta\), which gives
the lower bound.  Replacing \(q_{\mathrm c}\) by
\(1-\delta_\ell\le q_{\mathrm c}\) uses (i).  If \(b\le q\) wherever the
rule stops, every stopping state has \(1-q<1-\theta=\lambda\), which is in
the stopping region of (ii).  The accuracy statement holds because returned and
full-decode answers can differ in correctness only when they disagree.

\textcolor{red}{(vi) By (S2) and the freshness of the continuations, conditional on the history up
to \(s\) the count \(N\) is \(\mathrm{Binomial}(R,q_{\mathrm c}(s))\).  The Clopper--Pearson bound is a
valid lower confidence bound.  For every \(q\in[0,1]\),
\(\Pr_{N\sim\mathrm{Bin}(R,q)}(L_\delta(N,R)>q)\le\delta\), which gives the first claim.  Index the tests
of one decode by \(t=1,\ldots,M\), let \(\mathcal F_t\) be the history up to the \(t\)-th tested state
\(S_t\) before its draws, and let \(E_t\) be the event that test \(t\) occurs and
\(q_{\mathrm c}(S_t)<L_{\delta/M}(N_t,R)\).  Whether test \(t\) occurs and \(S_t\) are
\(\mathcal F_t\)-measurable, so
\(\Pr(E_t)=\E[\mathbf 1\{\text{test }t\}\Pr(q_{\mathrm c}(S_t)<L_{\delta/M}(N_t,R)\mid\mathcal F_t)]
\le\delta/M\), and \(\Pr(\bigcup_tE_t)\le\delta\).  Stopping at a state with
\(q_{\mathrm c}<\theta\le L_{\delta/M}\) lies in \(\bigcup_tE_t\).  Finally, the continued decode is
independent of the certificate draws given the stopping state, so by (S2) its conditional agreement
with \(\ell(S_{\hat\tau})\) is \(q_{\mathrm c}(S_{\hat\tau})\), and the agreement probability on the
early-stop event is \(\E[q_{\mathrm c}(S_{\hat\tau})\mathbf 1\{\text{early}\}]\ge
\theta\Pr(\text{early},q_{\mathrm c}(S_{\hat\tau})\ge\theta)\ge\theta(\Pr(\text{early})-\delta)\).}
\end{proof}

In Section~\ref{sec:experiments-main}, \(b(s)\) is the saved-state leading
option mass and \(\theta=0.65\), and the saved states are exactly
\(S_{\hat\tau}\) on the early-stop event.  The continuation study therefore
estimates \(\widehat q\approx\E[q_{\mathrm c}(S_{\hat\tau})\mid\hat\tau\text{
early}]\) for the randomized-order continuation family.  The mean score
\(\overline b_\tau\) of Table~\ref{tab:continuation} is the mean of \(b\) on
the same event.  The reported excess \(\widehat q-\overline b_\tau\) of
\(0.0933\)--\(0.1185\) is the conditional mean gap in (v), not a pointwise
bound.  That continuation family differs from the deployed
reference decode, so (v) applies to it with \(\pi_{\mathrm c}\) the randomized
order.  \textcolor{red}{Its \(32\) continuations per saved state are draws of the kind used in (vi).
So (vi) turns each state's count into a lower confidence bound on its agreement.  A claim covering
all saved states at once needs the union bound of (vi).}

\subsubsection{Perturbed and estimated kernels}

\paragraph{Setting.}
Use the general acyclic graph of Theorem~\ref{thm:exact-reveal-control}, with
decision states \(\mathcal D\), terminal states \(\mathcal Z\), finite action
sets \(\mathcal U(s)\), and two kernel families \(T\) and \(\tilde T\) on the
same states and actions.  Let \(H(s)\) be the largest number of actions on a
path from \(s\) whose every transition has positive probability under \(T\)
or under \(\tilde T\) (so \(H(z)=0\) at terminal states), assume
\(H=\max_sH(s)<\infty\), and assume that every action is available and
viable under both, so that the two models share one set of admissible
policies.  A reveal decoder satisfies this with \(H\le L\) when every eligible
position is viable, as in Theorem~\ref{thm:policy-matters}(ii).  Let
\[
\epsilon=\max_{s\in\mathcal D,\,u\in\mathcal U(s)}
\mathrm{TV}\bigl(T_u(\cdot\mid s),\tilde T_u(\cdot\mid s)\bigr).
\]
Write \(\mathcal R(s),\tilde{\mathcal R}(s)\) for the two reachable answer-law
sets and \(V,\tilde V\) for expected utilities.

\begin{proposition}[Stability under kernel error]
\label{prop:kernel-stability}
\begin{enumerate}
\item[(i)] For every admissible \(\pi\) and state \(s\), the laws of the
complete trajectory, and hence of the terminal state and of the answer, under
\(T\) and \(\tilde T\) differ in total variation by at most \(H(s)\epsilon\).
\item[(ii)] The Hausdorff distance between \(\mathcal R(s)\) and
\(\tilde{\mathcal R}(s)\) in total variation is at most \(H\epsilon\);
\(|D_{\mathrm{TV}}(s)-\tilde D_{\mathrm{TV}}(s)|\le2H\epsilon\);
\(|\delta_a(s)-\tilde\delta_a(s)|\le H\epsilon\); and
\(|h_s(v)-\tilde h_s(v)|\le H\epsilon(\max_av_a-\min_av_a)\).
\item[(iii)] Let \(\Phi\) be a bounded payoff of the trajectory with
\(\Delta_\Phi=\sup\Phi-\inf\Phi\), for example \(U(Z)\) with
\(\Delta_\Phi=U_{\max}-U_{\min}\), or \(U(Z)-\lambda C\) at fixed
\(\lambda\).  If \(\tilde\pi\) maximizes \(\tilde\E_\pi[\Phi]\), then
\(\E_{\tilde\pi}[\Phi]\ge\sup_\pi\E_\pi[\Phi]-2H\epsilon\Delta_\Phi\).
\item[(iv)] Let \(\mathcal M\) be the set of decision state--action pairs, let
\(\hat T_u(\cdot\mid s)\) be the empirical law of \(n\) independent draws from
\(T_u(\cdot\mid s)\) at each \((s,u)\in\mathcal M\), and let
\(d\ge\max|\operatorname{supp}T_u(\cdot\mid s)|\).  With probability at least
\(1-\eta\),
\[
\max_{(s,u)\in\mathcal M}\mathrm{TV}\bigl(\hat T_u(\cdot\mid s),T_u(\cdot\mid s)\bigr)
\le\epsilon_n=\sqrt{\frac{d\ln2+\ln(|\mathcal M|/\eta)}{2n}},
\]
and (i)--(iii) then hold with \(\tilde T=\hat T\) and \(\epsilon=\epsilon_n\).
\end{enumerate}
\end{proposition}

\textcolor{red}{Part (i) uses the simulation-lemma argument of
\citet{kearns2002near} on the finite reveal graph.  Parts (ii)--(iv) carry it
to the reachable answer-law set, the sensitivity quantities
\(D_{\mathrm{TV}}\), \(\delta_a\) and \(h_s\), and the sample size for
measured graphs.}

\begin{proof}
(i) Induct on \(H(s)\).  At a terminal state both laws are the same point
mass.  At a decision state, \(\pi\) chooses \(u\) with probability
\(\alpha(u)\), the same under both models because the policy randomness is
private, and after \((u,s')\) uses a continuation policy defined for every
\(s'\).  Let \(\mu_{u,s'}\) and \(\tilde\mu_{u,s'}\) be the trajectory laws of
that continuation from \(s'\) under the two models, prefixed by \((s,u,s')\).
For mixtures,
\(\mathrm{TV}(\sum_xa_x\mu_x,\sum_xb_x\tilde\mu_x)\le\mathrm{TV}(a,b)+
\sum_xb_x\mathrm{TV}(\mu_x,\tilde\mu_x)\).  The first term bounds
\(\mathrm{TV}(\sum a_x\mu_x,\sum b_x\mu_x)\) by data processing through the
channel \(x\mapsto\mu_x\), and the second bounds
\(\mathrm{TV}(\sum b_x\mu_x,\sum b_x\tilde\mu_x)\) by joint convexity.
Applying this with \(a=T_u(\cdot\mid s)\) and \(b=\tilde T_u(\cdot\mid s)\)
and then averaging over \(u\) gives at most
\(\epsilon+\max_{s'}\mathrm{TV}(\mu_{u,s'},\tilde\mu_{u,s'})\le
\epsilon+(H(s)-1)\epsilon\), since every \(s'\) in the support of either kernel
has \(H(s')\le H(s)-1\).  Terminal states and answers are functions of the
trajectory, and total variation does not increase under functions.

(ii) Every \(r=r_{s,\pi}\in\mathcal R(s)\) has the partner
\(\tilde r_{s,\pi}\in\tilde{\mathcal R}(s)\) at distance at most
\(H\epsilon\), and conversely, because the policy sets coincide.  For any
\(r_1,r_2\in\mathcal R(s)\) with partners \(\tilde r_1,\tilde r_2\), the
triangle inequality gives
\(\tilde D_{\mathrm{TV}}(s)\ge\mathrm{TV}(\tilde r_1,\tilde r_2)\ge
\mathrm{TV}(r_1,r_2)-2H\epsilon\).  Maximize, and exchange the models.  Also
\(|r(a)-\tilde r(a)|\le\mathrm{TV}(r,\tilde r)\).  For \(v\) with midpoint
\(\bar v\), \(|\langle v,r-\tilde r\rangle|=|\langle v-\bar v\mathbf 1,
r-\tilde r\rangle|\le\tfrac12(\max v-\min v)\lVert r-\tilde r\rVert_1\).  Take
maxima over partnered points.

(iii) As in (ii), \(|\E_\pi[\Phi]-\tilde\E_\pi[\Phi]|\le
H\epsilon\Delta_\Phi\) for every \(\pi\).  Hence for every \(\pi\),
\(\E_{\tilde\pi}[\Phi]\ge\tilde\E_{\tilde\pi}[\Phi]-H\epsilon\Delta_\Phi\ge
\tilde\E_\pi[\Phi]-H\epsilon\Delta_\Phi\ge\E_\pi[\Phi]-2H\epsilon\Delta_\Phi\).

(iv) Fix \((s,u)\) and write \(S=\operatorname{supp}T_u(\cdot\mid s)\).  The
empirical law is supported in \(S\), so
\(\mathrm{TV}(\hat T,T)=\max_{C\subseteq S}\{\hat T(C)-T(C)\}\).  For fixed
\(C\), \(\hat T(C)\) is the mean of \(n\) independent
\(\mathrm{Bernoulli}(T(C))\) variables, and Hoeffding's inequality gives
\(\Pr(\hat T(C)-T(C)\ge\epsilon)\le e^{-2n\epsilon^2}\).  A union bound over
at most \(2^d\) subsets and \(|\mathcal M|\) pairs gives failure probability
at most \(|\mathcal M|2^de^{-2n\epsilon^2}\), which equals \(\eta\) at
\(\epsilon=\epsilon_n\).  Because \(\operatorname{supp}\hat T\subseteq
\operatorname{supp}T\), every \(\hat T\)-path is a \(T\)-path, so the horizon
and admissibility assumptions transfer.
\end{proof}

The bound in (i) can be sharpened to the expected sum
\(\E_{\pi}[\sum_t\epsilon(S_t,U_t)]\) of per-step errors along the trajectory,
by the same induction, with the expectation taken under \(\tilde T\) (or, by
exchanging the roles of the two models in the mixture bound, under \(T\)).  For a DLM the kernels at evaluated states are exact
forward passes, so \(\epsilon\) measures numerical differences, for example
from precision or batch composition, or the error of a surrogate when states
are not evaluated.  When \(d\) is a vocabulary size, (iv) is informative only
for kernels restricted to a small support, such as nucleus-truncated or
answer-level transitions.  \textcolor{red}{The bound in (iv) needs \(n\) draws at
each of the \(|\mathcal M|\) state--action pairs.  Its total cost is thus
\(n|\mathcal M|\) model evaluations, which grows exponentially with output
length.}  The hard-budget statement of
Theorem~\ref{thm:exact-reveal-control} also transfers when the feasible action
sets \(\mathcal U_b(s)\) are the same under both kernels, for example when
costs depend only on the action.  Probing or lookahead computations enter
Theorem~\ref{thm:exact-reveal-control} as actions with their evaluation cost,
provided their results are recorded in the Markov state.  The budgeted
programs then value such information net of its cost.

\subsubsection{Value of revealed history}
\label{app:revealed-history}

\paragraph{Construction for Corollary~\ref{cor:marginal-only-control}(ii).}
Fix \(0<\epsilon<\tfrac12\).  Take three binary positions \(0,1,2\) in blocks
\(\{0\}\) and \(\{1,2\}\), utility \(U(x)=\mathbf 1\{x_1=x_2\}\), and
\(K_0(1\mid\varnothing)=\tfrac12\).  After \(X_0=x_0\), let
\(K_1(1\mid s)=0.8\) and \(K_2(1\mid s)=0.3\) in both branches.  If
\(x_0=0\), use field A of Corollary~\ref{cor:marginal-only-control}: after
position \(1\) is revealed, position \(2\) copies it with probability
\(1-\epsilon\); after position \(2\) is revealed, position \(1\) anti-copies it
with probability \(1-\epsilon\).  If \(x_0=1\), use field B, which swaps the
two continuation rules.  Then every kernel is strictly positive, and:
\begin{enumerate}
\item[(C1)] every policy whose distribution over the second reveal does not
depend on \(x_0\), in particular every marginal-only rule (including
confidence ordering) and both fixed orders, has expected utility exactly
\(\tfrac12\);
\item[(C2)] the policy that reveals position \(1\) second when \(x_0=0\) and
position \(2\) second when \(x_0=1\) has expected utility \(1-\epsilon\), the
maximum over all admissible policies;
\item[(C3)] the gap is \((1-2\epsilon)/2\) in expectation over the decoder's
own draw of \(X_0\), with no worst case over fields.
\end{enumerate}

\begin{proof}[Proof of Corollary~\ref{cor:marginal-only-control}(ii)]
Position \(0\) is the only eligible position at the root, and after the second
reveal one position remains, so the only decision is the second reveal.  In
field A, revealing position \(1\) first gives agreement with probability
\(1-\epsilon\) whatever \(x_1\) is, and revealing position \(2\) first gives
agreement only when the anti-copy fails, with probability \(\epsilon\).  Field
B swaps these values.  The marginals and every earlier quantity a rule could
read, other than the value \(x_0\), are the same in both branches.  If such a
rule reveals position \(1\) second with probability \(\rho\) in both branches,
its value is
\(\tfrac12[\rho(1-\epsilon)+(1-\rho)\epsilon]+
\tfrac12[\rho\epsilon+(1-\rho)(1-\epsilon)]=\tfrac12\), for every
\(\rho\in[0,1]\).  The adaptive policy attains the larger value \(1-\epsilon\)
in each branch, which is the branchwise maximum, so no policy does better.
Subtracting gives \((1-2\epsilon)/2\).  Every kernel takes values in
\(\{\epsilon,1-\epsilon,0.2,0.3,0.7,0.8,\tfrac12\}\subset(0,1)\).
\end{proof}

Exact rational enumeration at \(\epsilon=\tfrac1{10}\) gives \(\tfrac9{10}\)
for the adaptive policy and \(\tfrac12\) for both fixed orders and for every
marginal-only rule on a grid of \(\rho\), a gap of \(\tfrac25\).  Part (i) of Corollary~\ref{cor:marginal-only-control}
needed a worst case over two decoders.  Here one decoder's own revealed token
selects the field, so the loss of marginal-only rules is an expected loss.  By
Theorem~\ref{thm:policy-matters}(i) the kernels of this decoder are
not compatible with any joint law, since policy changes its output law.

\subsection{Several Reveals per Evaluation}
\label{app:multi-reveal}

Theorem~\ref{thm:policy-matters}(iii) concerns decoders that reveal one position per
model evaluation.  Parallel decoders reveal a set of positions per evaluation
and draw the revealed tokens independently from their current kernels.  This
subsection bounds how far such decoders can move from the single-reveal
reachable set.

\paragraph{Setting.}
Assume (S1)--(S3) and (A1)--(A2) of Appendix~\ref{app:policy-matters}, and write
\(s\cup y_S\) for the state obtained from \(s\) by setting \(x_i=y_i\) for all
\(i\in S\).  At each state an admissible family \(\mathcal S(s)\) of nonempty
sets is given.  It depends only on which positions are revealed, every
\(S\in\mathcal S(s)\) satisfies \(S\subseteq\mathcal I(s)\), and
\(\mathcal S(s)\neq\varnothing\) at nonterminal states (A2m).  A
\emph{set-action policy} chooses \(A_t\in\mathcal S(S_t)\) as a function of the
history and private randomness only, so the set is fixed before the tokens are
drawn.  The revealed tokens are then drawn from the product-of-marginals kernel
\[
K^{\otimes}_S(y_S\mid s)=\prod_{i\in S}K_i(y_i\mid s),
\qquad S_{t+1}=S_t\cup y_{A_t}.
\]
Let \(\mu_{s,\pi}\) be the completed-output law and \(D^{(m)}(s)\) the supremum
of \(\mathrm{TV}(\mu_{s,\pi},\mu_{s,\pi'})\) over set-action policies whose sets
have size at most \(m\).  If every admissible set is a singleton, this is the
diameter \(D^X(s)\) of Theorem~\ref{thm:policy-matters}(iii).  For an order \(\sigma\) of
\(S\) let
\(P^{\sigma}_S(y_S\mid s)=\prod_{u=1}^{|S|}K_{\sigma_u}(y_{\sigma_u}\mid s\cup y_{\sigma_{<u}})\),
so that \(P^{ij}_s=P^{(i,j)}_{\{i,j\}}\).

\begin{definition}[Total-correlation term]
Let \(\mathcal J_S(s)\) be the set of laws of \(y_S\) produced by single-reveal
sub-policies from \(s\) that reveal exactly the positions of \(S\), in an order
that may be adaptive and randomized.  Define
\[
\mathrm{TC}_S(s)=\min_{J\in\mathcal J_S(s)}\mathrm{TV}\bigl(K^{\otimes}_S(\cdot\mid s),J\bigr),
\qquad
T_\pi(s)=\E_\pi\Bigl[\sum_{t\ge0}\mathrm{TC}_{A_t}(S_t)\Bigr],
\qquad
T(s)=\sup_\pi T_\pi(s),
\]
where the expectation is under \(\pi\)'s own set-action process.
\end{definition}

By (A2), all of \(S\) stays eligible while it is revealed, so these
sub-policies are admissible.  \(\mathcal J_S(s)\) is convex, since a sub-policy
may randomize its first step, and it is the convex hull of the finitely many
laws of deterministic sub-policies, so the minimum is attained.  It contains
every \(P^\sigma_S\), \(\mathrm{TC}_{\{i\}}\equiv0\), and the definition favors
no order.  Write \(\mathrm{TC}^\sigma_S(s)=\mathrm{TV}(K^\otimes_S(\cdot\mid s),P^\sigma_S(\cdot\mid s))\ge\mathrm{TC}_S(s)\).
Every upper bound below also holds with \(\mathrm{TC}^\sigma\) in place of
\(\mathrm{TC}\).

\paragraph{Step 1 (hybrid bound).}
For every order \(\sigma\) of \(S\),
\[
\mathrm{TC}^\sigma_S(s)\le\sum_{u=2}^{|S|}\E\Bigl[\mathrm{TV}\Bigl(K_{\sigma_u}(\cdot\mid s),\,
K_{\sigma_u}\bigl(\cdot\mid s\cup y_{\sigma_{<u}}\bigr)\Bigr)\Bigr],
\]
with the prefix \(y_{\sigma_{<u}}\) drawn from the product of the current
marginals \(\prod_{v<u}K_{\sigma_v}(\cdot\mid s)\), and with equality when
\(|S|=2\).

\begin{proof}
For \(u=0,\ldots,|S|\), let \(G_u\) be the law of \(y_S\) in which
\(y_{\sigma_1},\ldots,y_{\sigma_u}\) are drawn independently from
\(K_{\sigma_v}(\cdot\mid s)\) and \(y_{\sigma_{u+1}},\ldots,y_{\sigma_{|S|}}\)
are then drawn sequentially from \(K_{\sigma_v}(\cdot\mid s\cup y_{\sigma_{<v}})\).
Then \(G_0=G_1=P^\sigma_S\), because the first coordinate is drawn from
\(K_{\sigma_1}(\cdot\mid s)\) in both, and \(G_{|S|}=K^\otimes_S\).  For
\(u\ge2\), \(G_{u-1}\) and \(G_u\) share the product law of
\(y_{\sigma_{<u}}\) and the kernel of \(y_{\sigma_{>u}}\) given
\(y_{\sigma_{\le u}}\), and differ only in the conditional law of
\(y_{\sigma_u}\) given \(y_{\sigma_{<u}}\), which is
\(K_{\sigma_u}(\cdot\mid s\cup y_{\sigma_{<u}})\) in \(G_{u-1}\) and
\(K_{\sigma_u}(\cdot\mid s)\) in \(G_u\).  Two such laws are at total variation
equal to the expected total variation of the differing conditionals, which is
the \(u\)-th summand.  The triangle inequality gives the bound.  For
\(|S|=2\) the only nonzero step is \(G_1=P^\sigma_S\) to \(G_2=K^\otimes_S\), so
the bound is an equality.
\end{proof}

\paragraph{Step 2 (set-action policies are close to single-reveal policies).}
Under (A1), (A2), and (A2m), for every set-action policy \(\pi\) from \(s\)
there is an admissible single-reveal policy \(\tilde\pi\) with
\(\mathrm{TV}(\mu_{s,\pi},\mu_{s,\tilde\pi})\le T_\pi(s)\).

\begin{proof}
\emph{Construction.}  \(\tilde\pi\) keeps a macro-history, the sequence of
pairs \((A_t,y_{A_t})\), and shares \(\pi\)'s private randomness.  At a
macro-history \(h\) ending at state \(s'\), it draws \(S\) from \(\pi\)'s rule at
\(h\) and then runs a sub-policy \(\rho_{S,s'}\) whose law \(J_S\) on \(y_S\)
attains the minimum defining \(\mathrm{TC}_S(s')\), revealing the positions of
\(S\) one at a time.  It then appends \((S,y_S)\) to the macro-history and
repeats.  Its continuation depends on the macro-history only, not on the order
used inside \(\rho_{S,s'}\), and it is defined at every macro-history,
including those it reaches with probability zero.

\emph{Bound.}  Induct on the number of masked positions.  At terminal states
both sides vanish.  Fix a macro-history \(h\) ending at \(s'\), let
\(\alpha_h\) be \(\pi\)'s action law at \(h\), and let
\(\nu_y=\mu_\pi(h,S,y)\) and \(\tilde\nu_y=\mu_{\tilde\pi}(h,S,y)\) be the two
continuation laws after \((S,y)\).  Both processes are at the same state after
the same macro-history, so
\[
\mu_\pi(h)-\mu_{\tilde\pi}(h)=\sum_S\alpha_h(S)\Bigl[\sum_y\bigl(K^\otimes_S(y\mid s')-J_S(y)\bigr)\tilde\nu_y
+\sum_yK^\otimes_S(y\mid s')\bigl(\nu_y-\tilde\nu_y\bigr)\Bigr].
\]
Each \(\tilde\nu_y\) is a probability law, so the first sum has total
variation at most \(\mathrm{TV}(K^\otimes_S(\cdot\mid s'),J_S)=\mathrm{TC}_S(s')\).
The second has total variation at most
\(\sum_yK^\otimes_S(y\mid s')\,\mathrm{TV}(\nu_y,\tilde\nu_y)\), and by the
induction hypothesis \(\mathrm{TV}(\nu_y,\tilde\nu_y)\le T_\pi(h,S,y)\), the
remaining expected sum under \(\pi\).  Summing gives
\(\mathrm{TV}(\mu_\pi(h),\mu_{\tilde\pi}(h))\le
\E_{\alpha_h}\bigl[\mathrm{TC}_S(s')+\E_{K^\otimes_S}T_\pi(h,S,y)\bigr]=T_\pi(h)\).
\end{proof}

\paragraph{Part (iv) in full.}
Under (A1), (A2), and (A2m), for all set-action policies \(\pi,\pi'\) from
\(s\),
\[
\mathrm{TV}(\mu_{s,\pi},\mu_{s,\pi'})\le D^X(s)+T_\pi(s)+T_{\pi'}(s),
\]
hence \(D^{(m)}(s)\le D^X(s)+2T(s)\le\Upsilon(s)+2T(s)\).
Moreover:
\begin{enumerate}
\item[(iv-a)] the answer law \(r_{s,\pi}\) lies within total variation
\(T_\pi(s)\) of the single-reveal reachable set \(\mathcal R(s)\);
\item[(iv-b)] let \(\bar\tau_m\) bound
\(\mathrm{TV}(K_j(\cdot\mid s'),K_j(\cdot\mid s'\cup y_A))\) over states \(s'\)
reached with positive probability by any interleaving of set and single
reveals, sets \(|A|\le m-1\), values \(y_A\) in the support of the product
law, and \(j\notin A\).  If \(s_0\) has \(L\) masked positions, then
\(T(s_0)\le(L-\lceil L/m\rceil)\bar\tau_m\).  If, in addition, \(\bar\kappa\)
bounds \(c_{ij}\) over states reached by the mixed set and single process and
pairs in the same current block of sizes \(B_1,\ldots,B_n\), then
\(D^{(m)}(s_0)\le\bar\kappa\sum_\ell B_\ell(B_\ell-1)+2(L-\lceil L/m\rceil)\bar\tau_m\);
\item[(iv-c)] if every admissible set is a singleton, then \(T\equiv0\) and the
bound is that of Theorem~\ref{thm:policy-matters}(iii).
\end{enumerate}

\begin{proof}[Proof of Theorem~\ref{thm:policy-matters}(iv)]
Take \(\tilde\pi,\tilde\pi'\) from Step~2.  The triangle
inequality gives
\(\mathrm{TV}(\mu_{s,\pi},\mu_{s,\pi'})\le T_\pi(s)+\mathrm{TV}(\mu_{s,\tilde\pi},\mu_{s,\tilde\pi'})+T_{\pi'}(s)\),
and the middle term is at most \(D^X(s)\le\Upsilon(s)\) by
Theorem~\ref{thm:policy-matters}(iii), whose admissible policies may depend on the
history.  Item (iv-a) is Step~2 with data processing
through the answer map, since \(r_{s,\tilde\pi}\in\mathcal R(s)\).  For item (iv-b), Step~1 bounds each step's term by
\((|A_t|-1)\bar\tau_m\), because each prefix has at most \(m-1\) product-drawn
values.  A decode with \(N\) evaluations satisfies
\(\sum_t(|A_t|-1)=L-N\), and \(N\ge\lceil L/m\rceil\) because each evaluation
reveals at most \(m\) positions.  This holds whether or not every set has size
exactly \(m\).  The block term is
Theorem~\ref{thm:policy-matters}(iii)(a), applied at \(s_0\).  Item (iv-c) holds
because \(\mathrm{TC}_{\{i\}}=0\).
\end{proof}

\paragraph{Compatible conditionals.}
Suppose \(\kappa(s')=0\) at every state \(s'\) reached with positive
probability by any interleaving of single and set reveals.  The condition must
cover product-reached states, because a product draw can produce values
\(y_S\) that no sequential reveal produces.  By
Theorem~\ref{thm:policy-matters}(i), every single-reveal policy from such an
\(s'\) has the same completed-output law \(Q_{s'}\), and
\(Q_{s'}(X_i\in\cdot)=K_i(\cdot\mid s')\).  Every adaptive sub-policy revealing
\(S\) produces \(Q_{s'}(X_S\in\cdot)\), so \(\mathcal J_S(s')\) is this one point
and
\(\mathrm{TC}_S(s')=\mathrm{TV}\bigl(\bigotimes_{i\in S}Q_{s'}(X_i\in\cdot),Q_{s'}(X_S\in\cdot)\bigr)\),
the total-variation total correlation of the joint the model implies at
\(s'\).  The single-reveal term then vanishes, \(D^X(s)=0\), and
Theorem~\ref{thm:policy-matters}(iv) gives \(D^{(m)}(s)\le2T(s)\).  The total
correlation remains as a bias.  For a set-action policy with deterministic
first action \(S\),
\(\mathrm{TC}_S(s)\le\mathrm{TV}(\mu_{s,\pi},Q_s)\le T_\pi(s)\).  The upper side
is Step~2 with \(\mu_{s,\tilde\pi}=Q_s\).  The lower side
projects onto \(x_S\), whose law is \(K^\otimes_S\) under \(\pi\) and
\(Q_s(X_S\in\cdot)\) under \(Q_s\).  A parallel decoder is therefore biased away
from the joint that every sequential order reproduces, even when all
commutators vanish.

\paragraph{No lower bound from single-reveal commutators.}
For classes that reveal exactly \(m\) positions per evaluation, no bound
\(D^{(m)}(s)\ge\Lambda(s)-C\,T(s)\) can hold.  Take \(L=m=2\) binary positions,
uniform root kernels, \(K_2(\cdot\mid x_1=y)=\delta_y\), and
\(K_1(\cdot\mid x_2=y)\) uniform.  Then \(c_{12}=\tfrac12=\Lambda\),
\(K_1\otimes K_2=P^{21}\in\mathcal J_{\{1,2\}}\) so \(T=0\), and the only action
\(\{1,2\}\) gives \(D^{(2)}=0\).

\paragraph{A forward-pass certificate.}
The term \(D^X(s_0)\) needs the full state graph, and the envelope of
Theorem~\ref{thm:policy-matters}(iii)(a) is vacuous for unrestricted decoding at
\(L=256\).  Item (iv-a) can, however, be certified along a decode.  For one decoding
path \(\pi\) that chooses each set \(A_t\) from the current state before
sampling, let \(\sigma^t\) be the left-to-right order of \(A_t\) and define
\[
\mathcal T_\pi=\E_\pi\Bigl[\sum_t\sum_{u=2}^{|A_t|}\mathrm{TV}\Bigl(K_{\sigma^t_u}(\cdot\mid S_t),\,
K_{\sigma^t_u}\bigl(\cdot\mid S_t\cup y_{\sigma^t_{<u}}\bigr)\Bigr)\Bigr],
\]
where the \(y\) are the tokens the path actually drew and \(K\) is the
sampling law after temperature and nucleus truncation.  The path's own draws
are the product-law prefixes of Step~1, so given \(S_t\) and
\(A_t\) the inner sum has expectation at least
\(\mathrm{TC}^{\sigma^t}_{A_t}(S_t)\ge\mathrm{TC}_{A_t}(S_t)\).  Hence
\(\mathcal T_\pi\ge T_\pi\), and by Theorem~\ref{thm:policy-matters}(iv) the
path's answer law is within \(\mathcal T_\pi\) of \(\mathcal R(s)\).  The
realized sum is an unbiased estimate of the per-path hybrid upper bound on
\(T_\pi\).  It needs \(|A_t|-1\) extra
forward passes per evaluation (three for four reveals) and no labels.  The
certificate is per path.  For a four-path plurality vote, independence and
subadditivity of total variation over product laws put the voted answer law
within \(\sum_{k=1}^4\mathcal T_{\pi_k}\) of a vote over four single-reveal
policies.  It covers the random-order paths and the margin, entropy, and
left-to-right paths of Section~\ref{sec:portfolio-main}, which choose
positions from state-level quantities.  It does not cover confidence-selected
paths, which choose positions after sampling.  Given the chosen set, their
revealed tokens are not drawn from \(K^\otimes\).  The statement treats the
kernels as exactly order-free.  Batched floating-point evaluation satisfies
(A1) only approximately.  We have not measured \(\mathcal T_\pi\).  It is
informative only if the per-evaluation term averages well below one over the
number of evaluations.

\paragraph{Numerical check.}
On exactly enumerated three-slot graphs with four tokens, \(600\) built from
trained kernels (\(300\) each from Dream-7B and LLaDA-1.5, as in
Appendix~\ref{app:m193-trained-graph}) and \(200\) random compatible fields,
none of the bounds \(\mathrm{TV}(\mu_{s,\pi},\mu_{s,\pi'})\le D^X+T_\pi+T_{\pi'}\),
\(D^{(2)}\le D^X+2T\), and \(D^{(2)}\le\Upsilon+2T\) is violated, either for
pure pair reveals or for the class that mixes single and pair reveals.  The equality
of Step~1 for pairs holds to \(2.2\times10^{-16}\).  On the
compatible fields \(D^X=0\), while pair reveals alone produce mean widths of
\(0.21\) to \(0.32\).

\subsection{When Mixing Helps in the Large-Ensemble Limit}
\label{app:regimes}
\label{app:regime}

Theorem~\ref{thm:vote-geometry}(c) sorts prompts by margin signs.  This
subsection makes the resulting large-\(k\) regimes and their aggregate
consequences precise.

\paragraph{Setting.}
Use the setting and vote of Theorem~\ref{thm:vote-geometry} with a finite tested
family \(\Pi_0\).  For a prompt \(x\) with reference answer \(a^\star_x\), let
\(r_{x,p}\) be the answer law of \(p\in\Pi_0\), let \(\mathcal A_x\) be the
finite set of non-sentinel answers that equal \(a^\star_x\) or lie in the
support of some \(r_{x,p}\), and read the maximum in \(\gamma\) over an empty
set as \(0\).  For \(w\in\Delta(\Pi_0)\) write
\(\bar r_{x,w}=\sum_pw_pr_{x,p}\) and \(\gamma_x(w)=\gamma(\bar r_{x,w})\).  For
rational \(w\), the composition with \(kw_p\) paths at \(p\) is defined for
\(k\in K_w=\{k\ge1:kw_p\in\mathbb N\ \forall p\}\), has mean law exactly
\(\bar r_{x,w}\), and has voted accuracy \(\mathrm{Acc}_{k,x}(w)\); limits in
\(k\) run along \(K_w\).  The homogeneous ensemble of \(p\) is \(w=\mathbf e_p\).
Let
\[
g_x=\max_p\gamma_x(\mathbf e_p),\qquad \Gamma_x=\max_{w\in\Delta(\Pi_0)}\gamma_x(w),
\]
and define the classes
\[
H=\{g_x>0\},\quad G=\{g_x\le0<\Gamma_x\},\quad D=D^-\cup D^0,\quad
D^-=\{\Gamma_x<0\},\quad D^0=\{\Gamma_x=0\},
\]
which are the classes of Theorem~\ref{thm:vote-geometry}(c), with \(D^0\) the
boundary class.  For \(p\in\Pi_0\) let \(H_p=\{\gamma_x(\mathbf e_p)>0\}\subseteq H\)
and \(T_p=\{\gamma_x(\mathbf e_p)=0<r_{x,p}(a^\star_x)\}\), the prompts on which
\(p\) is exactly tied.  For a law \(r\) with \(\gamma(r)=0<r(a^\star)\), the tie
multiplicity \(m(r)\ge1\) is the number of wrong non-sentinel answers \(b\) with
\(r(b)=r(a^\star)\).

\paragraph{Rates.}
(R1) If \(\gamma=\gamma_x(w)>0\) and \(k\ge2/\gamma\), then
\(1-\mathrm{Acc}_{k,x}(w)\le|\mathcal A_x|e^{-k\gamma^2/2}\).
(R2) Let \(k\) paths be independent with law \(r\), where \(\gamma(r)=0\) and
\(\varrho=r(a^\star)>0\).  Let \(m=m(r)\), let \(\mathcal C\) consist of
\(a^\star\) and the \(m\) tied wrong answers, and let
\(\delta=\varrho-\max_{c\in\mathcal A_x\setminus\mathcal C}r(c)\), with
\(\delta=\varrho\) if that set is empty.  Then for every \(k\),
\(\bigl|\mathrm{Acc}_k(r,\ldots,r)-\tfrac1{m+1}\bigr|\le|\mathcal A_x|e^{-k\delta^2/2}\).
If \(r(a^\star)=0\), the accuracy is \(0\) for every \(k\).

\begin{proof}[Proof of (R1) and (R2)]
(R1) Since \(\bar r(a^\star)\ge\gamma\), \(k\bar r(a^\star)\ge2\) and
\(k\bar r(a^\star)-1\ge k\bar r(a^\star)/2\), so the last term in
Theorem~\ref{thm:vote-geometry}(b) is at most
\(e^{-k\bar r(a^\star)^2/2}\le e^{-k\gamma^2/2}\).  The first sum there has at most
\(|\mathcal A_x|-1\) terms, each at most \(e^{-k\gamma^2/2}\).

(R2) First let \(k\ge4/\varrho\).  Let \(N_c\) be the count of answer \(c\) and
\(E_k\) the event that \(N_t>k(\varrho-\delta/2)\) for all \(t\in\mathcal C\) and
\(N_c<k(\varrho-\delta/2)\) for all \(c\in\mathcal A_x\setminus\mathcal C\).  Each
\(N_t\) has mean \(k\varrho\) and each such \(N_c\) has mean at most
\(k(\varrho-\delta)\), so Hoeffding's inequality and a union bound give
\(\Pr(E_k^c)\le|\mathcal A_x|e^{-k\delta^2/2}\).  On \(E_k\) every \(t\in\mathcal C\)
has \(N_t>k\varrho/2\ge2\), so no sentinel and no answer outside \(\mathcal C\)
reaches the maximal count, the winner set lies in \(\mathcal C\), and the credits
of the elements of \(\mathcal C\) sum to one.  Any permutation of \(\mathcal C\)
preserves the law of the paths, since all of \(\mathcal C\) has mass
\(\varrho\), and preserves \(E_k\).  Hence the expected credit of \(a^\star\) on
\(E_k\) is \(\Pr(E_k)/(m+1)\), and
\(\mathrm{Acc}_k\in[\Pr(E_k)/(m+1),\Pr(E_k)/(m+1)+\Pr(E_k^c)]\), which gives the
bound.  If \(k<4/\varrho\), then \((m+1)\varrho\le1\) and \(\delta\le\varrho\) give
\(k\delta^2/2<2\delta\le2/(m+1)\), so the right side exceeds
\((m+1)e^{-2/(m+1)}>m/(m+1)\), which bounds the left side.  If
\(r(a^\star)=0\), the answer \(a^\star\) is never returned.
\end{proof}

\paragraph{Part (h) in full: large-ensemble regimes.}
Fix a prompt \(x\) and let \(\psi_x(p)=1\) if \(\gamma_x(\mathbf e_p)>0\),
\(\psi_x(p)=1/(m(r_{x,p})+1)\) if \(x\in T_p\), and \(\psi_x(p)=0\) otherwise.  Along
any fixed rational composition, \(\mathrm{Acc}_{k,x}(w)\to1\) if
\(\gamma_x(w)>0\) and \(\mathrm{Acc}_{k,x}(w)\to0\) if \(\gamma_x(w)<0\), with
errors at most \(|\mathcal A_x|e^{-k\gamma_x(w)^2/2}\) (for \(k\ge2/\gamma_x(w)\)) and
\(e^{-k\gamma_x(w)^2/2}\) respectively, and
\(\lim_k\mathrm{Acc}_{k,x}(\mathbf e_p)=\psi_x(p)\) for every \(p\).
Consequently:
\begin{enumerate}
\item[(i)] if \(x\in H\), a single policy reaches limiting accuracy \(1\), at
rate \(|\mathcal A_x|e^{-kg_x^2/2}\);
\item[(ii)] if \(x\in G\), every homogeneous ensemble has limiting accuracy
at most \(1/2\), and \(0\) unless some tested policy is exactly tied, while some
fixed rational composition reaches \(1\);
\item[(iii)] if \(x\in D^-\), every composition of every size has accuracy at
most \(e^{-k\Gamma_x^2/2}\);
\item[(iv)] if \(x\in D^0\), compositions with \(\gamma_x(w)<0\) have limit
\(0\) and homogeneous ensembles have limit \(\psi_x(p)\le1/2\), but heterogeneous
compositions with \(\gamma_x(w)=0\) have no universal limit.
\end{enumerate}

\begin{proof}[Proof sketch of the regimes]
The two limits and rates are (R1) and
Theorem~\ref{thm:vote-geometry}(b), since \(\bar r_{x,kw}=\bar r_{x,w}\) along
\(K_w\).  The homogeneous limits add (R2).  For (ii),
\(w\mapsto\gamma_x(w)\) is a minimum of finitely many linear functions, so
\(\{w:\gamma_x(w)>0\}\) is nonempty and relatively open in the simplex and
contains a rational point.  For (iii), every composition has
\(\gamma(\bar r_{x,n})\le\Gamma_x<0\).  For (iv), let
\(p_1=\tfrac13\mathbf e_{a^\star}+\tfrac23\mathbf e_b\)
and \(p_2=\tfrac13\mathbf e_{a^\star}+\tfrac23\mathbf e_{c}\).  Both have
\(\gamma=-\tfrac13\), and \(\gamma_x(w)=\tfrac13-\tfrac23\max(w_1,w_2)\) attains
\(\Gamma_x=0\) only at \(w=(\tfrac12,\tfrac12)\).  This prompt is therefore in
\(D^0\) with no tied tested policy.  Exact count sums for that
composition give accuracy \(0.3834\), \(0.3917\), \(0.3948\), and \(0.3962\) at
\(k=20\), \(100\), \(400\), and \(1{,}600\), so its limit is about \(0.40\), while a
single law equal to the mean, uniform on the three answers, has tie value
\(\tfrac13\).  The claim that every composition has limit zero on \(D\)
therefore holds on \(D^-\) only.
\end{proof}

\paragraph{Aggregate bound.}
Let \(\nu\) be a distribution over prompts with \(|\mathcal A_x|\) bounded
\(\nu\)-almost surely.  Let \(J_{\mathrm{hom}}(p)=\lim_k\E_{x\sim\nu}\mathrm{Acc}_{k,x}(\mathbf e_p)=\E_\nu\psi_x(p)\),
which exists by dominated convergence, and let
\(J^\star_{\mathrm{hom}}=\max_pJ_{\mathrm{hom}}(p)\).  The limiting gain of the
best fixed composition over the best homogeneous ensemble is
\[
\Delta=\sup_{w\in\Delta(\Pi_0)\cap\mathbb Q^{\Pi_0}}\ \limsup_{k\in K_w}\E_\nu\mathrm{Acc}_{k,x}(w)-J^\star_{\mathrm{hom}}.
\]

\paragraph{Part (h) in full: when mixing helps.}
For every \(p\in\Pi_0\),
\(\Delta\le\nu(G)+\nu(H\setminus H_p)+\nu(D^0)\), where \(H\setminus H_p\) is
the set of \(H\) prompts on which \(p\) has non-positive margin.  Hence
\[
\Delta\le\nu(G)+\nu(D^0)+\min_p\nu(H\setminus H_p).
\]
Call the prompt distribution \emph{tie-free} if \(\nu\{\Gamma_x=0\}=0\),
\(\nu(T_p)=0\) for every \(p\in\Pi_0\), and \(\nu\{\gamma_x(w)=0\}=0\) for every
rational \(w\in\Delta(\Pi_0)\).  Under this assumption,
\[
\Delta=\sup_w\nu\{\gamma_x(w)>0\}-\max_p\nu(H_p)\le\nu(G)+\min_p\nu(H\setminus H_p).
\]

\begin{proof}
Fix a rational \(w\) and any \(p\).  By the large-ensemble regimes above,
\(\limsup_k\mathrm{Acc}_{k,x}(w)-\psi_x(p)\) is at most \(1-1=0\) on \(H_p\), at
most \(0\) on \(D^-\), and at most \(1\) on \(G\), \(D^0\), and \(H\setminus H_p\).
The accuracies are bounded by one, so reverse Fatou gives
\(\limsup_k\E_\nu\mathrm{Acc}_{k,x}(w)\le\E_\nu\limsup_k\mathrm{Acc}_{k,x}(w)\).
Subtract \(J_{\mathrm{hom}}(p)=\E_\nu\psi_x(p)\), use
\(J^\star_{\mathrm{hom}}\ge J_{\mathrm{hom}}(p)\), and take the supremum over
\(w\).  Under tie-freeness, the large-ensemble regimes give the pointwise
limits \(\mathbf 1\{\gamma_x(w)>0\}\) and \(\psi_x(p)=\mathbf 1_{H_p}\)
\(\nu\)-almost surely, so dominated convergence gives the two limits in the
identity.  Since \(\{\gamma_x(w)>0\}\subseteq H\cup G\), its part outside \(H_p\)
lies in \(G\cup(H\setminus H_p)\), which gives the last inequality for every
\(p\).
\end{proof}

\paragraph{Scope at four paths.}
The two statements of part (h) are
about \(k\to\infty\) and do not explain gains at \(k=4\).  At \(k=4\) the rate of
(R1) requires \(\gamma\ge\tfrac12\) and is below one
only when \(\gamma>\sqrt{2\ln|\mathcal A_x|/k}\), and the two-term bound of
Theorem~\ref{thm:vote-geometry}(b) is vacuous for margins below about \(0.36\)
with two candidate answers.  The limit form can also misrank laws outright.
The law \(r=0.1\,\mathbf e_{a^\star}+0.9\,\mathbf e_\bot\) has margin \(+0.1\) and
limiting accuracy \(1\), and \(r'=0.45\,\mathbf e_{a^\star}+0.55\,\mathbf e_b\) has
margin \(-0.1\) and limiting accuracy \(0\), yet
\(\mathrm{Acc}_4(r,r,r,r)=0.1252<\mathrm{Acc}_4(r',r',r',r')=0.4253\).  At four paths the
credit is the full multilinear polynomial of Theorem~\ref{thm:vote-geometry}(a).
It depends on whether the correct answer receives two of four votes, on
wrong-answer collisions and on tie splits, and not only on the sign of the margin.

\paragraph{Connection to the measured runs.}
For the tested families behind Table~\ref{tab:m206-vote-geometry}, the
estimated share of class-\(G\) prompts is at most \(1.7\%\) in all seven runs.
On GSM8K it is \(1.69\%\) for Dream-7B, \(1.19\%\) for LLaDA-1.5, \(0.38\%\) for
JustGRPO, and \(1.24\%\) for LLaDA-8B-Instruct.  On SVAMP it is \(1.00\%\) for
Dream-7B, \(0.37\%\) for LLaDA-1.5, and \(0.10\%\) for JustGRPO.  These shares
are plug-in estimates from finitely many paths per prompt.  The quantifier
swap of class \(G\) therefore accounts for little of the observed four-path
gains of compositions.  Those gains come from the finite-\(k\) vote formula of
Theorem~\ref{thm:vote-geometry}(a), where misrankings such as the one above
occur.  Table~\ref{tab:m206-vote-geometry} reports prospective ranking tests of
that form.
}

{\color{red}
\subsection{Kernel Estimation: Numerical Check of Proposition~\ref{prop:kernel-stability}}
\label{app:p5-kernel-check}

A \plainred{planned} check evaluates Proposition~\ref{prop:kernel-stability} on
the trained-model three-slot graphs of
Appendix~\ref{app:m193-trained-graph}: \(4{,}592\) graphs, \(2{,}296\) per
model for Dream-7B and LLaDA-1.5 (the \(2{,}280\) MMLU graphs plus \(16\)
canary graphs).  Each graph has three slots and four tokens, so \(H=3\) and
\(d=4\).  The answer is the final slot.  For each sample size
\(n\in\{16,64,256,1024,4096\}\) and each of five keyed draws, every kernel is
replaced by the empirical law of \(n\) draws from it, and \(\hat\epsilon\) is
the largest total-variation kernel error over all state--position pairs.  Over
all \(48\) deterministic reveal policies the check computes (i) the largest
total-variation distance between true and estimated answer laws, (ii) the
support-function error \(|h-\hat h|\) for the four answer-indicator
utilities, and (iii) the true-utility regret of the policy that is optimal
under the estimated kernels, against the bounds \(H\hat\epsilon\),
\(H\hat\epsilon\), and \(2H\hat\epsilon\).  None of the \(114{,}800\)
graph--size--draw instances violates any of the three bounds.
Table~\ref{tab:p5-kernel-check} reports medians.  The ratios to the bounds
are nearly constant in \(n\).  The bounds are thus loose by a stable factor of
five to six for (i) and nine for (ii).  The median regret is zero from
\(n=1024\).  The Hoeffding radius \(\epsilon_n\) of part (iv) at
\(\eta=0.05\) covers \(\hat\epsilon\) in \(99.8\)--\(100\%\) of draws.

\begin{table}[h]
  \centering
  \caption{Numerical check of Proposition~\ref{prop:kernel-stability} on
  trained-model three-slot graphs (\(H=3\), five draws per graph and sample
  size).  Ratio columns are medians of each quantity divided by its bound.
  Regret is in utility units.  The last column is the share of draws with
  \(\hat\epsilon\le\epsilon_n\) at \(\eta=0.05\).}
  \label{tab:p5-kernel-check}
  \scriptsize
  \setlength{\tabcolsep}{4pt}
  \begin{tabular}{lrrrrrrrr}
    \toprule
    model & \(n\) & median \(\hat\epsilon\) & (i)/bound & (ii)/bound & (iii)/bound
      & median regret & max regret & \(\hat\epsilon\le\epsilon_n\) (\(\epsilon_n\)) \\
    \midrule
    Dream-7B  &   16 & \(0.3510\) & \(0.179\) & \(0.109\) & \(0.021\) & \(0.0452\) & \(0.4591\) & \(1.000\) (\(0.561\)) \\
    Dream-7B  &   64 & \(0.1769\) & \(0.176\) & \(0.108\) & \(0.007\) & \(0.0072\) & \(0.2491\) & \(0.999\) (\(0.281\)) \\
    Dream-7B  &  256 & \(0.0886\) & \(0.174\) & \(0.108\) & \(0.001\) & \(0.0006\) & \(0.1039\) & \(0.999\) (\(0.140\)) \\
    Dream-7B  & 1024 & \(0.0443\) & \(0.174\) & \(0.110\) & \(0.000\) & \(0.0000\) & \(0.0660\) & \(0.998\) (\(0.070\)) \\
    Dream-7B  & 4096 & \(0.0222\) & \(0.174\) & \(0.110\) & \(0.000\) & \(0.0000\) & \(0.0242\) & \(0.999\) (\(0.035\)) \\
    LLaDA-1.5 &   16 & \(0.3384\) & \(0.195\) & \(0.116\) & \(0.027\) & \(0.0544\) & \(0.4559\) & \(1.000\) (\(0.561\)) \\
    LLaDA-1.5 &   64 & \(0.1708\) & \(0.190\) & \(0.112\) & \(0.014\) & \(0.0142\) & \(0.2790\) & \(0.999\) (\(0.281\)) \\
    LLaDA-1.5 &  256 & \(0.0854\) & \(0.189\) & \(0.114\) & \(0.003\) & \(0.0015\) & \(0.1247\) & \(0.999\) (\(0.140\)) \\
    LLaDA-1.5 & 1024 & \(0.0427\) & \(0.189\) & \(0.114\) & \(0.000\) & \(0.0000\) & \(0.0567\) & \(0.999\) (\(0.070\)) \\
    LLaDA-1.5 & 4096 & \(0.0214\) & \(0.189\) & \(0.115\) & \(0.000\) & \(0.0000\) & \(0.0264\) & \(0.999\) (\(0.035\)) \\
    \bottomrule
  \end{tabular}
\end{table}
}

\section{Experimental Protocols and Additional Results}
\label{app:experiments}

This appendix supplies the details needed to reproduce the finite-state
illustration and the three trained-model studies in the main paper.  The
finite-state benchmark validates optimization when the transition graph and
terminal utility are known.  One trained-model study below runs that planner on
a deliberately small graph whose kernels are measured from a trained model; the
remaining trained-model studies do not use it.  They test policy-dependent task
utility, estimate one policy-selected answer law, and compare returning a
partial answer with full decoding.

{\color{red}
\paragraph{Registration status of the main-text results.}
For each main-text result, Table~\ref{tab:status} states whether its analysis and
prompts were \plainred{planned} before any model call, and on which prompts.

\begin{table}[h]
  \centering
  \caption{Registration status of the main-text results.  \emph{Fresh} means \plainred{planned}
  before any model call, on problems not used before for that question.
  \emph{Reused} means \plainred{planned} before the run, on prompts used in earlier analyses.
  \emph{Descriptive} means the analysis was chosen after the data or labelled descriptive.}
  \label{tab:status}
  \scriptsize
  \setlength{\tabcolsep}{3pt}
  \begin{tabular}{p{0.40\linewidth}p{0.12\linewidth}p{0.40\linewidth}}
    \toprule
    result & status & prompts and note \\
    \midrule
    finite-state benchmark (control gains over confidence) & fresh & synthetic decoders disjoint from earlier ones \\
    Table~\ref{tab:exposure} (confidence vs random vs LTR) & reused & GSM8K test prompts decoded in earlier policy runs \\
    confidence vs random on MATH-500 & fresh & all \(500\) MATH-500 problems, first use \\
    three-slot reachable sets; planning vs confidence (Table~\ref{tab:m193-policies}) & descriptive & measured MMLU kernels; widths have no threshold \\
    portfolio vs four confidence, Dream-7B (\(+.0665\)) & fresh & GSM8K test, first composition run on Dream-7B \\
    portfolio vs four confidence, LLaDA-1.5 (\(+.0561\)) & reused & GSM8K test prompts decoded earlier by LLaDA-1.5 \\
    70 compositions; train-chosen composition (Table~\ref{tab:m206-train-choice}) & reused & GSM8K test prompts on which the portfolio had been run \\
    blocks of 32 and full-length paths (Tables~\ref{tab:m208-blocked}, \ref{tab:m213-full}) & reused & same test and train prompts \\
    vote-formula ranking, finite \(k\) (\(.936\)--\(.962\)) & fresh & SVAMP and a new checkpoint; limit form tested first \\
    mixes vs self-consistency at \(0.2\), at tuned \(T\)\textcolor{red}{, and both tuned} (Table~\ref{tab:m215-selfconsistency}) & fresh & \textcolor{red}{three} new sets of \(1{,}000\) GSM8K train problems \\
    \textcolor{red}{both-tuned replications: Dream-7B; LLaDA-1.5 at three self-consistency temperatures (App.~\ref{app:blocked})} & \textcolor{red}{fresh} & \textcolor{red}{a fourth new set; new to LLaDA-1.5} \\
    \textcolor{red}{both tuned on the test set; multi-temperature self-consistency; one lookahead path (App.~\ref{app:blocked})} & \textcolor{red}{reused} & \textcolor{red}{\(1{,}319\) GSM8K test problems; all choices made on train prompts} \\
    \textcolor{red}{the tuned mix against HEX at the same budget (App.~\ref{app:blocked})} & \textcolor{red}{reused} & \textcolor{red}{\(1{,}319\) GSM8K test problems; the mix's records from the test above; HEX settings fixed before the run} \\
    vote-margin decomposition (Table~\ref{tab:vote-margin}) & descriptive & records of the two fresh tests \\
    MMLU continuation agreement (Table~\ref{tab:continuation}) & reused & MMLU prompts of the earlier stopping analyses \\
    excess over the saved-state score & descriptive & same records \\
    prospective MMLU stopping test & fresh & \(4{,}250\) disjoint MMLU prompts per model \\
    ARC-Challenge control; GSM8K branch check & descriptive & existing trajectories; GSM8K train prompts \\
    \bottomrule
  \end{tabular}
\end{table}
}

\subsection{Finite-State Optimization Benchmark}

The benchmark contains five independently generated groups of \(128\) finite
decoders.  Each decoder has six binary output positions.  The probability of
the token at one position may depend on every token already revealed, so
different reveal orders can induce different completion and answer
distributions.  An action costs one evaluation and reveals one, two, or three
positions.  Tokens revealed by the same action are sampled independently from
their pre-action distributions.  Every policy must complete the output under a
hard budget in \(\{2,3,4,5,6\}\).

For decoder \(d\) in group \(g\), the generator draws
\(b_i\sim\mathcal N(0,0.8^2)\) and
\(w_{ij}\sim\mathcal N(0,1)\), with \(w_{ii}=0\), from NumPy
\texttt{SeedSequence([\(165100+100g\), \(d\)])}.  At partial assignment \(s\),
the probability of token one at masked position \(i\) is
\[
\operatorname{clip}_{[.02,.98]}
\sigma\!\left(b_i+\sum_{j\ {\rm revealed}}w_{ij}(2s_j-1)\right).
\]
The five groups use \(g=0,\ldots,4\) and each uses \(d=0,\ldots,127\).

Each of the \(64\) completed sequences has a known utility.  For each position,
we reveal the other five tokens and record the log probability assigned to the
completed token.  Utility is the mean over positions, rescaled within each
decoder so that its smallest and largest completion utilities are zero and one.
The confidence baseline reveals the most certain positions subject to leaving
enough future actions to finish.  One- and two-decision lookahead optimize the
next one or two actions before returning to confidence, conditional on the exact
confidence value table \(W_0\).  Full control uses
Theorem~\ref{thm:exact-reveal-control}.

\begin{table}[h]
  \centering
  \caption{Finite-state hard-budget benchmark.  Gains are paired differences
  from confidence in normalized area under the five-budget utility frontier.
  Brackets are hierarchical 95\% bootstrap intervals.  Planning transitions
  count state--action--outcome branches evaluated while solving the control
  problem, not model evaluations during generation.  Lookahead counts exclude
  construction and storage of \(W_0\).}
  \label{tab:finite-control-appendix}
  \small
  \setlength{\tabcolsep}{5pt}
  \begin{tabular}{lcc}
    \toprule
    policy & gain over confidence & planning transitions \\
    \midrule
    one-decision lookahead & \(0.058285\ [0.055089,0.061475]\) & \(2{,}169\) \\
    two-decision lookahead & \(0.072829\ [0.069477,0.076223]\) & \(10{,}426\) \\
    minimum-width Bellman  & \(0.074182\ [0.070811,0.077597]\) & \(2{,}110\) \\
    full Bellman control   & \(0.080498\ [0.077132,0.083900]\) & \(18{,}722\) \\
    \bottomrule
  \end{tabular}
\end{table}

Across budgets \(B=(2,3,4,5,6)\), mean normalized utilities are
\((.733,.765,.779,.805,.818)\) for confidence,
\((.792,.831,.846,.858,.864)\) for one-decision lookahead,
\((.792,.855,.867,.873,.876)\) for two-decision lookahead,
\((.792,.845,.862,.882,.889)\) for minimum-width Bellman, and
\((.792,.855,.877,.887,.890)\) for full control.

The minimum-width row is the \plainred{planned} primary \plainred{variant}.  It is an exact dynamic
program restricted to the same minimum-width action class that the confidence
and random baselines use, the class in which the width sequence is pinned by the
feasibility rule, so its gain isolates reveal order, and it equals full control
at the smallest budget where the two classes coincide.  It reaches \(92\%\) of
full control's gain with \(8.9\times\) fewer planning transitions, and its point
estimate exceeds two-decision lookahead at one fifth of the transitions; unlike
the countdown ladder, however, it has a ceiling, because restricting the action
class caps the attainable value, so it cannot converge to the exact value.

Exhaustive enumeration on \(16\) independent length-three decoders agrees
with the dynamic program to numerical precision.  Compatible-joint controls
have a maximum action-value spread of \(4.44\times10^{-16}\), confirming that
the implementation does not create policy value when every reveal order
samples one common joint distribution.  In the benchmark itself, the state
graph, transition kernels, and terminal utilities are all available.  The
trained-model experiments below do not satisfy those conditions at full output
length; the next subsection builds a deliberately small graph on which a trained
model does supply them, and the remaining trained-model studies do not execute
this planner.

\subsection{Exact Reveal Control on Trained-Model Graphs}
\label{app:m193-trained-graph}

This study is the trained-model counterpart of the benchmark above.
It instantiates Theorem~\ref{thm:exact-reveal-control} on graphs whose
transition kernels are measured from a trained diffusion language model rather
than drawn from a generator.

For each MMLU prompt \citep{hendrycks2021mmlu} we build a three-slot
four-option constrained decoder.  The three slots are semantic roles, indexed
\(0\) direct, \(1\) check, and \(2\) final, and each slot is either masked or
holds one of the four option indices, so the graph has \(5^{3}=125\) states,
\(64\) terminal and \(61\) nonterminal.  Every nonterminal state costs exactly
one model forward.  Its aligned logits are softmaxed over only the four fixed
option token identifiers, and the resulting four-vector is that state's exact
successor kernel.  The all-masked root forward freezes one score vector
\(v_r\in[0,1]^{4}\) per role, and the terminal utility is the equal-weight mean
\[
U(z)=\bigl(v_{\mathrm{direct}}[z_{\mathrm{direct}}]
+v_{\mathrm{check}}[z_{\mathrm{check}}]
+v_{\mathrm{final}}[z_{\mathrm{final}}]\bigr)/3 .
\]
The kernels are therefore measured from the trained model's own conditionals
rather than assumed, and the exact backward induction of
Theorem~\ref{thm:exact-reveal-control} then runs on the finished graph with no
further model evaluations.  We use \(40\) prompts from each of the \(57\) MMLU
test subjects, giving \(2{,}280\) graphs per model, split evenly into \(1{,}140\)
training graphs, which select the best fixed reveal order, and \(1{,}140\)
validation graphs, which supply every value reported here.  A reveal order is
written as its slot indices in the order they are revealed, so \(012\) is
left-to-right.  No label file was opened at any point: the utility above is
label-free multi-role self-consistency, not accuracy.

The construction is non-degenerate on both models: root actions vary across
validation prompts, root-action entropy is positive, and no state has a top-two
action-value tie within \(10^{-9}\).  The policy values below are reproduced by
an independent terminal-law calculation and exhaustive enumeration of all
\(48\) deterministic history-dependent reveal policies.

\begin{table}[h]
  \centering
  \caption{Exact validation-mean utility of every reveal policy on the same
  graphs\textcolor{red}{.  Exact control reads the whole graph, which costs \(61\) non-terminal model
  forwards per graph against \(3\) for one confidence decode.  Once the graph is built, it needs no
  further forwards}.  Fixed orders are slot
  indices in the order revealed, with \(0\) direct, \(1\) check, \(2\) final, so
  \(012\) is left-to-right.  The best fixed order is selected on the training
  half and differs between the two models.}
  \label{tab:m193-policies}
  \scriptsize
  \setlength{\tabcolsep}{4pt}
  \begin{tabular}{llrr}
    \toprule
    policy & reveal rule & Dream-7B & LLaDA-1.5 \\
    \midrule
    exact teacher & state-dependent & \(0.375330\) & \(0.415924\) \\
    best fixed order & \(201\) / \(120\) & \(0.364911\) & \(0.391315\) \\
    confidence & state-dependent & \(0.364520\) & \(0.383019\) \\
    random & uniform & \(0.344259\) & \(0.373601\) \\
    \midrule
    fixed & \(012\) (direct, check, final) & \(0.310372\) & \(0.342581\) \\
    fixed & \(021\) (direct, final, check) & \(0.327186\) & \(0.358755\) \\
    fixed & \(102\) (check, direct, final) & \(0.345190\) & \(0.377409\) \\
    fixed & \(120\) (check, final, direct) & \(0.356905\) & \(0.391315\) \\
    fixed & \(201\) (final, direct, check) & \(0.364911\) & \(0.381195\) \\
    fixed & \(210\) (final, check, direct) & \(0.360992\) & \(0.390353\) \\
    \bottomrule
  \end{tabular}
\end{table}

Table~\ref{tab:m193-policies} reads the same way in both models on two points
and differently on two others.  Left-to-right is the worst of the six fixed
orders in both, and reveal order alone moves the utility by \(0.054538\) on
Dream-7B and \(0.048734\) on LLaDA-1.5, which is \(5.23\) and \(1.98\) times
what exact state-dependent control adds on top of the best fixed order.  That
ordering is, however, largely a property of this utility rather than of decoding
quality: grouping the six orders by which slot they reveal first reproduces the
ranking on both models, as the decomposition below predicts.  What does not
carry across is which fixed order is best, \(201\) on Dream-7B against \(120\)
on LLaDA-1.5, and how close confidence comes to it: confidence is essentially at
the best fixed order on Dream-7B, at \(-0.000391\), and clearly below it on
LLaDA-1.5, at \(-0.008296\).  Two identities implied by the construction hold
on the reported values themselves: the exact teacher dominates every baseline,
and the exact random policy equals the mean of the six fixed orders to floating
point.  An independent implementation through a separate evaluation path, an
explicit terminal-law expectation in place of the backward recursion, reproduces
both on rebuilt validation graphs and matches exhaustive enumeration over all
\(48\) deterministic history-dependent reveal policies.  The two identities hold
to \(1.7\times 10^{-16}\) and \(4.4\times 10^{-16}\) on Dream-7B and to
\(3.3\times 10^{-16}\) and \(7.8\times 10^{-16}\) on LLaDA-1.5, over the
\(1{,}140\) validation graphs.  Teacher dominance is an inequality rather than an
identity, and its margin is nonnegative on every graph, with a minimum of exactly
zero and a maximum of \(0.037123\) on Dream-7B and \(0.241073\) on LLaDA-1.5.

{\color{red}
\paragraph{Where confidence departs from the optimal reveal.}
A post hoc descriptive pass over the same validation graphs compares
confidence with exact control.  Exact control exceeds confidence on
\(96.14\%\) of Dream-7B graphs and \(92.54\%\) of LLaDA-1.5 graphs.  The mean gap
is \(.010810\), interval \([.010125,.011503]\), and \(.032905\), interval
\([.030218,.035669]\), over \(20{,}000\) prompt bootstrap \plainred{draws.}  Weighted by
the probability that confidence reaches each state, \(25.01\%\) and \(33.64\%\)
of its decisions have a strictly lower action value than the best reveal.  Its
first reveal is already suboptimal on \(33.95\%\) and \(51.84\%\) of graphs, and
those graphs carry \(65.40\%\) and \(83.58\%\) of the total gap.  Confidence sees
only the current marginals, while the optimal reveal depends on the successor
kernels.  Confidence is one of many marginal rules.  We therefore also fit the best
rules that see, for each slot, only its mask status, current marginal and role
score, and never revealed tokens or successor kernels.  Chosen on the \(1{,}140\) training
graphs, the best of \(96\) hand rules gains little over confidence (validation
\(.366037\) and \(.384749\)).  The best fixed order reaches \(.364911\) and
\(.391315\).  A gradient-boosted rule fitted to the exact teacher's actions on training
decision states reaches \(.372936\) and \(.410080\).  The teacher exceeds it by
\(.002394\), interval \([.002049,.002764]\), and \(.005844\), interval
\([.005059,.006671]\), on \(49.04\%\) and \(61.14\%\) of graphs.  So about
\(78\%\) and \(82\%\) of confidence's gap is recoverable from current marginals and
the utility on these graphs by this fitted rule.  Its remainder is an upper bound on
what current marginals and the utility cannot recover, not a measured lower bound.  It
is consistent with Corollary~\ref{cor:marginal-only-control} but does not establish the
separation on trained kernels.}

\paragraph{The reachable answer-law set, measured.}
These same graphs also make Theorem~\ref{thm:reachable-answer-law}'s own objects
exactly computable, which is the one setting in this paper where that is true, so
we report them.  Read the option index in the \(\mathrm{final}\) slot as the
answer, giving the answer alphabet \(\mathcal A=\{0,1,2,3\}\).  Because the
decoder observes its full reveal history on an acyclic graph, every randomized
admissible policy induces the terminal law of some mixture of deterministic
ones, so \(\mathcal R(s)\) is the convex hull of the \(48\) deterministic
policies' answer laws.  Total variation is convex in each argument, so
\(D_{\mathrm{TV}}(s)\) is attained at a pair of those \(48\) vertices and needs
no search over the hull; \(\delta_a(s)=1-\min_i r_i(a)\) likewise.  We compute
every quantity twice by disjoint routes: once by enumerating the vertices, and
once from the support-function representation of
Section~\ref{sec:evidence-main}, evaluating \(h_s(\mathbf 1_C)\) for all
\(16\) subsets \(C\subseteq\mathcal A\) by the backward induction of
Theorem~\ref{thm:exact-reveal-control} on the terminal score
\(\mathbf 1_C(A(z))\) and reading
\(D_{\mathrm{TV}}(s)=\max_C\{h_s(\mathbf 1_C)+h_s(\mathbf 1_{\mathcal A\setminus C})\}-1\).
The two routes never call each other's machinery and agree to
\(4.4\times 10^{-16}\) on Dream-7B and \(5.6\times 10^{-16}\) on LLaDA-1.5 at all
\(61\) nonterminal states of all \(2{,}280\) graphs per model.  This costs no
model evaluations beyond building the graphs.

\begin{table}[h]
  \centering
  \caption{Measured reachable answer-law geometry at the all-masked root, over
  the \(1{,}140\) validation graphs per model, reading the \(\mathrm{final}\)
  slot as the answer.  Distributions are across graphs, and every share is a mean
  or minimum of per-graph ratios, never a ratio of the reported means.  The last
  row instead takes the answer map to be the identity on completed assignments, so
  it is the completed-output diameter at the same root state, not a quantity at a
  terminal state.  Nothing here is a gated clause: a set width is descriptive, so
  no threshold is declared and none is met or missed.}
  \label{tab:m194-width}
  \scriptsize
  \setlength{\tabcolsep}{4pt}
  \begin{tabular}{lrr}
    \toprule
    quantity at the root & Dream-7B & LLaDA-1.5 \\
    \midrule
    \(D_{\mathrm{TV}}\), mean & \(0.449040\) & \(0.456301\) \\
    \(D_{\mathrm{TV}}\), median & \(0.442466\) & \(0.425046\) \\
    \(D_{\mathrm{TV}}\), minimum over graphs & \(0.186611\) & \(0.132889\) \\
    \(D_{\mathrm{TV}}\), maximum over graphs & \(0.753356\) & \(0.951594\) \\
    graphs with \(D_{\mathrm{TV}}=0\) & \(0\) & \(0\) \\
    \midrule
    \(\delta_a\) at the teacher's own answer, mean & \(0.802091\) & \(0.806377\) \\
    \(\min_a\delta_a\), mean & \(0.786598\) & \(0.785622\) \\
    \(\max_a\max_{r}r(a)\), mean & \(0.623474\) & \(0.605025\) \\
    \midrule
    \(D_{\mathrm{TV}}^{\Pi_0}\) over the eight tested policies, mean & \(0.431765\) & \(0.443756\) \\
    its share of \(D_{\mathrm{TV}}\), mean of per-graph ratios & \(0.959967\) & \(0.968343\) \\
    its share of \(D_{\mathrm{TV}}\), smallest per-graph ratio & \(0.631437\) & \(0.572206\) \\
    \midrule
    \(D_{\mathrm{TV}}\) within one first-revealed slot, mean & \(0.282975\) & \(0.308618\) \\
    its share of \(D_{\mathrm{TV}}\), mean of per-graph ratios & \(0.646433\) & \(0.714555\) \\
    \midrule
    mean \(D_{\mathrm{TV}}\) over the \(12\) depth-\(1\) states & \(0.175233\) & \(0.174177\) \\
    maximum \(D_{\mathrm{TV}}\) over the \(48\) depth-\(2\) states & \(0\) & \(0\) \\
    root \(D_{\mathrm{TV}}\) with \(A(z)=z\), all \(64\) assignments & \(0.591226\) & \(0.682049\) \\
    \bottomrule
  \end{tabular}
\end{table}

Figure~\ref{fig:m194-reachable} draws this measurement, and \plainred{its reading rules are given here.}  In the left panel each box
spans \([\min_r r(a),\max_r r(a)]\) over all \(48\) deterministic reveal
policies, so its height is that answer's attainable range and its distance
below \(1\) is \(\delta_a(\mathrm{root})\); the grey ticks are the \(48\)
policies themselves, one tick each.  The exact teacher, confidence, and
left-to-right are drawn as the single laws they are, with a small cosmetic
horizontal offset so coinciding policies stay visible.  Teacher and confidence
nearly coincide, which is the structural property this study discloses below.
The prompt is not chosen by eye: it is the validation graph whose diameter is
closest to the validation median, ties to the smallest stable identifier.  The
right panel plots the empirical distribution of \(D_{\mathrm{TV}}(\mathrm{root})\)
over all \(1{,}140\) validation graphs of each model, one step per graph, with
each model's mean marked; the two means nearly coincide while the shapes differ.

Table~\ref{tab:m194-width} and Figure~\ref{fig:m194-reachable} say that on these
graphs reveal policy is not a tie-breaker.  The reachable answer-law set is wide on both models, with mean
diameter \(0.449040\) on Dream-7B and \(0.456301\) on LLaDA-1.5, and not one of
the \textcolor{red}{\(2{,}280\) training and validation graphs} is degenerate, so
Theorem~\ref{thm:reachable-answer-law}'s one-point case never occurs here.  The
disagreement quantity \(\delta_a(\mathrm{root})\) of
Equation~\eqref{eq:reachable-disagreement} is correspondingly large and uniform.
At the exact teacher's own answer it is \(0.802091\) and \(0.806377\), and even
at the answer that is hardest to move, \(\arg\min_a\delta_a\), it is
\(0.786598\) and \(0.785622\): some admissible policy drives that answer below
probability \(0.22\) on average, so no answer is guaranteed on these graphs.  Three further readings matter more than the headline.  First, the
finite family bound of Section~\ref{sec:evidence-main} is nearly tight in
practice: the eight policies this paper actually evaluates realize
\(0.959967\) and \(0.968343\) of the full diameter on average, so a tested-family
measurement loses little here, although its minimum over graphs falls to
\(0.631437\) and \(0.572206\), so the inequality is not tight uniformly.
Second, the width is not the first-slot artifact that deflates this study's
utility ranking.  Partitioning the \(48\) policies by which slot they reveal
first and recomputing the diameter inside each group leaves \(0.282975\) and
\(0.308618\), which is \(0.646433\) and \(0.714555\) of the total, so most of the
width comes from history-dependent choices made after the first reveal rather
than from the \(\lVert v_r\rVert^{2}/3\) decomposition discussed below.  Third,
the geometry closes as the graph fills: the mean diameter falls from \(0.449040\)
at the root to \(0.175233\) one reveal later, and is exactly \(0\) two reveals
later, where a single policy remains.  The two models differ by \(2.4\) times in
adaptive utility headroom but by under two percent in mean answer-law diameter,
so the width is the more stable of the two measurements across checkpoints.

The exact root-level geometry and the full-length continuation measurement
cover complementary control regimes.  The former measures the complete reachable
set from an all-masked root on a three-slot graph; the latter measures randomized
continuations from deep states selected for a dominant option in \textcolor{red}{an eight-position answer
region}.  We therefore report exact diameter for the measured three-slot roots and
selected-state concentration for the full-length continuation protocol.

\paragraph{Scope.}
The three-slot, four-option construction makes exhaustive policy enumeration
possible and uses label-free multi-role self-consistency as its utility.  It is
an exact finite-graph measurement rather than a deployed full-length planner.
The full-length experiments separately evaluate task accuracy, policy portfolios,
continuation concentration, and stopping efficiency.

\subsection{Protocol Coverage}

The matched-budget study covers LLaDA-8B, LLaDA-1.5, MMaDA-8B, and LLaDA-MoE.
The portfolio study uses independently specified Dream-7B and LLaDA-1.5 runs,
and the continuation and stopping protocols use the checkpoints satisfying
their stated task-specific inclusion criteria.  Each comparison is interpreted
within its own prompt set, model revision, answer extractor, and compute budget.

\subsection{\textcolor{red}{Reveal Policies at a Matched Sequence-Evaluation Budget}}

We evaluate LLaDA-8B-Instruct \citep{nie2025llada}, LLaDA-1.5
\citep{zhu2025llada15}, MMaDA-8B \citep{yang2025mmada}, and
LLaDA-MoE-7B-A1B \citep{zhu2025lladamoe} on GSM8K
\citep{cobbe2021gsm8k}.  The numbers of prompts are \(1000\), \(500\), \(500\),
and \(500\).  Every response contains \(256\) generated positions.  The block
lengths used for the common four-model comparison are
\(\{1,32,128\}\).  A separate \(100\)-prompt LLaDA-8B sweep uses
\(\{1,2,4,8,16,32,64,128,256\}\).  At every model evaluation, exactly one
position is revealed, so all policies and all block lengths use exactly \(256\)
evaluations.

The confidence policy reveals the position whose most probable token has the
largest probability.  The random policy samples uniformly from the same
currently masked positions.  Both write the most probable token at the chosen
position.  At block length one, there is only one eligible position and the
policies coincide exactly.  Each policy is evaluated on the same prompts.
Outputs from which no answer can be extracted count as incorrect.

For LLaDA-8B, ten independent random-order draws are evaluated on the same
\(1000\) prompts.  For LLaDA-1.5, MMaDA-8B, and LLaDA-MoE, the ten-draw robustness
panel evaluates ten fresh random-order draws on the same \(500\) prompts under
one pinned runtime.  The confidence-minus-random effect at block length \(32\)
is positive for every model: \(+0.0604\) on LLaDA-8B, \(+0.0830\) on
LLaDA-1.5, \(+0.1572\) on MMaDA-8B, and \(+0.0740\) on LLaDA-MoE.  Their 95\%
intervals are \([+0.0399,+0.0811]\), \([+0.0538,+0.1122]\),
\([+0.1216,+0.1932]\), and \([+0.0464,+0.1018]\), respectively.  Each interval
uses a crossed bootstrap that resamples prompts and random-order draws.  For the
three newly replicated models, the one-sided tests remain significant after \plainred{multiple-comparison adjustment}
across models (adjusted \(p=3.0\times10^{-5}\)).  The \(B=1\) and \(B=128\)
endpoints use one descriptive draw in that panel; at \(B=1\), reveal order is fixed, so
the confidence and random policies coincide exactly.

For completeness, the separate \(100\)-prompt LLaDA-8B sweep gives the full
block-length curve below.  It is not used for the four-model confidence-minus-
random intervals in Table~\ref{tab:exposure}.  All accuracies use the same
all-prompt denominator as the main table.

\begin{table}[h]
  \centering
  \caption{Complete \(100\)-prompt LLaDA-8B block-length sweep at \(256\)
  evaluations per response.}
  \label{tab:block-length-sweep}
  \scriptsize
  \setlength{\tabcolsep}{3.2pt}
  \begin{tabular}{lrrrrrrrrr}
    \toprule
    \(B\) & 1 & 2 & 4 & 8 & 16 & 32 & 64 & 128 & 256 \\
    \midrule
    confidence & .78 & .79 & .81 & .79 & .79 & .77 & .78 & .80 & .61 \\
    random & .78 & .83 & .82 & .78 & .72 & .74 & .66 & .65 & .52 \\
    \bottomrule
  \end{tabular}
\end{table}

{\color{red}
\paragraph{MATH-500 as a second task.}
\label{app:math500}
A \plainred{planned} replication runs the same decoder with Dream-7B and LLaDA-1.5 on all \(500\)
MATH-500 problems \citep{hendrycks2021math,lightman2024verify}.  It reveals one position per call
over \(256\) calls, uses greedy tokens, and asks for the final answer in \verb|\boxed{}|.  Per problem it decodes one
confidence path at block \(32\), one left-to-right path, and ten random-order paths at block \(32\).
The last boxed answer is graded after the standard MATH string normalization, with zero credit when
no answer is boxed.  The grader marks all \(500\) reference solutions correct.  Confidence scores
\(.4120\) and \(.3520\), random order \(.2254\) and \(.3028\) (mean of ten draws), and left to right
\(.4000\) and \(.3560\).  Confidence minus random is \(+.1866\), interval \([+.1508,+.2236]\), on
Dream-7B and \(+.0492\), interval \([+.0198,+.0792]\), on LLaDA-1.5.  The intervals resample
problems and draws.
Confidence and left to right do not differ (\(+.0120\) and \(-.0040\), both intervals containing
zero).  The policy effect of Table~\ref{tab:exposure} thus carries over to a harder task with a
different answer format.}

\subsection{\textcolor{red}{Reveal-Policy Portfolios at a Matched Sequence-Evaluation Budget}}
\label{app:portfolio}

The comparison above varies one reveal policy at a time.  A separate
\plainred{planned} experiment instead runs several reveal policies concurrently and
aggregates their answers.  We evaluate Dream-7B \citep{ye2025dream} on all \(1319\) GSM8K test
prompts.  Every response contains
\(256\) generated positions, and tokens are sampled at temperature \(0.2\) with
nucleus threshold \(0.95\).  Each \plainred{variant} consumes exactly \(256\) sequence model
evaluations per prompt and \plainred{seed run,} so the \plainred{variants} are matched on \textcolor{red}{the sequence-evaluation budget}.
Three frozen \plainred{seed runs} of sampling seeds are run, and every reported
accuracy averages over them.

One \plainred{variant} reveals a single position after each of \(256\) evaluations under
confidence ordering.  The other three \plainred{variants} run four trajectories of \(64\)
actions in one batch and reveal four positions per action.  Their policies are
confidence at every path, an independent keyed random order at every path, and
a portfolio of confidence, largest-minus-second-largest margin, smallest
predictive entropy, and left-to-right.  Portfolio policies rotate across
sampling streams by prompt index, so no policy is permanently paired with one
stream.  Margin, entropy, and left-to-right scores are read from the same
forward pass that supplies confidence, so they add no model evaluations.
Answers within a four-trajectory \plainred{variant} vote by numeric equality, each unparseable
output receives its own sentinel so that unrelated failures cannot agree, and
accuracy averages analytically over tied winners.  Outputs from which no answer
can be extracted count as incorrect.
Aggregating several sampled answers by majority vote is the established
self-consistency scheme for language models
\citep{wang2023selfconsistency}.  These \plainred{variants} differ from it in what generates
the diversity: the trajectories share one model, one prompt, and one evaluation
budget, and differ only in the reveal policy that orders their positions.

Section~\ref{sec:portfolio-main} reports the \plainred{variants} and the two \plainred{planned}
headline contrasts.  The gains remain positive across parseability checks:
restricting the portfolio-minus-deep-confidence comparison to the \(1167\)
prompts where the deep path parses in every group gives \(+.1085\), an extreme
assignment crediting every deep-path parse failure as correct retains \(+.0294\),
and the portfolio-minus-four-confidence sensitivity is \(+.0685\).  The two
headline contrasts were fixed in advance, with
a \plainred{multiple-comparison adjustment} over the pair and paired \plainred{\(20{,}000\)-draw} prompt
bootstrap intervals whose resampling unit is the prompt.  The \plainred{seed of each run}
groups are
\((18001,18002,18003,18004)\), \((18011,18012,18013,18014)\), and
\((18021,18022,18023,18024)\), and the single-trajectory \plainred{variant} uses the first seed
of each group.  Per prompt the target compute is exactly
\(3\times4\times256=3{,}072\) sequence model evaluations and \(1{,}344\) physical
model invocations, so across all \(1319\) prompts it is \(4{,}051{,}968\) and
\(1{,}772{,}736\).  Within each prompt and \plainred{seed run,} \plainred{variant} execution order is a
deterministic keyed permutation.

The LLaDA-1.5 replication uses LLaDA-1.5 revision and the same GSM8K revision,
prompt suffix, parser, generation length, temperature, nucleus threshold, and
matched \(256\)-sequence-evaluation contrast.  LLaDA uses unshifted logits at
each masked position.  The three seed \plainred{runs} are
\((18101,18102,18103,18104)\), \((18111,18112,18113,18114)\), and
\((18121,18122,18123,18124)\).  The all-prompt confirmatory \plainred{variants} are the
four-policy portfolio and four confidence paths.  Their exact target cost is
\(4{,}790{,}784\) sequence model evaluations and \(1{,}428{,}096\) physical
invocations after including the subset ablation below.
A separately implemented numerical audit reproduced every statistic and gate
to \(10^{-12}\).

{\color{red}
\paragraph{LLaDA-1.5 component ablation.}
The \plainred{written plan} adds eight four-path \plainred{variants} at the same
\(256\)-sequence-evaluation budget, run on an outcome-blind \(400\)-prompt subset
fixed by a keyed hash before generation.  Four homogeneous \plainred{variants} use margin,
entropy, random, or left-to-right (LTR) order at all four paths.  Four
leave-one-out \plainred{variants} drop one portfolio policy and vote over the three
surviving paths.  The single deep confidence path is also run on the subset.
Table~\ref{tab:m181-ablation} reports the \plainred{variants} and the eight \plainred{planned}
exploratory contrasts, each the portfolio minus the named \plainred{variant}.  Intervals are
paired prompt-bootstrap intervals with \plainred{multiple-comparison} adjustment over the eight.  Every
leave-one-out \plainred{variant} falls below the full portfolio.  These \plainred{variants} also vote with
three paths instead of four, so each drop combines the removed policy with a
smaller vote.  Four LTR paths score above the portfolio on this subset.  LTR
fails to parse on \(25.3\%\) of its paths, and each failed path receives its
own vote sentinel.  Among parseable paths LTR is right \(60.1\%\) of the time
(single-path accuracy \(.4492\) with parse-failure rate \(.2527\)).
These subset contrasts are exploratory and underpowered.  The confirmatory
LLaDA-1.5 claim is the all-prompt portfolio-minus-confidence contrast.

\begin{table}[h]
  \centering
  \caption{LLaDA-1.5 component ablation \plainred{(planned,} exploratory, \plainred{adjusted} over
  eight contrasts).  GSM8K, \(400\)-prompt subset, three \plainred{seed runs,} \(256\)
  sequence model evaluations per prompt and \plainred{seed run} in every \plainred{variant}.
  \textcolor{red}{Each leave-one-out \plainred{variant} also decodes a fourth filler path,
  which spends the same budget but does not vote.}  Contrasts
  are portfolio minus \plainred{variant} with paired prompt-bootstrap 95\% intervals.  The
  four-confidence comparison is the all-prompt confirmatory contrast, and the
  deep-path difference is descriptive.  Neither is among the eight.}
  \label{tab:m181-ablation}
  \scriptsize
  \setlength{\tabcolsep}{4pt}
  \begin{tabular}{lcrcc}
    \toprule
    \plainred{variant} & voters & accuracy & portfolio \(-\) \plainred{variant} [95\% CI] & \plainred{adjusted} \(p\) \\
    \midrule
    portfolio (conf., margin, entropy, LTR) & 4 & \(.5617\) & -- & -- \\
    four confidence & 4 & \(.5027\) & -- & -- \\
    four margin & 4 & \(.4921\) & \(+.0696\) [\(+.0379,+.1010\)] & \(.0008\) \\
    four entropy & 4 & \(.4752\) & \(+.0865\) [\(+.0548,+.1185\)] & \(.0008\) \\
    four random & 4 & \(.5746\) & \(-.0129\) [\(-.0515,+.0262\)] & \(.5146\) \\
    four LTR & 4 & \(.6181\) & \(-.0565\) [\(-.0973,-.0152\)] & \(.0244\) \\
    leave out confidence & 3 & \(.5275\) & \(+.0342\) [\(+.0142,+.0543\)] & \(.0040\) \\
    leave out margin & 3 & \(.5356\) & \(+.0261\) [\(+.0072,+.0451\)] & \(.0244\) \\
    leave out entropy & 3 & \(.5386\) & \(+.0231\) [\(+.0064,+.0402\)] & \(.0244\) \\
    leave out LTR & 3 & \(.5150\) & \(+.0467\) [\(+.0327,+.0617\)] & \(.0008\) \\
    one deep confidence path & 1 & \(.5858\) & \(-.0242\) (descriptive) & -- \\
    \bottomrule
  \end{tabular}
\end{table}
}

{\color{red}
\paragraph{Exact four-path compositions.}
All \(4{,}800\) portfolio paths on the subset are token-identical to the
same-stream paths of the homogeneous \plainred{variants}.  The portfolio rebuilt from
homogeneous paths reproduces its observed \(.5617\).  The voted accuracy of
any four-path composition of the five policies is therefore computed exactly
from recorded paths, averaging over assignments of policies to streams.
Table~\ref{tab:m181-compositions} reports the results.  The cross-fitted
choice splits prompts into two folds by stable-identifier hash, selects the
best composition on one fold, and scores it on the other.  We also estimate
per-policy answer laws on two \plainred{seed runs} and score exact accuracy on
the third, rotating over groups.  The sign of the plurality margin of
Theorem~\ref{thm:vote-geometry} then ranks the \(70\) compositions at Spearman
\(0.918\).  The mean margin gives \(0.966\), and mean single-path accuracy gives
\(-0.312\).

\begin{table}[h]
  \centering
  \caption{Exact four-path compositions on the LLaDA-1.5 subset (GSM8K, \(400\)
  prompts, three \plainred{seed runs,} \(256\) sequence evaluations per prompt and
  \plainred{seed run).}  Compositions are exact because same-stream paths are
  token-identical across \plainred{variants}.  This analysis is post hoc on the subset.  The
  Dream-7B and RL-tuned runs \plainred{fix} the selection \plainred{rule in advance.}  Leave-one-out
  rows drop one policy and give its stream to a survivor, keeping four voters.}
  \label{tab:m181-compositions}
  \scriptsize
  \setlength{\tabcolsep}{4pt}
  \begin{tabular}{lrr@{\hspace{14pt}}lrr}
    \toprule
    composition & accuracy & rank & composition & accuracy & rank \\
    \midrule
    conf.+LTR+LTR+LTR       & \(.6320\) & 1 & LTR+LTR+rand.+rand.      & \(.6209\) & 7 \\
    LTR+LTR+LTR+margin      & \(.6290\) & 2 & four LTR                 & \(.6181\) & 8 \\
    conf.+LTR+LTR+rand.     & \(.6284\) & 3 & entropy+LTR+LTR+rand.    & \(.6143\) & 9 \\
    LTR+LTR+margin+rand.    & \(.6263\) & 4 & entropy+LTR+LTR+margin   & \(.6092\) & 10 \\
    LTR+LTR+LTR+rand.       & \(.6257\) & 5 & conf.+LTR+rand.+rand.    & \(.6082\) & 11 \\
    entropy+LTR+LTR+LTR     & \(.6214\) & 6 & conf.+LTR+LTR+margin     & \(.6056\) & 12 \\
    \midrule
    four random             & \(.5746\) & 21 & four confidence         & \(.5027\) & 60 \\
    portfolio               & \(.5617\) & 28 & four margin             & \(.4921\) & 69 \\
                            &           &    & four entropy            & \(.4752\) & 70 \\
    \midrule
    \multicolumn{6}{l}{leave-one-out, best\,/\,worst assignment:} \\
    \multicolumn{6}{l}{\quad drop conf.\ \(.6092/.5231\);\quad drop margin
      \(.6022/.5336\);\quad drop entropy \(.6056/.5224\);\quad drop LTR
      \(.5207/.5145\)} \\
    \midrule
    \multicolumn{6}{l}{cross-fitted choice, held-out accuracy vs.\ portfolio on
      the same prompts:} \\
    \multicolumn{6}{l}{\quad fold 1: LTR+LTR+margin+rand.\ \(.6381\) vs.\
      \(.5762\) (\(n=188\));\quad fold 2: conf.+LTR+LTR+LTR \(.6051\) vs.\
      \(.5488\) (\(n=212\))} \\
    \multicolumn{6}{l}{\quad pooled over both folds: \(.6206\) vs.\ \(.5617\)
      (\(n=400\))} \\
    \bottomrule
  \end{tabular}
\end{table}
}

{\color{red}
\paragraph{All prompts and three checkpoints.}
A further \plainred{planned} run extends the composition analysis to all \(1{,}319\)
GSM8K test prompts and to three checkpoints.  Generators, prompt suffix, parser,
vote rule, sampling settings, and seed \plainred{runs} stay frozen as above.
On LLaDA-1.5 the margin, entropy, LTR, and random \plainred{variants} are run on the \(919\)
prompts outside the ablation subset.  They are joined with the subset \plainred{variants} and the
all-prompt confidence \plainred{variant}.  All \(8{,}280\) new margin, entropy, and LTR paths
that share a stream with an earlier portfolio path (\(2{,}760\) per policy)
are token-identical to it.  On Dream-7B the new paths are not token-identical
to the earlier ones, because logits differ numerically between the two
software environments.  All five homogeneous Dream \plainred{variants} are therefore rerun,
and every Dream composition uses the new run only.  As an environment check,
the new run gives \(.5857\) for four confidence paths and \(.4393\) for four
random paths, against the earlier \(.5811\) and \(.4335\), and the portfolio
rebuilt from it gives \(.6445\) against the measured \(.6476\).  The third
checkpoint is the JustGRPO checkpoint \citep{ni2026flexibility}, which is
LLaDA-8B-Instruct trained on GSM8K by GRPO with left-to-right generation.  It
runs under the LLaDA-1.5 generator with all five homogeneous \plainred{variants}.  Its
repository ships no tokenizer, so the LLaDA-8B-Instruct tokenizer is used.
The fixed portfolio is rebuilt exactly from same-stream paths with the frozen
rotation.  Table~\ref{tab:m205-compositions} reports the \plainred{variants}.

\begin{table}[h]
  \centering
  \caption{Homogeneous four-path ensembles, the fixed portfolio, and the best
  of the \(70\) four-path compositions on all \(1{,}319\) GSM8K test prompts
  (three \plainred{seed runs,} \(256\) sequence evaluations per prompt and
  \plainred{seed run} in every \plainred{variant}).  Entries are voted accuracy, rank among the \(70\)
  compositions, and per-path parse-failure rate.  \textcolor{red}{Single is the
mean single-path accuracy of the four paths.  LTR paths often fail to parse
but spread their errors, so their voted accuracy is well above their
single-path accuracy.}  The fixed portfolio uses the
  frozen rotation of policies across streams.  The rank refers to the same
  composition averaged over all stream assignments (\(.6471\), \(.5800\), and
  \(.6775\)).}
  \label{tab:m205-compositions}
  \scriptsize
  \setlength{\tabcolsep}{4pt}
  \begin{tabular}{lrrrrrrrrrrrr}
    \toprule
    & \multicolumn{4}{c}{Dream-7B} & \multicolumn{4}{c}{LLaDA-1.5}
    & \multicolumn{4}{c}{JustGRPO} \\
    \cmidrule(lr){2-5}\cmidrule(lr){6-9}\cmidrule(lr){10-13}
    \plainred{variant} & acc. & \textcolor{red}{single} & rank & fail & acc. & \textcolor{red}{single} & rank & fail & acc. & \textcolor{red}{single} & rank & fail \\
    \midrule
    four confidence & \(.5857\) & \textcolor{red}{\(.5734\)} & 52 & \(.0051\) & \(.5215\) & \textcolor{red}{\(.5140\)} & 57 & \(.0176\) & \(.5986\) & \textcolor{red}{\(.5978\)} & 61 & \(.0021\) \\
    four margin & \(.5870\) & \textcolor{red}{\(.5850\)} & 50 & \(.0029\) & \(.5046\) & \textcolor{red}{\(.5042\)} & 65 & \(.0215\) & \(.5816\) & \textcolor{red}{\(.5814\)} & 70 & \(.0037\) \\
    four entropy & \(.5122\) & \textcolor{red}{\(.4615\)} & 67 & \(.0107\) & \(.4713\) & \textcolor{red}{\(.4324\)} & 70 & \(.0203\) & \(.5919\) & \textcolor{red}{\(.5871\)} & 65 & \(.0038\) \\
    four LTR & \(.6233\) & \textcolor{red}{\(.4897\)} & 12 & \(.0419\) & \(.6196\) & \textcolor{red}{\(.4584\)} & 11 & \(.2438\) & \(.8530\) & \textcolor{red}{\(.7762\)} & 1 & \(.0616\) \\
    four random & \(.4393\) & \textcolor{red}{\(.3596\)} & 70 & \(.0008\) & \(.5835\) & \textcolor{red}{\(.4745\)} & 23 & \(.0056\) & \(.6711\) & \textcolor{red}{\(.5686\)} & 27 & \(.0012\) \\
    fixed portfolio & \(.6445\) & -- & 6 & -- & \(.5776\) & -- & 24 & -- & \(.6796\) & -- & 23 & -- \\
    best of 70 & \(.6680\) & -- & 1 & -- & \(.6425\) & -- & 1 & -- & \(.8530\) & -- & 1 & -- \\
    \midrule
    \multicolumn{13}{l}{best of 70: Dream-7B conf.+LTR+LTR+margin; LLaDA-1.5
      conf.+LTR+LTR+LTR; JustGRPO four LTR} \\
    \bottomrule
  \end{tabular}
\end{table}

{\color{red}
\begin{table}[h]
  \centering
  \caption{Dream-7B GSM8K accuracy of the four \plainred{planned} \plainred{variants} of
  Section~\ref{sec:portfolio-main} at \(256\) sequence model evaluations per
  prompt and \plainred{seed run,} averaged over three \plainred{seed runs,} on all \(1319\)
  prompts.  Parse failure is the per-path rate at which no answer can be
  extracted.  The portfolio is \(.6476\) in this run, \(.6445\) in the
  composition run of Table~\ref{tab:m205-compositions} (same prompts and seeds,
  a second software environment), and \(.6471\) when averaged over all
  assignments of its four policies to the four seed streams.}
  \label{tab:m180-arms}
  \scriptsize
  \setlength{\tabcolsep}{4pt}
  \begin{tabular}{llcrr}
    \toprule
    \plainred{variant} & reveal policies & paths \(\times\) actions & accuracy & parse fail \\
    \midrule
    deep confidence & confidence & \(1 \times 256\) & \(.5037\) & \(.1145\) \\
    confidence batch & confidence at four paths & \(4 \times 64\) & \(.5811\) & \(.0063\) \\
    random batch & random at four paths & \(4 \times 64\) & \(.4335\) & \(.0006\) \\
    portfolio & confidence, margin, entropy, left-to-right & \(4 \times 64\) & \(.6476\) & \(.0150\) \\
    \bottomrule
  \end{tabular}
\end{table}
}

\paragraph{Portfolio contrasts and leave-one-out.}
\textcolor{red}{In the run of Table~\ref{tab:m180-arms}, the Dream-7B portfolio exceeds four-path confidence by
\(.0665\), interval \((.0517,.0815)\),
and one deep confidence path by \(.1439\), interval \((.1201,.1683)\), both at adjusted \(p=.0002\), with positive effects in all three seed runs.  A LLaDA-1.5 replication gives portfolio accuracy \(.5776\) against
\(.5215\) for confidence.  The gain is \(.0561\), interval \((.0418,.0711)\), \(p=.00010\).}
Contrasts are the portfolio minus each homogeneous \plainred{variant}, with paired
\plainred{\(20{,}000\)-draw} prompt-bootstrap 95\% intervals and \plainred{multiple-comparison} adjustment over
the \plainred{planned} family.  Crossed \plainred{prompt\(\times\)seed-run} intervals are
reported in the analysis output.  \textcolor{red}{They agree on which intervals
exclude zero, with one exception.  On Dream-7B the portfolio minus four LTR has
crossed interval \([-.0044,+.0471]\).}  On Dream-7B the portfolio
\textcolor{red}{scores above} every homogeneous ensemble, and against four LTR the difference is
\(+.0212\) [\(+.0008,+.0420\)], \plainred{adjusted} \(p=.0417\) \textcolor{red}{(crossed interval contains zero)}.  Against four margin and
four entropy it is \(+.0575\) [\(+.0433,+.0720\)] and \(+.1323\)
[\(+.1140,+.1506\)], \plainred{adjusted} \(p=.0003\) each.  On LLaDA-1.5 four LTR paths beat
the portfolio by \(.0420\) (portfolio minus four LTR \(-.0420\)
[\(-.0639,-.0203\)], \plainred{adjusted} \(p=.0003\)).  The portfolio beats four margin
by \(+.0730\) [\(+.0569,+.0895\)] and four entropy by \(+.1063\)
[\(+.0885,+.1242\)], \plainred{adjusted} \(p=.0003\) each.  On JustGRPO four LTR paths score
\(.8530\), the best of the \(70\) compositions.  The \plainred{planned} contrast
gives the portfolio \(+.0810\) [\(+.0665,+.0957\)] over four confidence paths,
\plainred{adjusted} \(p=.0001\).  The four-voter leave-one-out gives the dropped
policy's stream to a survivor.  Dropping LTR lowers accuracy below the portfolio
averaged over assignments on every checkpoint, whichever survivor receives the
stream.  The values are \(.6045\)--\(.6098\) against \(.6471\) on Dream-7B,
\(.5290\)--\(.5372\) against \(.5800\) on LLaDA-1.5, and \(.5990\)--\(.6090\)
against \(.6775\) on JustGRPO.  Giving a dropped stream to LTR instead raises
accuracy above the portfolio on all three, up to \(.6680\), \(.6204\), and
\(.7886\).  In the cross-fitted choice, the held-out composition exceeds the
fixed portfolio by \(+.0235\) [\(+.0149,+.0321\)] on Dream-7B and \(+.0596\)
[\(+.0431,+.0766\)] on LLaDA-1.5.  It exceeds the homogeneous ensemble chosen
the same way by \(+.0447\) [\(+.0285,+.0608\)] and \(+.0176\)
[\(+.0087,+.0267\)].  The LLaDA-1.5 values are descriptive because the subset
had been analyzed.  On JustGRPO both folds choose four LTR paths, so the
chosen composition and the chosen homogeneous ensemble coincide.  \textcolor{red}{On Dream-7B both folds choose conf+LTR+LTR+margin and four LTR,
the same pair as the train split (Table~\ref{tab:m206-train-choice}).  These Dream-7B
values therefore nearly repeat that table and are not a separate confirmation.}

\paragraph{Composition chosen on GSM8K train prompts.}
A separate \plainred{planned} test chooses the composition on training prompts.
It takes the \(500\) GSM8K train rows with the smallest
\(\mathrm{sha256}(\texttt{m206-train-v1-}i)\).  It runs the five homogeneous \plainred{variants}
on Dream-7B and LLaDA-1.5 with the frozen generators and seed \plainred{runs.}  It then
picks \plainred{the train-chosen mix,} the composition with the highest train accuracy, and
\plainred{the best single-policy ensemble,} the best homogeneous ensemble on train.  Train stable identifiers
are offset so that no train token stream coincides with a test stream.  Each
choice is scored once on the \(1{,}319\) test prompts.  On both models
\plainred{the best single-policy ensemble} is four LTR paths.  Table~\ref{tab:m206-train-choice} reports the
result.  On Dream-7B the train choice is also the best composition on test.  On
LLaDA-1.5 it ranks third of \(70\).  Both contrasts have \plainred{adjusted}
intervals above zero on both models.  The train-split choice was registered
after we had seen the LLaDA-1.5 \(400\)-prompt subset and \(252\) Dream-7B
test prompts.  No SVAMP or LLaDA-8B-Instruct result had been seen at that
point.  \textcolor{red}{Removing every test prompt whose single-policy
ensembles had been seen before registration leaves all four contrasts positive
with intervals above zero (Table~\ref{tab:m206-train-choice}, last rows).  For
Dream-7B we remove all \(261\) prompts recorded before registration, a
superset of the \(252\).  The remaining prompts are not fully unseen.  The portfolio
\plainred{variant} had been run on all test prompts, and on LLaDA-1.5 its LTR and margin paths
share token streams with the new ones.}

\begin{table}[h]
  \centering
  \caption{\plainred{The train-chosen mix, the composition} chosen on \(500\) GSM8K train prompts and
  scored once on all \(1{,}319\) test prompts.  Contrasts use paired
  \plainred{\(20{,}000\)-draw} prompt-bootstrap 95\% intervals, with \plainred{multiple-comparison} adjustment
  over the two contrasts per model.  \textcolor{red}{Crossed intervals resample
  prompts and the three seed runs.}}
  \label{tab:m206-train-choice}
  \scriptsize
  \setlength{\tabcolsep}{4pt}
  \begin{tabular}{lll}
    \toprule
    & Dream-7B & LLaDA-1.5 \\
    \midrule
    \plainred{train-chosen mix} & conf.+LTR+LTR+margin & LTR+LTR+margin+rand. \\
    train accuracy of \plainred{train-chosen mix} & \(.7014\) & \(.7160\) \\
    test accuracy of \plainred{train-chosen mix} (test rank of \(70\)) & \(.6680\) (1) & \(.6387\) (3) \\
    test accuracy: fixed portfolio\,/\,four LTR & \(.6445\)\,/\,\(.6233\) & \(.5776\)\,/\,\(.6196\) \\
    \plainred{train-chosen mix \(-\) fixed} portfolio [95\% CI], \plainred{adjusted} \(p\)
      & \(+.0235\) [\(+.0148,+.0321\)], \(.0002\)
      & \(+.0611\) [\(+.0464,+.0755\)], \(.0002\) \\
    \quad\textcolor{red}{crossed 95\% CI}
      & \textcolor{red}{[\(+.0116,+.0357\)]}
      & \textcolor{red}{[\(+.0455,+.0766\)]} \\
    \plainred{train-chosen mix \(-\) four} LTR [95\% CI], \plainred{adjusted} \(p\)
      & \(+.0447\) [\(+.0283,+.0611\)], \(.0002\)
      & \(+.0191\) [\(+.0060,+.0321\)], \(.0030\) \\
    \quad\textcolor{red}{crossed 95\% CI}
      & \textcolor{red}{[\(+.0266,+.0633\)]}
      & \textcolor{red}{[\(+.0027,+.0354\)]} \\
    \midrule
    \multicolumn{3}{l}{\textcolor{red}{Test prompts whose single-policy ensembles
      were unseen at registration (\(1{,}058\) and \(919\); descriptive):}} \\
    \textcolor{red}{train-chosen mix \(-\) fixed portfolio [95\% CI]}
      & \textcolor{red}{\(+.0237\) [\(+.0138,+.0338\)]}
      & \textcolor{red}{\(+.0595\) [\(+.0428,+.0760\)]} \\
    \textcolor{red}{train-chosen mix \(-\) four LTR [95\% CI]}
      & \textcolor{red}{\(+.0424\) [\(+.0241,+.0608\)]}
      & \textcolor{red}{\(+.0238\) [\(+.0088,+.0385\)]} \\
    \bottomrule
  \end{tabular}
\end{table}

\paragraph{Prospective test of the vote-geometry ranking.}
The same \plainred{written plan} fixes a test of the ranking implied by
Theorem~\ref{thm:vote-geometry} on records not analyzed before.  These are
JustGRPO on all \(1{,}319\) prompts and LLaDA-1.5 on the \(919\) prompts outside the
ablation subset.  Dream-7B is a non-prospective replication, because \(252\)
of its prompts were seen in a pipeline check.  For each prompt and held-out
\plainred{seed run,} each policy's answer law is estimated from the eight paths of
the other two groups, with parse failures as dispersed mass.  The limit form
predicts each composition's accuracy by the \(k\to\infty\) plurality credit of
the mixture of its policies' laws in the composition's proportions
(Theorem~\ref{thm:vote-geometry}(c)).  The finite-\(k\) form uses the exact
expected \(k=4\) vote credit when each path draws independently from its
policy's estimated law (the multilinear formula of
Theorem~\ref{thm:vote-geometry}(a)), with each failure a distinct sentinel.
The outcome is the exact \(k=4\) held-out accuracy averaged over stream
assignments.  The statistic is the Spearman correlation over the \(70\)
compositions, with a \plainred{\(2{,}000\)-draw} prompt-bootstrap 95\% interval.
The \plainred{planned} threshold for the limit form is \(0.70\).  The finite-\(k\)
form was specified after the Dream-7B limit-form result, so its GSM8K values
in Table~\ref{tab:m206-vote-geometry} are a post-hoc diagnosis, not a test.
Its prospective test is on SVAMP (Appendix~\ref{app:svamp-rl}).  The secondary
prediction uses the five homogeneous ensembles.  It compares the Kendall
\(\tau\) between held-out voted accuracy and the cross-fitted share of prompts
with positive plurality margin against the \(\tau\) for cross-fitted
single-path accuracy.  The share gives \(\tau=1.000\) on all three
checkpoints, against \(0.600\) on Dream-7B, \(0.000\) on LLaDA-1.5, and
\(0.400\) on JustGRPO for single-path accuracy.

\begin{table}[h]
  \centering
  \caption{Vote-geometry ranking of the \(70\) four-path compositions on GSM8K \textcolor{red}{and SVAMP},
  measured as the Spearman correlation between predicted and exact held-out \(k=4\) accuracy,
  with prompt-bootstrap 95\% intervals.  The limit-form test was \plainred{planned}
  at threshold \(0.70\).  The GSM8K finite-\(k\) values for the first three
  checkpoints are post hoc, and the SVAMP and LLaDA-8B-Instruct rows are
  prospective for both forms (threshold \(0.70\) each).  The last two
  columns give Kendall \(\tau\), over the five homogeneous ensembles, between
  voted accuracy and either the share of prompts with positive margin or single-path
  accuracy.}
  \label{tab:m206-vote-geometry}
  \scriptsize
  \setlength{\tabcolsep}{4pt}
  \begin{tabular}{llccccc}
    \toprule
    checkpoint & prompts, status & limit form & & finite-\(k\)
      & \(\tau\) share & \(\tau\) single \\
    \midrule
    JustGRPO  & \(1{,}319\), prospective & \(0.951\) [\(0.946,0.970\)] & confirmed
      & \(0.994\) [\(0.987,0.996\)] & \(1.000\) & \(0.400\) \\
    LLaDA-1.5 & \(919\), prospective & \(0.903\) [\(0.869,0.936\)] & confirmed
      & \(0.980\) [\(0.962,0.988\)] & \(1.000\) & \(0.000\) \\
    Dream-7B  & \(1{,}319\), non-prospective & \(0.501\) [\(0.394,0.581\)] & not confirmed
      & \(0.927\) [\(0.921,0.954\)] & \(1.000\) & \(0.600\) \\
    \midrule
    \multicolumn{7}{l}{SVAMP, prospective limit and finite-\(k\) forms (all
      finite-\(k\) values confirmed):} \\
    JustGRPO  & \(1{,}000\), prospective & \(0.945\) [\(0.898,0.964\)] & confirmed
      & \(0.936\) [\(0.896,0.969\)] & -- & -- \\
    LLaDA-1.5 & \(1{,}000\), prospective & \(0.902\) [\(0.858,0.928\)] & confirmed
      & \(0.948\) [\(0.932,0.961\)] & -- & -- \\
    Dream-7B  & \(1{,}000\), prospective & \(0.207\) [\(0.151,0.359\)] & not confirmed
      & \(0.962\) [\(0.938,0.976\)] & -- & -- \\
    \midrule
    \multicolumn{7}{l}{GSM8K, LLaDA-8B-Instruct, prospective limit and
      finite-\(k\) forms (finite-\(k\) confirmed):} \\
    LLaDA-8B-Inst. & \(1{,}319\), prospective & \(0.913\) [\(0.872,0.943\)] & confirmed
      & \(0.957\) [\(0.947,0.971\)] & -- & -- \\
    \bottomrule
  \end{tabular}
\end{table}

Two simpler predictors serve as baselines, in a descriptive comparison that
was not \plainred{planned.}  On the four fresh runs, the vote formula ranks the
\(70\) compositions at Spearman \(.936\)--\(.962\).  Ranking by mean
single-path accuracy gives \(-.743\) to \(+.613\).  Ranking by how often two
paths disagree gives \(-.305\) to \(+.928\).  The vote formula is the most
accurate of the three on all four runs.
A fourth predictor measures each composition's voted accuracy directly on the
two other seed runs.  Scored per held-out run, it reaches \(.985\)--\(.993\),
against \(.934\)--\(.956\) for the vote formula.  Direct measurement therefore
ranks four-path compositions best when such runs exist.  The formula needs
only each policy's answer distribution, and it recovers most of this ranking.
Appendix~\ref{app:predict-real} tests it on ensembles that were never measured.
Mean single-path accuracy is far less reliable.
Results on new prompts agree.  With laws estimated on the \(500\) GSM8K
train prompts, the formula ranks the test compositions at \(.956\) and
\(.916\) (Dream-7B, LLaDA-1.5) without blocks and \(.983\) and \(.895\) with
blocks of \(32\).  Measured train accuracy gives \(.988\), \(.938\), \(.985\),
and \(.959\), and mean single-path accuracy gives \(.453\), \(-.467\),
\(.937\), and \(.811\).
}

{\color{red}
\paragraph{Cost at a matched sequence-evaluation budget.}
Table~\ref{tab:portfolio-cost} reports measured cost per prompt and \plainred{seed run,}
with one model replica on one A100 40GB GPU.  Every \plainred{variant} performs \(256\)
full-length sequence evaluations.  A four-path \plainred{variant} issues \(64\) batched model
calls of four sequences, and the deep path issues \(256\) calls of one
sequence.  The margin, entropy, and left-to-right scores reuse the forward pass
that supplies confidence, so model FLOPs agree across \plainred{variants} to first order.  The
four-path \plainred{variants} are faster in wall time because batching uses the GPU better,
at a peak-memory cost of under \(1\)~GiB.

\begin{table}[h]
  \centering
  \caption{Cost at a matched sequence-evaluation budget, per prompt and
  \plainred{seed run.}  Wall time is the mean over prompts and \plainred{seed runs.}  Peak memory is
  the maximum allocated memory (GiB \(=2^{30}\) bytes).  On LLaDA-1.5 all
  four-path \plainred{variants}, including the subset ablation \plainred{variants}, take \(9.6\)--\(9.8\)~s
  and \(16.8\)~GiB.}
  \label{tab:portfolio-cost}
  \scriptsize
  \setlength{\tabcolsep}{4pt}
  \begin{tabular}{llcrrr}
    \toprule
    model & \plainred{variant} & calls \(\times\) sequences & sequence evals & wall time & peak memory \\
    \midrule
    Dream-7B & four-path \plainred{variants} & \(64\times4\) & \(256\) & \(9.3\)~s & \(17.1\)~GiB \\
    Dream-7B & one deep confidence path & \(256\times1\) & \(256\) & \(11.7\)~s & \(16.2\)~GiB \\
    LLaDA-1.5 & portfolio & \(64\times4\) & \(256\) & \(9.7\)~s & \(16.8\)~GiB \\
    LLaDA-1.5 & four confidence & \(64\times4\) & \(256\) & \(9.7\)~s & \(16.8\)~GiB \\
    LLaDA-1.5 & one deep confidence path & \(256\times1\) & \(256\) & \(11.5\)~s & \(16.5\)~GiB \\
    \bottomrule
  \end{tabular}
\end{table}

\paragraph{Seed-group uncertainty.}
Because the three \plainred{seed runs} share prompts, we also report crossed
bootstrap intervals that resample prompts and seed \plainred{runs} jointly.  The
portfolio minus confidence-batch gain is \(+.0665\), interval
\([.0500,.0835]\), on Dream-7B and \(+.0561\),
interval \([.0399,.0716]\), on LLaDA-1.5.  The prompt-only intervals of
Section~\ref{sec:portfolio-main} are \((.0517,.0815)\) and \((.0418,.0711)\), so
\plainred{seed-run} variation widens \textcolor{red}{these} intervals only slightly.
\textcolor{red}{Each bootstrap draws the three seed \plainred{runs} with replacement and,
independently, the prompts with replacement.  A drawn prompt keeps its row of per-group
differences, and the statistic averages the drawn groups.  With three groups there are only
ten distinct group draws, so these intervals are coarse.  For the portfolio minus four LTR
paths on Dream-7B, the crossed interval contains zero although the prompt interval does not
(Appendix~\ref{app:portfolio}, portfolio contrasts).}
}

\paragraph{LLaDA-1.5 extractor sensitivity.}
\textcolor{red}{The parseable-only gain is \(.0517\).  A separately \plainred{planned}
re-analysis that rejects punctuation-only marker matches while retaining the
last-number fallback also gives \(+.0750\), interval \([+.0598,+.0900]\),
\(p<10^{-4}\) (Appendix Table~\ref{tab:m181-reanalysis}).}  Its primary all-prompt comparison
and stricter no-fallback sensitivity both retain a positive
portfolio-over-confidence effect.  A positive control reproduced the committed
analysis exactly.  Table~\ref{tab:m181-reanalysis} reports both extractors.
Entries give portfolio minus confidence, followed by retained
\plainred{prompt-seed-runs/effective} prompts.

\begin{table}[h]
  \centering
  \caption{LLaDA-1.5 extractor sensitivity.  The single-unambiguous-winner
  (agreement-matched) subset requires both \plainred{variants} to return one unambiguous real
  winner.  Intervals are paired prompt-bootstrap intervals.}
  \label{tab:m181-reanalysis}
  \scriptsize
  \setlength{\tabcolsep}{3pt}
  \begin{tabular}{llc}
    \toprule
    instrument & denominator & portfolio minus confidence \\
    \midrule
    primary & all prompts
      & \shortstack{\(+.074994\;[+.059831,+.090030]\)\\\(3{,}957/1{,}319\)} \\
    primary & agreement-matched
      & \shortstack{\(+.087071\;[+.069352,+.105205]\)\\\(3{,}132/1{,}204\)} \\
    strict sensitivity & all prompts
      & \shortstack{\(+.021418\;[+.007897,+.035317]\)\\\(3{,}957/1{,}319\)} \\
    strict sensitivity & agreement-matched
      & \shortstack{\(+.047250\;[+.030089,+.064880]\)\\\(1{,}782/709\)} \\
    \bottomrule
  \end{tabular}
\end{table}

The all-prompt comparison is primary.  Agreement-matched rows are sensitivity
checks because membership depends on each \plainred{variant}'s output.  Both the primary and
strict extractors retain a positive portfolio-over-confidence effect.

\paragraph{Dream-7B extractor sensitivity.}
The corresponding Dream-7B re-analysis rejects punctuation-only marker matches
while retaining the last-number fallback.  Its primary all-prompt comparison
and stricter no-fallback sensitivity both retain positive portfolio effects.
Table~\ref{tab:m180-reanalysis} reports both extractors.  Entries give portfolio
minus comparator, followed by retained \plainred{prompt-seed-runs/effective} prompts.

\begin{table}[h]
  \centering
  \caption{Dream-7B extractor sensitivity.  The single-unambiguous-winner
  (agreement-matched) subset requires both \plainred{variants} to return one unambiguous real
  winner.  Intervals are paired prompt-bootstrap intervals.}
  \label{tab:m180-reanalysis}
  \scriptsize
  \setlength{\tabcolsep}{3pt}
  \begin{tabular}{llcc}
    \toprule
    instrument & denominator & \shortstack{portfolio minus\\confidence}
      & \shortstack{portfolio minus\\serial} \\
    \midrule
    primary & all prompts
      & \shortstack{\(+.067033\;[+.051870,+.082007]\)\\\(3{,}957/1{,}319\)}
      & \shortstack{\(+.146260\;[+.122441,+.170647]\)\\\(3{,}957/1{,}319\)} \\
    primary & agreement-matched
      & \shortstack{\(+.081874\;[+.063803,+.100639]\)\\\(3{,}009/1{,}199\)}
      & \shortstack{\(+.146004\;[+.118961,+.173503]\)\\\(2{,}870/1{,}097\)} \\
    strict sensitivity & all prompts
      & \shortstack{\(+.071456\;[+.056103,+.087062]\)\\\(3{,}957/1{,}319\)}
      & \shortstack{\(+.131855\;[+.108289,+.155928]\)\\\(3{,}957/1{,}319\)} \\
    strict sensitivity & agreement-matched
      & \shortstack{\(+.086323\;[+.068387,+.104841]\)\\\(2{,}834/1{,}143\)}
      & \shortstack{\(+.146223\;[+.118758,+.174001]\)\\\(2{,}747/1{,}068\)} \\
    \bottomrule
  \end{tabular}
\end{table}

The all-prompt comparisons are primary.  Agreement-matched rows are
sensitivity checks because membership depends on each \plainred{variant}'s output.  Both
extractors retain positive portfolio effects against confidence and the serial
path.

{\color{red}
{\color{red}
\subsection{Blocked Operating Point}
\label{app:blocked}

The four-path ensembles above decode without blocks, so any masked position may
be revealed.  A further \plainred{planned} run adds blocks of \(32\) output
positions.  At each model call a path may reveal only positions in its current
block.  The current block is the leftmost block that still has masked
positions.  Each four-path \plainred{variant} makes four reveals per call over \(64\) calls,
so it spends \(256\) sequence evaluations per prompt.  The reference \plainred{variant} is one
greedy confidence path in blocks of \(32\), with one reveal per call over
\(256\) calls.  This is the blocked setting of Table~\ref{tab:exposure}.
Prompts, seed \plainred{runs,} parser, and vote rule are the same as above.  The
composition is again chosen on the \(500\) GSM8K train prompts and scored once
on test.

Table~\ref{tab:m208-blocked} reports the \plainred{variants}.  At block \(32\), composition
still matters.  The \(70\) compositions span \(.4814\)--\(.7545\) on Dream-7B
and \(.6281\)--\(.7647\) on LLaDA-1.5.  On both models the best
single-policy ensemble on \plainred{train} is four confidence paths.  The
\plainred{train-chosen mix} beats \plainred{it} on both models, by
\(+.0189\) and \(+.0105\).  It also beats the portfolio on LLaDA-1.5, by
\(+.0161\).  On Dream-7B it does \plainred{not, at} \(-.0046\), and its
interval contains zero.  One greedy path in blocks of \(32\) makes \(256\)
sequential model calls.  It is more accurate than every four-path ensemble.
It scores \(.8271\) and \(.7870\), against best compositions of \(.7545\) and
\(.7647\).  The four-path ensembles run their four paths in one batch.  They
therefore need \(64\) sequential calls, a quarter as many.  On one A100 40GB,
a four-path \plainred{variant} takes \(7.78\) s (Dream-7B) and \(8.62\) s (LLaDA-1.5) per
prompt, and the greedy path takes \(9.81\) s and \(10.14\) s.  The ensemble
is thus \(1.26\) and \(1.18\) times faster, not four times, because a batched
call costs more than a single-path call.  \textcolor{red}{Both \plainred{variants} are faster than in Table~\ref{tab:portfolio-cost}
(\(9.3\) and \(11.7\) s on Dream-7B) on the same GPU type.  The work per call differs
only in sampling.  With blocks, a call samples proposals for at most the \(32\) masked
positions of the current block.  Without blocks, it samples for every masked position.}  Peak memory is similar
(\(15.0\) and \(15.5\) GiB against \(14.5\) and \(15.1\) GiB).
\textcolor{red}{None of the four best compositions on either model contains an
LTR path.}  Four LTR paths
score \(.6190\) on Dream-7B and \(.6281\) on LLaDA-1.5.  On LLaDA-1.5 this is
the lowest of the \(70\) compositions.  On Dream-7B it is the lowest
single-policy ensemble except four random paths.  Without blocks, four LTR
paths rank \(12\) and \(11\) (Table~\ref{tab:m205-compositions}).  The
finite-\(k\) vote formula ranks the \(70\) compositions at Spearman \(.973\)
[\(.962,.978\)] on Dream-7B and \(.934\) [\(.911,.949\)] on LLaDA-1.5.  These
two values are descriptive.

\begin{table}[h]
  \centering
  \caption{Blocked operating point (block \(32\)) on the \(1{,}319\) GSM8K
  test prompts.  Each four-path \plainred{variant} makes \(64\) sequential calls, and the greedy
  blocked path makes \(256\).  Both spend \(256\) sequence evaluations per
  prompt and \plainred{seed run.  The train-chosen mix} and \plainred{the best single-policy ensemble} are chosen on \(500\)
  train prompts.  Contrasts use paired \plainred{\(20{,}000\)-draw} prompt-bootstrap
  95\% intervals and crossed \plainred{prompt\(\times\)seed-run} intervals, with \plainred{multiple-comparison}
  adjustment over the three contrasts per model.  \textcolor{red}{None of the four
  best of the \(70\) compositions on either model contains an LTR path.}}
  \label{tab:m208-blocked}
  \scriptsize
  \setlength{\tabcolsep}{4pt}
  \begin{tabular}{lll}
    \toprule
    & Dream-7B & LLaDA-1.5 \\
    \midrule
    four confidence & \(.7254\) & \(.7542\) \\
    four margin & \(.7141\) & \(.7132\) \\
    four entropy & \(.6812\) & \(.7343\) \\
    four LTR & \(.6190\) & \(.6281\) \\
    four random & \(.4814\) & \(.6729\) \\
    fixed portfolio & \(.7489\) & \(.7486\) \\
    best of 70 & \(.7545\) & \(.7647\) \\
    \plainred{train-chosen mix} (test rank of \(70\)) & \(.7443\) (8) & \(.7647\) (1) \\
    greedy blocked path, \(256\) calls & \(.8271\) & \(.7870\) \\
    \midrule
    \plainred{train-chosen mix \(-\) fixed} portfolio [95\% CI], \plainred{adjusted} \(p\)
      & \(-.0046\) [\(-.0159,+.0066\)], \(.4250\)
      & \(+.0161\) [\(+.0080,+.0241\)], \(.0003\) \\
    \quad crossed 95\% CI & [\(-.0196,+.0113\)] & [\(+.0059,+.0266\)] \\
    \plainred{train-chosen mix \(-\) best single} [95\% CI], \plainred{adjusted} \(p\)
      & \(+.0189\) [\(+.0133,+.0244\)], \(.0003\)
      & \(+.0105\) [\(+.0035,+.0175\)], \(.0066\) \\
    \quad crossed 95\% CI & [\(+.0119,+.0260\)] & [\(+.0023,+.0188\)] \\
    \plainred{train-chosen mix \(-\) greedy} path [95\% CI], \plainred{adjusted} \(p\)
      & \(-.0829\) [\(-.1003,-.0655\)], \(.0003\)
      & \(-.0222\) [\(-.0395,-.0047\)], \(.0116\) \\
    \quad crossed 95\% CI & [\(-.1014,-.0648\)] & [\(-.0400,-.0044\)] \\
    \midrule
    \multicolumn{3}{l}{\plainred{train-chosen mix}: Dream-7B conf.+conf.+conf.+margin;
      LLaDA-1.5 conf.+conf.+entropy+margin} \\
    \multicolumn{3}{l}{\plainred{best single: best single-policy ensemble on train, four confidence}} \\
    \multicolumn{3}{l}{best of 70 on both models: conf.+conf.+entropy+margin} \\
    \bottomrule
  \end{tabular}
\end{table}

{\color{red}
\paragraph{Full-length blocked paths.}
In the run above each path reveals four tokens per call, so every ensemble path
is weaker than the greedy path.  A further \plainred{planned} run makes every voting
path a full blocked decode, with blocks of \(32\), one reveal per call, \(256\)
calls, and temperature \(0.2\).  Each policy runs four such paths in one batch per
\plainred{seed run,} with new seeds, so a four-path \plainred{variant} spends \(1{,}024\) sequence
evaluations, four times the greedy path.  \plainred{The train-chosen mix} and \plainred{the best single-policy ensemble} are again
chosen on the \(500\) train prompts and scored once on test.  The \(1{,}319\) test
prompts and the composition family are those of the earlier runs.
Table~\ref{tab:m213-full} reports the \plainred{variants}.

With full-strength paths, mixing still helps.  On Dream-7B the train-chosen
composition beats the best single-policy ensemble chosen the same way, by
\(+.0096\) [\(+.0034,+.0159\)], \plainred{adjusted} \(p=.0066\), crossed interval
[\(+.0028,+.0166\)].  Four LTR paths score highest of the single-policy ensembles on test, and
the chosen composition is \(+.0049\) above them (descriptive).  On LLaDA-1.5 no difference was shown after
\plainred{adjustment} (\(+.0070\) [\(+.0006,+.0135\)], \plainred{adjusted \(p=.0626\)).}  The fixed portfolio
scores above every single-policy ensemble on both models, and \(20\) (Dream-7B)
and \(28\) (LLaDA-1.5) mixed compositions score above the best one.  Neither
\plainred{the train-chosen mix} nor the portfolio is better than the other (\(+.0014\)
[\(-.0035,+.0064\)] and \(+.0005\) [\(-.0062,+.0072\)]).  Both models' \plainred{train-chosen mixes}
beat one greedy blocked path, by \(+.0347\) [\(+.0240,+.0457\)] and \(+.0330\)
[\(+.0185,+.0481\)], at four times the sequence evaluations and a median \(3.06\)
and \(3.36\) times its wall time on the same GPU.  The sampled paths use
temperature \(0.2\) and the greedy path temperature \(0\).  Sampling alone costs
nothing, since one sampled confidence path minus the greedy path is \(+.0061\)
[\(-.0027,+.0152\)] and \(-.0008\) [\(-.0099,+.0097\)].  The finite-\(k\) vote formula
ranks the \(70\) compositions at Spearman \(.890\) and \(.932\) (descriptive).

\begin{table}[h]
  \centering
  \caption{Full-length blocked paths (block \(32\), one reveal per call, \(256\)
  calls per path) on the \(1{,}319\) GSM8K test prompts.  Four-path \plainred{variants} spend
  \(1{,}024\) sequence evaluations, and the greedy path spends \(256\).  \plainred{The train-chosen mix} and \plainred{the}
  \plainred{best single-policy ensemble} are chosen on \(500\) train prompts.  Intervals are paired
  \plainred{\(20{,}000\)-draw} prompt-bootstrap 95\% intervals, with \plainred{multiple-comparison} adjustment
  over the three \plainred{planned} contrasts per model.  \textcolor{red}{The greedy LLaDA-1.5
  path scores \(.7877\) here and \(.7870\) in Tables~\ref{tab:portfolio-arms}
  and~\ref{tab:m208-blocked}.  Its tokens differ from \plainred{the run of those tables} on \(11\) of
  the \(1{,}319\) prompts.}}
  \label{tab:m213-full}
  \scriptsize
  \setlength{\tabcolsep}{4pt}
  \begin{tabular}{lll}
    \toprule
    & Dream-7B & LLaDA-1.5 \\
    \midrule
    four confidence & \(.8375\) & \(.7918\) \\
    four margin & \(.8395\) & \(.7865\) \\
    four entropy & \(.8523\) & \(.8138\) \\
    four LTR & \(.8570\) & \(.8016\) \\
    four random & \(.7723\) & \(.7954\) \\
    fixed portfolio & \(.8604\) & \(.8203\) \\
    best of 70 & \(.8669\) & \(.8225\) \\
    \plainred{train-chosen mix} (test rank of \(70\)) & \(.8619\) (11) & \(.8208\) (3) \\
    greedy blocked path, \(256\) calls & \(.8271\) & \(.7877\) \\
    \midrule
    \plainred{train-chosen mix \(-\) best single, adjusted} \(p\) & \(+.0096\) [\(+.0034,+.0159\)], \(.0066\) & \(+.0070\) [\(+.0006,+.0135\)], \(.0626\) \\
    \plainred{train-chosen mix \(-\) greedy} path, \plainred{adjusted} \(p\) & \(+.0347\) [\(+.0240,+.0457\)], \(.0003\) & \(+.0330\) [\(+.0185,+.0481\)], \(.0003\) \\
    \plainred{train-chosen mix \(-\) fixed} portfolio, \plainred{adjusted} \(p\) & \(+.0014\) [\(-.0035,+.0064\)], \(.5700\) & \(+.0005\) [\(-.0062,+.0072\)], \(.8855\) \\
    \bottomrule
  \end{tabular}
\end{table}

{\color{red}
\paragraph{Mixing against standard self-consistency, prospectively.}
Standard self-consistency samples several paths of the default decoder and
takes a plurality vote.  A further \plainred{planned} test compares it with mixed
reveal policies at the same budget, on \(1{,}000\) fresh GSM8K train problems
that exclude every row used to choose a composition.  Every \plainred{variant} runs four
full-length blocked paths (block \(32\), \(256\) calls each, \(1{,}024\)
sequence evaluations) in one batch, with the same four seeds, temperature
\(0.2\) and nucleus \(0.95\), in three \plainred{seed runs.}  The temperature was
not tuned for any \plainred{variant}.  The \plainred{variants} are four confidence paths, the fixed
portfolio, and \plainred{the train-chosen mix} fixed from the full-length run above.  The two
contrasts against four confidence paths were registered with a \plainred{multiple-comparison adjustment}
before any model call.  Of the \(1{,}000\) problems, \(23\) had been decoded in
an earlier feasibility check that chose no setting used here.
Table~\ref{tab:m215-selfconsistency} gives the results.  All four contrasts
are above zero, including when seed \plainred{runs} are resampled.  Four confidence paths do
no better than one greedy path (\(+.0002\) and \(+.0007\)), so on these
problems the gain from four paths comes from mixing policies.  Each four-path
\plainred{variant} takes \(3.06\)--\(3.07\times\) and \(3.36\times\) the greedy path's wall
time, and parse failures stay below \(1\%\) of paths.

\paragraph{Against self-consistency at a tuned temperature.}
At temperature \(0.2\) the confidence paths have little diversity, so a second
\plainred{planned} test tunes their temperature.  On the \(500\) train prompts used to
choose \plainred{the train-chosen mix,} four confidence paths at \(0.2\), \(0.5\), \(0.7\) and \(1.0\) score
\(.8740\), \(.8860\), \(.8920\) and \(.8935\) on Dream-7B and \(.8350\), \(.8485\),
\(.8465\) and \(.8565\) on LLaDA-1.5, so \plainred{the tuned \(T\) is \(1.0\)} for both, the top of the grid.
On \(1{,}000\) \plainred{new} problems, disjoint from every earlier set, the portfolio and
\plainred{the train-chosen mix} at \(0.2\) are compared with four confidence paths at \plainred{the tuned temperature.}  The design,
seeds rule and \plainred{multiple-comparison adjustment} are unchanged.  The untuned mixes match tuned
self-consistency on both models (middle panel of Table~\ref{tab:m215-selfconsistency}).
All four differences lie within half a point, and no interval excludes zero.  Tuned
self-consistency beats the greedy path by \(+.0341\) and \(+.0148\).  On LLaDA-1.5 the
mixes also have fewer unparsed paths (\(.0059\) and \(.0077\) of paths, against \(.0184\)).

\textcolor{red}{\paragraph{Both \plainred{variants} tuned.}
A third \plainred{planned} test tunes both \plainred{variants} on the same \(500\) train prompts.
Self-consistency chooses its temperature from \(\{0.2,0.5,0.7,1.0,1.2,1.5\}\).  The mix chooses one
of the \(65\) compositions with at least two policies and a temperature from \(\{0.2,0.5,1.0\}\),
scored exactly from single-policy runs.  On Dream-7B the choices are \(T=1.2\) for
self-consistency and conf.+LTR+LTR+LTR at \(0.5\) for the mix.  On LLaDA-1.5 they are
\(T=0.5\) and conf.+entropy+entropy+entropy at \(1.0\), the top of the mix grid.  The mix
searched more candidates on the train prompts (\(195\) against \(6\)).  Test compute is
equal.  On \(1{,}000\) \plainred{further new} problems, disjoint from every
earlier set, the tuned mix beats tuned self-consistency on LLaDA-1.5 by \(+.0201\)
[\(+.0073,+.0331\)], \plainred{adjusted} \(p=.0026\), crossed interval [\(+.0050,+.0355\)].  It matches
tuned self-consistency on Dream-7B, \(+.0005\) [\(-.0083,+.0094\)] (bottom panel of
Table~\ref{tab:m215-selfconsistency}).  One of the \(500\) Dream-7B train prompts has no
record.  At \(T\ge1.2\) a path sampled a token id outside the tokenizer's vocabulary, so
decoding failed.  The \plainred{planned} rule needs \(495\).
A \plainred{planned} replication on Dream-7B keeps both choices fixed and uses \(1{,}000\) \plainred{new}
problems and new seeds.  It again finds no difference, \(-.0019\) [\(-.0115,+.0078\)]; over the
\(2{,}000\) problems of both sets the difference is \(-.0007\) [\(-.0073,+.0058\)] (descriptive).  On
Dream-7B the tuned mix and tuned self-consistency are equal within about one point.
On LLaDA-1.5, self-consistency's train-tuned temperature was \(0.5\) in this test but \(1.0\) in the
second test, on the same train prompts with other seeds.  A \plainred{planned} replication therefore keeps
the LLaDA-1.5 mix fixed and runs self-consistency at \(0.5\), \(1.0\) and \(1.2\) on \(1{,}000\) \plainred{further new}
problems that LLaDA-1.5 had never decoded.  The mix (\(.8638\)) beats self-consistency at all three:
\(+.0362\) [\(+.0243,+.0485\)] at \(0.5\) (\(.8277\)), \(+.0206\) [\(+.0120,+.0294\)] at \(1.0\) (\(.8433\)) and
\(+.0179\) [\(+.0091,+.0270\)] at \(1.2\) (\(.8459\)).  All have \plainred{adjusted} \(p\le.0002\),
and every crossed interval is above zero.  \(T=1.2\) is the best of the three on these problems, so the last contrast favours
self-consistency.}

\textcolor{red}{\paragraph{Test set, matched search and one lookahead path.}
A final planned test runs the both-tuned \plainred{variants} on the \(1{,}319\) GSM8K test problems at \(1{,}024\) evaluations per \plainred{variant}.  Earlier \plainred{variants} used these problems, but every choice in this test was made on train prompts.  It adds two \plainred{variants}.  The first gives self-consistency the same search breadth as the mix.  Each of its four confidence paths gets its own temperature, chosen on the same \(500\) train prompts from all \(126\) multisets of the six temperatures.  The choices are \(0.2/1.0/1.5/1.5\) on Dream-7B and \(0.7/0.7/1.5/1.5\) on LLaDA-1.5.  The second is one greedy one-step-lookahead path (\(k=4\)).  It spends the budget on lookahead instead of voting.  At each step it scores the four most confident masked positions in the block by the mean top-token probability of the state after revealing each, and reveals the best.  It uses \(976\) evaluations and \(0.92\) times the wall time of one mix \plainred{variant}.
On LLaDA-1.5 the mix (\(.8278\)) beats tuned self-consistency (\(.8080\)) by \(+.0198\) [\(+.0080,+.0315\)], \plainred{adjusted} \(p=.0030\), crossed interval [\(+.0066,+.0333\)].  It does not differ from the multi-temperature self-consistency (\(.8203\)), \(+.0076\) [\(-.0017,+.0171\)], which itself is ahead of single-temperature self-consistency by \(+.0123\) [\(+.0034,+.0210\)] (descriptive).  On Dream-7B the mix (\(.8721\)) does not differ from tuned self-consistency (\(.8726\)), \(-.0005\) [\(-.0082,+.0075\)], or from the multi-temperature \plainred{variant} (\(.8657\)), \(+.0065\) [\(-.0018,+.0149\)].  On both models the mix beats the lookahead path, by \(+.0339\) [\(+.0193,+.0488\)] on Dream-7B (\(.8383\)) and \(+.0432\) [\(+.0263,+.0602\)] on LLaDA-1.5 (\(.7847\)), \plainred{adjusted} \(p\le.0003\).  The lookahead path is level with one greedy blocked path at \(256\) evaluations (\(+.0099\) and \(-.0030\), descriptive).  Two Dream-7B problems have no record because decoding failed at \(T\ge1.2\) as above.  The planned rule needs \(1{,}306\) and \(1{,}317\) are complete.}

\textcolor{red}{\paragraph{Against HEX at the same budget.}
HEX \citep{lee2025hex} decodes several paths with different block sizes and votes over their answers.  As released, it runs LLaDA-8B-Instruct with \(25\) paths (five seeds times blocks of \(8\), \(16\), \(32\), \(64\) and \(128\)) at temperature \(0.9\).  Each path reveals two tokens per call over \(128\) calls, so HEX spends \(3{,}200\) evaluations per problem.  We first reran HEX as released, with its prompt, answer format, vote and settings.  With one seed (five paths) it scores \(.8362\) on the \(1{,}319\) GSM8K test problems, against the \(.8218\) that \citet{lee2025hex} report for that version, inside the planned tolerance of \(.03\).  A planned test then compares HEX with the tuned mix at \(1{,}024\) evaluations.  The matched HEX ensemble keeps four of HEX's block sizes (\(8\), \(16\), \(32\) and \(64\)), so that four paths cost \(1{,}024\) evaluations.  Like the mix and self-consistency, it reveals one token per call over \(256\) calls, with nucleus \(0.95\) and our prompt, parser and vote.  Its temperature is the one that gives four confidence paths the highest vote accuracy on \(249\) of the \(500\) train prompts, among \(0.1\) to \(1.5\) in steps of \(0.1\).  It is \(0.7\) for Dream-7B and \(1.3\) for LLaDA-1.5.  This temperature was tuned for self-consistency in blocks of \(32\), not for HEX, so a second HEX ensemble runs at HEX's \(0.9\).  Self-consistency at the tuned temperature runs four confidence paths in blocks of \(32\) with the same seeds.  Its third path equals HEX's block-\(32\) path token for token in all \(3{,}957\) pairs of problem and seed run per model, so the two variants differ only in the block sizes of three paths.  The mix's records are those of the test above, with the same seeds.  These test problems were decoded in earlier tests, and the mix's accuracy on them was known.  The mix and the temperature were chosen on train prompts, and every HEX setting was fixed before the run.  Our implementation also differs from HEX as released in the models, in the sampler (the same distribution with a different random stream), in decoding each prompt alone, and in reading Dream-7B's logits shifted by one position.
On Dream-7B and LLaDA-1.5 the mix scores \(.8721\) and \(.8278\), and the HEX ensemble scores \(.8597\) and \(.8228\).  At HEX's \(0.9\) the HEX ensemble scores \(.8659\) and \(.8212\), and self-consistency at the tuned temperature scores \(.8535\) and \(.8185\).  Each accuracy is over the variant's own problems.  On Dream-7B the mix has a record for \(1{,}317\) problems and every other variant for all \(1{,}319\), and contrasts with the mix use the \(1{,}317\).  So a difference of two accuracies can differ from the paired contrast.  Averaged over the two models, the mix beats the HEX ensemble by \(+.0082\) [\(+.0020,+.0145\)], adjusted \(p=.0184\), crossed interval [\(+.0002,+.0164\)].  Dream-7B and LLaDA-1.5 both favour the mix, by \(+.0114\) and \(+.0051\).  Per model, the difference is detected on Dream-7B (adjusted \(p=.0202\)) but not on LLaDA-1.5, whose interval is [\(-.0040,+.0143\)].  The HEX ensemble beats self-consistency at the same temperature by \(+.0052\) [\(+.0003,+.0102\)], adjusted \(p=.0379\), although its crossed interval [\(-.0015,+.0121\)] contains zero.  The mix beats that self-consistency by \(+.0133\) [\(+.0071,+.0195\)], adjusted \(p=.0003\).  This self-consistency temperature differs from the one in the test above (\(1.2\) and \(0.5\), chosen on all \(500\) train prompts from six temperatures), against which the mix's differences are \(-.0005\) and \(+.0198\).  At HEX's \(0.9\) the mix is ahead by \(+.0061\) [\(+.0003,+.0122\)] (descriptive).  Counting the two Dream-7B problems that have no record in the test above as full losses or full wins moves each average by at most \(.0008\).  HEX as released on our two models, with its own prompt, answer format, vote and two reveals per call, scores \(.8931\) and \(.8954\) with \(25\) paths (\(3{,}200\) evaluations).  With five paths (\(640\) evaluations) it scores \(.8393\) and \(.8666\) (descriptive).  Its prompt and answer format were written for LLaDA-8B-Instruct, the model LLaDA-1.5 was trained from, and on Dream-7B the five-path version scores below every variant at \(1{,}024\) evaluations.  The planned contrasts keep the prompt, parser and vote the same for every variant, so only the decoding differs.}

\paragraph{\textcolor{red}{The vote margin in both tests (descriptive).}}
\textcolor{red}{Theorem~\ref{thm:vote-geometry}(b) says a large vote is correct where the correct
answer's share \(r(a^\star)\) exceeds the leading wrong answer's share.  Part~(d) says
mixing raises this margin only by lowering the leading wrong share.  Table~\ref{tab:vote-margin}
estimates both shares from each \plainred{variant}'s \(12\) recorded paths per prompt.  At temperature
\(0.2\), mixing lowers the leading wrong share at little cost in single-path accuracy, so
its margin and its vote both rise.  Temperature \(1.0\) lowers the leading wrong share
about as much but costs more single-path accuracy.  The two margins end up equal, and so
do the votes.  These are estimates from recorded paths, not tests.  At \(k=4\) the bound of
part~(e) is too loose to separate the \plainred{variants}, so the exact formula of part~(a) is the relevant one.}

\begin{table}[h]
  \centering
  \caption{Vote-margin quantities of Theorem~\ref{thm:vote-geometry} for the \plainred{variants} of
  Table~\ref{tab:m215-selfconsistency}, means over the \(1{,}000\) prompts of each test.
  Columns give single-path accuracy \(r(a^\star)\), the leading wrong answer's share
  (wrong), and their difference (margin).}
  \label{tab:vote-margin}
  \scriptsize
  \setlength{\tabcolsep}{3.5pt}
  \begin{tabular}{llcccc}
    \toprule
    model & \plainred{variant} & \(r(a^\star)\) & wrong & margin & 4-path vote \\
    \midrule
    Dream-7B & four confidence, \(0.2\) & \(.8767\) & \(.1084\) & \(.7682\) & \(.8802\) \\
     & fixed portfolio, \(0.2\) & \(.8708\) & \(.0955\) & \(.7753\) & \(.8958\) \\
     & four confidence, \plainred{tuned \(T\)} & \(.8498\) & \(.0965\) & \(.7533\) & \(.8821\) \\
     & fixed portfolio, \(0.2\) (second set) & \(.8587\) & \(.1022\) & \(.7564\) & \(.8816\) \\
    \midrule
    LLaDA-1.5 & four confidence, \(0.2\) & \(.8300\) & \(.1446\) & \(.6854\) & \(.8357\) \\
     & fixed portfolio, \(0.2\) & \(.8256\) & \(.1290\) & \(.6966\) & \(.8539\) \\
     & four confidence, \plainred{tuned \(T\)} & \(.8084\) & \(.1217\) & \(.6867\) & \(.8528\) \\
     & fixed portfolio, \(0.2\) (second set) & \(.8179\) & \(.1312\) & \(.6867\) & \(.8490\) \\
    \bottomrule
  \end{tabular}
\end{table}

\begin{table}[h]
  \centering
  \caption{Mixed reveal policies against standard self-consistency on
  fresh GSM8K problems, at \(1{,}024\) sequence evaluations per
  \plainred{variant} (\textcolor{red}{three} \plainred{planned} tests, \(1{,}000\) problems each).  Upper panel: every \plainred{variant} at
  temperature \(0.2\).  Middle panel: the mixes at \(0.2\) against four confidence
  paths at the train-tuned temperature \(1.0\).  \textcolor{red}{The bottom panel tunes both \plainred{variants} on
  train prompts, with one contrast per model and \plainred{adjusted} over the two models.}  Brackets are paired \plainred{\(20{,}000\)-draw} prompt
  bootstrap 95\% intervals; \plainred{multiple-comparison} adjustment over the two contrasts per model.}
  \label{tab:m215-selfconsistency}
  \scriptsize
  \setlength{\tabcolsep}{4pt}
  \begin{tabular}{lcc}
    \toprule
    & Dream-7B & LLaDA-1.5 \\
    \midrule
    four confidence (self-consistency) & \(.8802\) & \(.8357\) \\
    fixed portfolio & \(.8958\) & \(.8539\) \\
    \plainred{train-chosen mix} & \(.8954\) & \(.8564\) \\
    greedy blocked path, \(256\) calls & \(.8800\) & \(.8350\) \\
    \midrule
    portfolio \(-\) four confidence, \plainred{adjusted} \(p\) & \(+.0157\) [\(+.0077,+.0241\)], \(.0002\) & \(+.0182\) [\(+.0073,+.0293\)], \(.0018\) \\
    \plainred{train-chosen mix \(-\) four} confidence, \plainred{adjusted} \(p\) & \(+.0152\) [\(+.0067,+.0242\)], \(.0005\) & \(+.0207\) [\(+.0068,+.0346\)], \(.0041\) \\
    \midrule
    four confidence at \plainred{tuned \(T\)} & \(.8821\) & \(.8528\) \\
    fixed portfolio & \(.8816\) & \(.8490\) \\
    \plainred{train-chosen mix} & \(.8802\) & \(.8482\) \\
    greedy blocked path, \(256\) calls & \(.8480\) & \(.8380\) \\
    portfolio \(-\) four conf.\ at \plainred{tuned \(T\), adjusted} \(p\) & \(-.0005\) [\(-.0099,+.0088\)], \(1.000\) & \(-.0038\) [\(-.0136,+.0060\)], \(.6980\) \\
    \plainred{train-chosen mix \(-\) four} conf.\ at \plainred{tuned \(T\), adjusted} \(p\) & \(-.0019\) [\(-.0117,+.0078\)], \(1.000\) & \(-.0047\) [\(-.0144,+.0049\)], \(.6980\) \\
    \midrule
    \textcolor{red}{tuned four confidence (\(T\))} & \textcolor{red}{\(.8866\) (\(1.2\))} & \textcolor{red}{\(.8441\) (\(0.5\))} \\
    \textcolor{red}{tuned mix} & \textcolor{red}{\(.8871\)} & \textcolor{red}{\(.8642\)} \\
    \textcolor{red}{tuned mix \(-\) tuned four conf., \plainred{adjusted} \(p\)} & \textcolor{red}{\(+.0005\) [\(-.0083,+.0094\)], \(.8971\)} & \textcolor{red}{\(+.0201\) [\(+.0073,+.0331\)], \(.0026\)} \\
    \bottomrule
  \end{tabular}
\end{table}
}
}

\paragraph{Vote-rule sensitivity.}
\label{app:vote-rule}
The frozen vote rule gives each parse failure a distinct sentinel.  We also
rescore the same records under two other rules.  The first pools all parse
failures into one shared wrong answer.  The second removes failed paths from
the vote.  Under it, a prompt and \plainred{seed run} in which all four paths fail gets
no credit.

Table~\ref{tab:m208-vote-rule} reports each run under the three rules.  On
Dream-7B the results barely change.  On LLaDA-1.5 the rank of four LTR paths
depends on the rule.  It is \(11\) under the frozen rule, \(31\) pooled, and
\(3\) abstain.  So part of the strength of LTR comes from how failures are
counted.  On GSM8K we redo both train choices under each rule.  On
LLaDA-1.5 the train-chosen composition beats the portfolio under all three
rules, by \(+.0611\), \(+.0453\), and \(+.0897\).  Its edge over the best
single-policy ensemble is \(+.0191\) (frozen), \(+.0345\) (pooled), and
\(+.0027\) (abstain).  \textcolor{red}{At block size \(32\), the train-chosen
composition beats the best single-policy ensemble under all three rules on
both models.}  \textcolor{red}{Paired prompt-bootstrap 95\% intervals
exclude zero for every contrast in Table~\ref{tab:m208-vote-rule} except
four.  The exceptions are \plainred{train-chosen mix \(-\) best single} on LLaDA-1.5 under the abstain
rule, \([-.0066,+.0121]\), and \plainred{train-chosen mix \(-\) portfolio} on Dream-7B at block
\(32\) under each rule.  On LLaDA-1.5 without blocks, the frozen-rule
intervals are those of Table~\ref{tab:m206-train-choice}.  Under the pooled
rule the two contrasts have \([+.0312,+.0598]\) and \([+.0236,+.0457]\).
Under the abstain rule the portfolio contrast has \([+.0734,+.1060]\).}

\begin{table}[h]
  \centering
  \caption{Vote-rule sensitivity.  Under the frozen rule each unparsable path is its own
  answer.  The pooled rule counts all unparsable paths as one shared wrong answer, and
  the abstain rule leaves them out.  Columns give the range over the
  \(70\) compositions, the rank of four LTR paths, and the fixed portfolio.
  For GSM8K Dream-7B and LLaDA-1.5, the last two columns give the
  train-chosen composition minus the portfolio and minus the best
  single-policy ensemble, both re-chosen on train under the same rule.  That
  ensemble is four LTR paths, except four random paths for LLaDA-1.5 pooled.
  \textcolor{red}{At block \(32\) it is four confidence paths.}}
  \label{tab:m208-vote-rule}
  \scriptsize
  \setlength{\tabcolsep}{4pt}
  \begin{tabular}{llccccc}
    \toprule
    run & rule & range over 70 & LTR rank & portfolio & \plainred{mix \(-\) portf.} & \plainred{train-chosen mix \(-\) best single} \\
    \midrule
    GSM8K Dream-7B & frozen & \(.4393\)--\(.6680\) & 12 & \(.6445\) & \(+.0235\) & \(+.0447\) \\
     & pooled & \(.4393\)--\(.6654\) & 16 & \(.6443\) & \(+.0211\) & \(+.0469\) \\
     & abstain & \(.4393\)--\(.6697\) & 12 & \(.6452\) & \(+.0245\) & \(+.0412\) \\
    \midrule
    GSM8K LLaDA-1.5 & frozen & \(.4713\)--\(.6425\) & 11 & \(.5776\) & \(+.0611\) & \(+.0191\) \\
     & pooled & \(.4685\)--\(.6211\) & 31 & \(.5723\) & \(+.0453\) & \(+.0345\) \\
     & abstain & \(.4738\)--\(.6753\) & 3 & \(.5827\) & \(+.0897\) & \(+.0027\) \\
    \midrule
    \textcolor{red}{GSM8K Dream-7B, block 32} & \textcolor{red}{frozen} & \textcolor{red}{\(.4814\)--\(.7545\)} & \textcolor{red}{61} & \textcolor{red}{\(.7489\)} & \textcolor{red}{\(-.0046\)} & \textcolor{red}{\(+.0189\)} \\
     & \textcolor{red}{pooled} & \textcolor{red}{\(.4812\)--\(.7531\)} & \textcolor{red}{61} & \textcolor{red}{\(.7465\)} & \textcolor{red}{\(-.0034\)} & \textcolor{red}{\(+.0185\)} \\
     & \textcolor{red}{abstain} & \textcolor{red}{\(.4823\)--\(.7561\)} & \textcolor{red}{61} & \textcolor{red}{\(.7514\)} & \textcolor{red}{\(-.0057\)} & \textcolor{red}{\(+.0192\)} \\
    \midrule
    \textcolor{red}{GSM8K LLaDA-1.5, block 32} & \textcolor{red}{frozen} & \textcolor{red}{\(.6281\)--\(.7647\)} & \textcolor{red}{70} & \textcolor{red}{\(.7486\)} & \textcolor{red}{\(+.0161\)} & \textcolor{red}{\(+.0105\)} \\
     & \textcolor{red}{pooled} & \textcolor{red}{\(.5643\)--\(.7543\)} & \textcolor{red}{70} & \textcolor{red}{\(.7283\)} & \textcolor{red}{\(+.0260\)} & \textcolor{red}{\(+.0100\)} \\
     & \textcolor{red}{abstain} & \textcolor{red}{\(.6750\)--\(.7704\)} & \textcolor{red}{69} & \textcolor{red}{\(.7594\)} & \textcolor{red}{\(+.0110\)} & \textcolor{red}{\(+.0095\)} \\
    \midrule
    GSM8K JustGRPO & frozen & \(.5816\)--\(.8530\) & 1 & \(.6796\) & -- & -- \\
     & pooled & \(.5815\)--\(.8388\) & 5 & \(.6790\) & -- & -- \\
     & abstain & \(.5818\)--\(.8626\) & 1 & \(.6801\) & -- & -- \\
    \midrule
    GSM8K LLaDA-8B-Inst. & frozen & \(.4662\)--\(.6299\) & 8 & \(.5787\) & -- & -- \\
     & pooled & \(.4639\)--\(.6118\) & 29 & \(.5730\) & -- & -- \\
     & abstain & \(.4685\)--\(.6540\) & 3 & \(.5837\) & -- & -- \\
    \midrule
    SVAMP Dream-7B & frozen & \(.6448\)--\(.8087\) & 67 & \(.8013\) & -- & -- \\
     & pooled & \(.6441\)--\(.8085\) & 68 & \(.8011\) & -- & -- \\
     & abstain & \(.6455\)--\(.8093\) & 67 & \(.8021\) & -- & -- \\
    \midrule
    SVAMP LLaDA-1.5 & frozen & \(.7282\)--\(.8481\) & 45 & \(.8097\) & -- & -- \\
     & pooled & \(.7270\)--\(.8476\) & 63 & \(.8007\) & -- & -- \\
     & abstain & \(.7305\)--\(.8498\) & 31 & \(.8134\) & -- & -- \\
    \midrule
    SVAMP JustGRPO & frozen & \(.8394\)--\(.8905\) & 32 & \(.8775\) & -- & -- \\
     & pooled & \(.8387\)--\(.8871\) & 42 & \(.8758\) & -- & -- \\
     & abstain & \(.8397\)--\(.8910\) & 29 & \(.8781\) & -- & -- \\
    \bottomrule
  \end{tabular}
\end{table}
}

\subsection{Transfer to SVAMP and the Effect of RL Training}
\label{app:svamp-rl}

A further \plainred{planned} run asks whether the GSM8K composition results
transfer to another task and how RL training changes the role of the reveal
policy.  The transfer \plainred{variant} runs the five homogeneous four-path \plainred{variants} for Dream-7B,
LLaDA-1.5, and JustGRPO on all \(1{,}000\) SVAMP problems (train and test splits,
used only for evaluation).  Generators, prompt suffix, parser, vote rule, sampling
settings, and seed \plainred{runs} are those above.  The compositions
fixed before SVAMP is seen are applied unchanged.  They are conf.+LTR+LTR+margin on
Dream-7B and LTR+LTR+margin+rand.\ on LLaDA-1.5 (chosen on GSM8K train
prompts, Table~\ref{tab:m206-train-choice}), and four LTR on JustGRPO.  The
primary contrasts are \plainred{the train-chosen mix} minus the fixed portfolio and, on Dream-7B
and LLaDA-1.5, \plainred{the train-chosen mix} minus four LTR, with paired prompt-bootstrap
intervals and \plainred{multiple-comparison} adjustment within each model.  The same records give
prospective tests of the limit and finite-\(k\) forms of the vote-geometry
ranking, each at threshold \(0.70\).  The RL \plainred{variant} runs the five homogeneous
\plainred{variants} on LLaDA-8B-Instruct, the checkpoint from which JustGRPO was trained, on
the \(1{,}319\) GSM8K test prompts under the LLaDA-1.5 generator.  Its
\plainred{planned} prediction is that GRPO training raises single-path accuracy
most for left-to-right order.  The JustGRPO-minus-base gain for LTR should
exceed that for confidence, with a paired prompt-bootstrap interval above
zero.

Table~\ref{tab:svamp-transfer} reports the SVAMP \plainred{variants}.  On Dream-7B,
\plainred{the train-chosen mix} minus the fixed portfolio is \(-.0023\) [\(-.0097,+.0052\)], \plainred{adjusted}
\(p=.5517\), so the transfer claim against the portfolio is not licensed there.
In contrast, \plainred{the train-chosen mix} minus four LTR is \(+.1149\) [\(+.0965,+.1339\)], \plainred{adjusted}
\(p=.0002\).  On LLaDA-1.5, \plainred{the train-chosen mix} beats the portfolio by \(+.0247\)
[\(+.0137,+.0359\)] and four LTR by \(+.0494\) [\(+.0386,+.0604\)], \plainred{adjusted}
\(p=.0002\) each.  On JustGRPO, \plainred{the train-chosen mix} (four LTR) minus the portfolio is
\(-.0127\) [\(-.0273,+.0021\)], \plainred{adjusted} \(p=.0913\), so this claim is also not licensed.  The
GSM8K-chosen compositions rank \(5\), \(14\), and \(32\) of \(70\) on SVAMP, so the best composition depends on the task as well as the model.
Both forms of the vote-geometry ranking are tested prospectively on these
records (Table~\ref{tab:m206-vote-geometry}).  The finite-\(k\) form is
confirmed on all three SVAMP runs (\(0.936\)--\(0.962\)).  The limit form is
confirmed on JustGRPO and LLaDA-1.5 but not on Dream-7B (\(0.207\)).  The
\plainred{planned} prediction that the finite-\(k\) form is at least the limit form
on Dream-7B SVAMP is confirmed.

\begin{table}[h]
  \centering
  \caption{SVAMP voted accuracy (\(1{,}000\) problems, three \plainred{seed runs,}
  \(256\) sequence evaluations per problem and \plainred{seed run} in every \plainred{variant}).
  \plainred{the train-chosen mix} is the composition fixed on GSM8K before SVAMP was seen.  Its
  SVAMP rank among the \(70\) compositions is in parentheses.}
  \label{tab:svamp-transfer}
  \scriptsize
  \setlength{\tabcolsep}{4pt}
  \begin{tabular}{lccc}
    \toprule
    \plainred{variant} & Dream-7B & LLaDA-1.5 & JustGRPO \\
    \midrule
    four confidence & \(.7603\) & \(.7528\) & \(.8394\) \\
    four margin     & \(.7704\) & \(.7282\) & \(.8452\) \\
    four entropy    & \(.6448\) & \(.7370\) & \(.8426\) \\
    four LTR        & \(.6842\) & \(.7849\) & \(.8648\) \\
    four random     & \(.7253\) & \(.8431\) & \(.8618\) \\
    fixed portfolio & \(.8013\) & \(.8097\) & \(.8775\) \\
    \plainred{train-chosen mix} (SVAMP rank) & \(.7990\) (5) & \(.8343\) (14) & \(.8648\) (32) \\
    SVAMP-best composition & \(.8087\) & \(.8481\) & \(.8905\) \\
    \midrule
    \plainred{train-chosen mix} & conf.+LTR+LTR+margin & LTR+LTR+margin+rand. & four LTR \\
    SVAMP-best & conf.+LTR+margin+rand. & conf.+rand.+rand.+rand. & entropy+LTR+LTR+margin \\
    \bottomrule
  \end{tabular}
\end{table}

\paragraph{RL training and the base checkpoint.}
On the \(1{,}319\) GSM8K test prompts, LLaDA-8B-Instruct gives voted accuracy
\(.5250\) for four confidence paths, \(.4864\) for four margin, \(.4662\) for
four entropy, \(.6063\) for four LTR, \(.5576\) for four random, and \(.5787\)
for the fixed portfolio.  The portfolio minus four confidence paths is
\(+.0537\) [\(+.0386,+.0688\)], \plainred{adjusted} \(p=.0001\).  The \(70\) compositions span
\(.4662\)--\(.6299\), with conf.+LTR+LTR+LTR best.  Relative to this base,
JustGRPO raises single-path accuracy by \(+.0811\) under confidence,
\(+.0947\) under margin, \(+.1658\) under entropy, \(+.1228\) under random, and
\(+.3249\) under LTR.  The gain is largest for LTR, as \plainred{planned,} and
\(\text{gain(LTR)}-\text{gain(confidence)}=+.2438\) [\(+.2115,+.2755\)],
\(p=.0001\), which confirms the prediction.  GRPO with left-to-right generation
thus changes which reveal policy is best for the trained checkpoint.

\paragraph{Where the finite-ensemble gains come from.}
From the cross-fitted laws, each prompt is in class H if some single policy has
a positive plurality margin, G if none does but some mixture on the
\(1/12\) grid does, and D otherwise.  The shares H/G/D are
\(.915/.010/.075\) on Dream-7B SVAMP, \(.929/.004/.067\) on LLaDA-1.5 SVAMP,
\(.935/.001/.064\) on JustGRPO SVAMP, and \(.843/.012/.145\) on
LLaDA-8B-Instruct GSM8K.  The cross-fitted gains of the chosen composition over
the chosen homogeneous ensemble are \(+.0499\), \(+.0003\), \(+.0256\), and
\(+.0235\).  Class G, where only a mixture wins in the limit, is at most about
\(1\%\) of prompts in every run, so the gains of composition at \(k=4\) are not
a large-ensemble effect.

\paragraph{Do the gains follow Theorem~\ref{thm:vote-geometry}(d)?}
A further \plainred{planned} analysis of the recorded paths asks whether the gains
appear where part (d) says mixing helps.  For each test prompt and held-out
\plainred{seed run,} answer laws come from the other two \plainred{seed runs.}  From these laws we compute
part (d)'s bonus for \plainred{the train-chosen mix's} composition, using parsed wrong answers only,
so parse failures cannot create it.  The outcome is the mixing gain on the held-out
\plainred{seed run,} defined as \plainred{the train-chosen mix} minus the weighted accuracy of four-path ensembles of each of
its own policies.  We keep units where at least two of \plainred{the train-chosen mix's} policies have a
wrong parsed answer, so a zero bonus means they share their most common wrong
answer.  The cells cross three runs (no blocks, blocks of \(32\),
full-length blocked paths) with two models.  In \(5\) of the \(6\) run--model cells the mixing
gain is larger where the bonus is positive.  Its 95\% prompt-bootstrap intervals lie
above zero both raw and stratified by the mixed probability of the correct answer.
Without blocks, the raw differences are
\(+.0372\) [\(+.0121,+.0622\)] on Dream-7B and \(-.0100\) [\(-.0256,+.0054\)] on
LLaDA-1.5, where LTR paths fail to parse most often.  \textcolor{red}{With blocks of \(32\) they are \(+.0259\) [\(+.0129,+.0388\)] and \(+.0242\) [\(+.0123,+.0359\)].}  With full-length blocked paths
they are \(+.0455\) [\(+.0277,+.0634\)] and \(+.0233\) [\(+.0063,+.0398\)].  The cells share
the GSM8K test prompts, so this is an association across six correlated analyses,
not a causal decomposition of the gains.
}

\subsection{\textcolor{red}{Predicting Real Ensembles From Single-Policy Runs}}
\label{app:predict-real}
{\color{red}
The ranking checks above build compositions from recorded single-policy paths,
so the vote formula and direct measurement use the same paths.  Two
\plainred{planned} experiments test the formula where measurement is not
available.  Each uses \(1{,}000\) fresh GSM8K training problems.  \textcolor{red}{JustGRPO was trained by reinforcement learning on GSM8K train, so its results on these problems may include its own training items.}  Stage~A runs
each reveal policy alone.  From Stage~A alone we predict the accuracy of real
mixed ensembles and commit the predictions before Stage~B exists.  Stage~B
then runs those ensembles as jointly batched mixed-policy generations, with
seeds that Stage~A never used.  The prediction is Theorem~\ref{thm:vote-geometry}'s
expected vote with independent slots, estimated without reusing a path.
The tested ensembles are the train-chosen composition, the fixed portfolio,
four LTR paths, and the eight-path versions of these plus eight confidence
paths.  A control puts all four slots of one ensemble on a single seed, which
breaks independence.  The \plainred{planned} rule asks every tested ensemble to fall
within \(\pm0.03\) of its prediction, with the whole 95\% interval inside.  It
also asks the control to be detected and the formula to beat mean single-path
accuracy as a predictor.

\begin{table}[h]
  \centering
  \caption{\textcolor{red}{Predicted versus observed accuracy of real ensembles
  on fresh prompts.  ``Within'' counts tested ensembles whose 95\% interval of
  observed minus predicted accuracy lies inside \(\pm0.03\).  The control
  breaks independence on purpose.  The last column is Kendall \(\tau\) between
  predicted and observed accuracy over nine ensembles.}}
  \label{tab:predict-real}
  \scriptsize
  \setlength{\tabcolsep}{4pt}
  \begin{tabular}{llccccc}
    \toprule
    experiment & model & within & largest \(|\Delta|\) & eight conf.\ \(\Delta\) & control \(\Delta\) & \(\tau\) \\
    \midrule
    first & Dream-7B & 6/7 & \(.0199\) & \(+.0199\) & \(-.0976\) & \(.944\) \\
    first & LLaDA-1.5 & 7/7 & \(.0105\) & \(+.0056\) & \(-.0732\) & \(.944\) \\
    second & Dream-7B & 7/7 & \(.0114\) & \(-.0014\) & \(-.1098\) & \(1.000\) \\
    second & LLaDA-1.5 & 7/7 & \(.0106\) & \(+.0033\) & \(-.0769\) & \(.944\) \\
    second & JustGRPO & 7/7 & \(.0032\) & \(+.0001\) & \(-.0727\) & \(.944\) \\
    \bottomrule
  \end{tabular}
\end{table}

Table~\ref{tab:predict-real} reports both experiments.  In the first, \(13\)
of \(14\) tested ensembles fall within \(\pm0.03\).  The miss is eight
confidence paths on Dream-7B: observed \(.6180\) against predicted
\(.5981\), interval \([-.0001,+.0407]\).  So the first experiment does not
pass its rule.  Its eight-path predictions came from batch-of-four runs.  The
same seed gives different tokens in a batch of eight, so the second
experiment ran each policy alone at both batch sizes and predicted each
ensemble from runs at its own batch size.  It passes on all three models:
all \(21\) tested ensembles fall within \(\pm0.03\), and \(19\) within \(\pm0.02\).
The control is detected in every run.  On LLaDA-1.5, confidence paths are more
accurate in batches of eight by \(+.0130\), interval \([+.0011,+.0246]\).
There, predicting eight confidence paths from batch-of-four runs misses by
\(+.0156\), interval \([+.0034,+.0282]\), while the batch-matched prediction
misses by \(+.0033\).  On Dream-7B the second experiment shows no batch effect,
so the first experiment's miss remains unexplained.  Predictions should
therefore use single-policy runs at the ensemble's batch size.
Carrying a measured four-path accuracy over to eight paths fails.  For eight
LTR paths it misses by \(.0742\), \(.1346\), and \(.0246\) on the three models,
against \(.0061\), \(.0048\), and \(.0032\) for the formula.
Used as a selector over all \(70\) compositions, the formula applied to
single-policy runs picks the train-chosen composition in three of the four
Dream-7B and LLaDA-1.5 runs.
On LLaDA-1.5 in the second experiment it picks conf+LTR+LTR+random instead,
observed at \(.7133\) against \(.6774\) for four LTR.  On JustGRPO it picks
four LTR, observed at \(.9127\).
}

\subsection{Repeated Continuations From One Saved State}
\label{app:continuations}

{\color{red}
\paragraph{Answer laws at visited states on GSM8K.}
The continuation estimator also applies to a finished GSM8K path.  In blocked decoding
a path visits, at each block boundary \(b\), the state in which every response position
before \(b\) is revealed and every later one is masked.  We use the \(500\) GSM8K train
prompts that chose compositions and their four confidence paths at temperature \(1.0\)
from the temperature selection above.  Each path is branched once from the boundary
\(64\) positions before its answer's block.  The branch is decoded with the same decoder
until the answer is complete, which takes about \(100\) model calls on average.  The continuation reproduces the path's answer on
\(1{,}760\) of \(1{,}996\) Dream-7B paths and \(1{,}793\) of \(1{,}960\) LLaDA-1.5 paths
with a located answer.  Those paths are correct \(91.0\%\) and \(86.3\%\) of the time,
against \(52.1\%\) and \(38.3\%\) for the paths whose answer was not reproduced.  So the
answer law at a state a path visited carries information about that path's
correctness, as the MMLU continuations do for the threshold-selected state.}

\begin{table}[h]
  \centering
  \caption{Repeated completions from the same saved MMLU state.  Each state uses
  32 continuations to estimate the answer distribution induced by greedy token
  prediction and randomized future reveal order.  The final column reports
  whether a separate 33rd continuation differs from the leading option at the
  saved state.  \(n\) counts the states reaching the \(65\%\) event out of
  \(1000\) prompts.  State-level uncertainty intervals are in
  Table~\ref{tab:continuation-intervals}.  The last two columns carry the saved-state-score benchmark: \(\overline b_\tau\) is the mean four-option
  mass the leading option already holds at the saved state, which is the
  agreement that score would predict were it a posterior over the eventual
  answer, and the excess is \(\widehat q-\overline b_\tau\).}
  \label{tab:continuation}
  \scriptsize
  \setlength{\tabcolsep}{3.5pt}
  \begin{tabular}{lrrrrrr}
    \toprule
    model & \(n\) & \(\widehat q\) & all 32 agree & 33rd differs & \(\overline b_\tau\) & excess \\
    \midrule
    LLaDA-8B  & 537 & .9920 & .9795 & .0056 & .8735 & \(+.1185\) \\
    LLaDA-1.5 & 572 & .9891 & .9738 & .0087 & .8810 & \(+.1081\) \\
    MMaDA-8B  & 565 & .9557 & .9327 & .0442 & .8387 & \(+.1170\) \\
    LLaDA-MoE & 631 & .9635 & .9160 & .0380 & .8702 & \(+.0933\) \\
    \bottomrule
  \end{tabular}
\end{table}

For each MMLU prompt \citep{hendrycks2021mmlu}, the model generates an
eight-position answer region by revealing one token after each evaluation.
At each partial state, we normalize the logits for the four option letters at
the designated answer position.  The resulting four-option softmax is a
current token score.  It is not interpreted as a posterior over the answer
after future decoding.

We include a model when the highest-scoring option after full generation
agrees with the answer extracted from the completed output on at least \(90\%\)
of parseable prompts.  Four checkpoints satisfy this criterion and form the
reported continuation panel.  \textcolor{red}{The one screened checkpoint that fails it is SDAR-8B,
at \(0.413\).  Its tracked answer position stops carrying the answer it finally emits,
so its continuations would not measure the answer law.}

From every saved state, \(32\) continuations use greedy token predictions and
independently randomized future reveal order.  A separate continuation is held
out until after the \(32\)-sample distribution is computed.  The quantity
\(\widehat q\) is the mean fraction of the \(32\) continuations that return the
option leading at the saved state.  Its interval resamples saved states with
\(100{,}000\) bootstrap \plainred{draws.}  The binary all-agree and held-out-change
columns use Wilson 95\% intervals.

\paragraph{Concentration beyond the saved-state score.}
Selecting states at a \(65\%\) threshold guarantees a leading option, so the
key comparison is with \(\overline b_\tau\), the mean four-option mass already
held by that option at the saved state.  If the score were a calibrated posterior
over the eventual answer, expected agreement would equal \(\overline b_\tau\) \textcolor{red}{under sampled tokens.  Our continuations use greedy tokens, which raise agreement even for a calibrated score, so the excess below is descriptive rather than a test of calibration.}
Across the four reported models, observed agreement exceeds this benchmark by
\(0.0933\) to \(0.1185\); paired prompt-bootstrap intervals exclude zero and
\plainred{adjusted} one-sided tests give \(p<10^{-40}\).  These estimates characterize
the selected stratum, while the option score remains a selection statistic rather
than an assumed calibrated posterior.

\begin{table}[h]
  \centering
  \caption{Uncertainty for repeated continuations.  Each row is conditional on
  reaching the score threshold while the answer position remains masked.
  Brackets are 95\% intervals.}
  \label{tab:continuation-intervals}
  \scriptsize
  \setlength{\tabcolsep}{3.5pt}
  \begin{tabular}{lrrrrr}
    \toprule
    model & \(n\) & \(\widehat q\) & excess & all 32 agree & 33rd differs \\
    \midrule
    LLaDA-8B  & 537 & .9920 [.9856,.9970] & +.1185 [.1073,.1294] & .9795 [.9637,.9885] & .0056 [.0019,.0163] \\
    LLaDA-1.5 & 572 & .9891 [.9818,.9951] & +.1081 [.0970,.1191] & .9738 [.9572,.9840] & .0087 [.0037,.0203] \\
    MMaDA-8B  & 565 & .9557 [.9403,.9698] & +.1170 [.1012,.1318] & .9327 [.9090,.9506] & .0442 [.0301,.0645] \\
    LLaDA-MoE & 631 & .9635 [.9514,.9747] & +.0933 [.0805,.1059] & .9160 [.8918,.9352] & .0380 [.0257,.0560] \\
    \bottomrule
  \end{tabular}
\end{table}

These intervals quantify concentration under the randomized continuation
procedure specified above.  Appendix~\ref{app:m193-trained-graph} complements
this selected-state estimate with an exact reachable-set diameter on a smaller
graph.  The separate held-out continuation checks the empirical leader on a
new draw after the \(32\)-sample distribution is computed.
Separately, on the original deterministic full-decoding trajectories, the final
answer differs from the option leading at the same \(65\%\) event in only
\(0.008\)--\(0.041\) of cases across six models.  That trajectory analysis
measures preservation under each model's own decoding policy rather than the
conditional distribution under randomized order.

\subsection{Returning the Partial Answer}

The retrospective comparison uses the same \(1000\) prompts per model and
retains every prompt in the denominator.  At the first state where the leading
option exceeds the threshold, the stopping rule returns that option.  A prompt
that never reaches the threshold is decoded fully.  We compare this answer
with the reference label and pair it with the fully decoded answer on the same
prompt.  Cost is the number of evaluations through the stopping state, or all
eight evaluations for a noncrosser.  The ARC-Challenge control
\citep{clark2018arc} uses its prespecified \(90\%\) threshold.  The intervals in
Table~\ref{tab:early-exit} are paired prompt-bootstrap intervals.  Across the
seven model--task rows, stopping saves \(52\%\)--\(63\%\) of evaluations and
no interval indicates a detectable accuracy decrease.  The mutually parseable
SDAR-8B subset is near zero, with interval \([-0.012,+0.010]\).

\begin{table}[h]
  \centering
  \caption{Retrospective stopping.  The six MMLU rows use a 65\% score
  threshold and ARC-Challenge uses 90\%.  Prompts that never reach the threshold
  decode fully.  The 95\% intervals pair stopping and full decoding by prompt.
  Evaluations are mean stored-trajectory counts out of eight.}
  \label{tab:early-exit}
  \scriptsize
  \setlength{\tabcolsep}{3.7pt}
  \begin{tabular}{llccccc}
    \toprule
    model & task & full acc. & stop acc. & paired difference [95\% CI] & evaluations & saved \\
    \midrule
    LLaDA-8B   & MMLU & 0.694 & 0.692 & $-0.002$ [$-0.007,+0.003$] & 3.83/8 & 52\% \\
    LLaDA-1.5  & MMLU & 0.687 & 0.686 & $-0.001$ [$-0.006,+0.004$] & 3.52/8 & 56\% \\
    MMaDA-8B   & MMLU & 0.433 & 0.428 & $-0.005$ [$-0.013,+0.003$] & 3.54/8 & 56\% \\
    Dream-7B   & MMLU & 0.717 & 0.721 & $+0.004$ [$-0.002,+0.010$] & 2.95/8 & 63\% \\
    LLaDA-MoE  & MMLU & 0.656 & 0.652 & $-0.004$ [$-0.014,+0.006$] & 3.31/8 & 59\% \\
    SDAR-8B    & MMLU & 0.723 & 0.740 & $+0.017$ [$+0.004,+0.031$] & 3.30/8 & 59\% \\
    LLaDA-8B   & ARC-Ch. & 0.878 & 0.878 & $0.000$ [$0.000,0.000$] & 3.46/8 & 57\% \\
    \bottomrule
  \end{tabular}
\end{table}

The prospective benchmark runs full decoding, threshold stopping with full
fallback, and stopping after exactly four evaluations.  It uses all \(4250\)
MMLU prompts for LLaDA-8B and MMaDA-8B.  Accuracy uses a subject-stratified
paired bootstrap with \(100{,}000\) \plainred{draws.}  Timing uses one A100 GPU, \(128\)
fixed requests, three sessions, and six paired alternating repetitions per
session.  Synchronization occurs at both timing boundaries.

The \(65\%\) threshold, fixed-four comparator, accuracy margins, prompt set,
packing seeds, and timing schedule were fixed before prospective execution.
The prospective set is disjoint from the earlier \(1000\)-prompt analyses.
It was selected from \(13{,}016\) eligible unique MMLU test IDs after excluding
the \(999\) unique legacy IDs. The model identities are the LLaDA-8B revision and
MMaDA snapshot SHA-256 reported above.

{\color{red}
The \(0.65\) threshold was the primary value of the first stopping protocol.
It was retained when a full grid \(\{0.50,0.65,0.75,0.85,0.95\}\) was later
reported on the \(1000\)-prompt analysis set
(Table~\ref{tab:threshold-grid}).  It was frozen before the prospective test
on the \(4250\) prompts disjoint from every earlier analysis.  Across the grid
the rate at which the final answer changes after a crossing never increases
with the threshold in any model, so thresholds above \(0.65\) give answers that
are at least as stable.  The stopping rule assumes a
designated answer slot with a fixed option set.  Open-ended outputs would
also need an answer extractor that can be evaluated at partial states.

\begin{table}[h]
  \centering
  \caption{Answer change given a threshold crossing on MMLU, \(1000\) prompts
  per model.  One generation pass per prompt is scored at all five thresholds,
  so the columns are paired.}
  \label{tab:threshold-grid}
  \scriptsize
  \setlength{\tabcolsep}{4pt}
  \begin{tabular}{lrrrrr}
    \toprule
    model & 0.50 & 0.65 & 0.75 & 0.85 & 0.95 \\
    \midrule
    LLaDA-8B  & .0479 & .0111 & .0037 & .0000 & .0000 \\
    LLaDA-1.5 & .0559 & .0148 & .0052 & .0000 & .0000 \\
    MMaDA-8B  & .0991 & .0404 & .0181 & .0026 & .0000 \\
    LLaDA-MoE & .0951 & .0456 & .0178 & .0036 & .0000 \\
    SDAR-8B   & .0895 & .0401 & .0261 & .0059 & .0028 \\
    \bottomrule
  \end{tabular}
\end{table}
}

The execution environment used Python 3.12.6, PyTorch
\texttt{2.10.0+cu128}, CUDA 12.8, cuDNN 9.1.0.2, Transformers 4.46.3, and
Datasets 4.6.1.  The three timing sessions use packing seeds
\(16401,16402,16403\).  Each session performs \(20\) warm-up forwards before
measurement, then alternates the \plainred{variant} order across six paired repetitions.
CUDA is synchronized before and after each measured trace.

\begin{table}[h]
  \centering
  \caption{Prospective accuracy and evaluation cost.  The three accuracy and
  evaluation columns report full decoding, threshold stopping, and fixed-four
  stopping.  Difference columns show the point estimate and \plainred{planned}
  one-sided 95\% lower bound.}
  \label{tab:executed-stop-quality}
  \scriptsize
  \setlength{\tabcolsep}{3.5pt}
  \begin{tabular}{lcccc}
    \toprule
    model & accuracy & mean evaluations &
      threshold \(-\) full & threshold \(-\) fixed four \\
    \midrule
    LLaDA-8B &
      .6285 / .6247 / .6162 &
      8.000 / 3.753 / 4.000 &
      \(-.0038\) [\(-.0061\)] &
      \(+.0085\) [\(+.0033\)] \\
    MMaDA-8B &
      .4181 / .4184 / .4186 &
      8.000 / 3.687 / 4.000 &
      \(+.0002\) [\(-.0028\)] &
      \(-.0002\) [\(-.0054\)] \\
    \bottomrule
  \end{tabular}
\end{table}

\begin{table}[h]
  \centering
  \caption{Prospective cost reduction of threshold stopping relative to full
  decoding.  Each entry is the point estimate with its \plainred{planned} one-sided
  95\% lower bound.  Batch eight is fixed-load makespan without replacement,
  not single-request latency.}
  \label{tab:executed-stop-cost}
  \small
  \setlength{\tabcolsep}{5pt}
  \begin{tabular}{lccc}
    \toprule
    model & evaluations & batch-1 latency & batch-8 makespan \\
    \midrule
    LLaDA-8B & .5308 [.5212] & .5025 [.5018] & .4713 [.4664] \\
    MMaDA-8B & .5391 [.5293] & .5282 [.5264] & .4858 [.4823] \\
    \bottomrule
  \end{tabular}
\end{table}

Both models meet the prespecified one-percentage-point accuracy tolerance
relative to full decoding.  The threshold rule also improves over fixed-four
stopping on LLaDA-8B and remains nearly matched on MMaDA-8B.  The reported
prospective efficiency result is the paired comparison with full decoding on
these two models, MMLU, generation length eight, and one A100 system.

\end{document}